\documentclass[11pt,letterpaper]{article}
\usepackage[margin=1in]{geometry}
\usepackage[T1]{fontenc}
\usepackage{lmodern}
\usepackage{microtype}
\usepackage{amsmath,amssymb,booktabs,graphicx}
\usepackage{adjustbox,xurl}
\usepackage[numbers,sort&compress]{natbib}
\usepackage[font=small,labelfont=bf]{caption}
\usepackage[hidelinks,unicode]{hyperref}
\usepackage[nameinlink,noabbrev,capitalise]{cleveref}

\newcommand{\PreprintAuthors}{%
  Shengwei Zhang\textsuperscript{1}\quad Shenkang Qian\textsuperscript{2}\\[0.25em]
  Haoda Dai\textsuperscript{1}\quad Yuheng Song\textsuperscript{1}\quad Boming Zhang\textsuperscript{1}\\[0.25em]
  \normalsize\textsuperscript{1}University of Pennsylvania\quad
  \textsuperscript{2}University College London%
}
\author{\PreprintAuthors}
\date{}
\newcommand{\etal}{et al.}
\input{numbers}

\title{Confidence Calibration Across Tiling Configurations\\
        in Sliced Object Detection}
\hypersetup{pdftitle={Confidence Calibration Across Tiling Configurations in Sliced Object Detection},pdfauthor={Shengwei Zhang, Shenkang Qian, Haoda Dai, Yuheng Song, Boming Zhang}}
\begin{document}
\maketitle
\begin{abstract}
Sliced inference runs a detector on overlapping crops and merges the crop-level detections.
How the merged confidence behaves when the tiling changes has not been measured, although count-normalised fusion rules change every score with the grid and calibrators are fit on one configuration.
We study the question in one regime: natural-image benchmarks (COCO, PASCAL VOC) and two frozen COCO-trained detectors that were not trained with slicing, where tiling lowers overall average precision (AP).
Calibrators are fit on three tiling configurations and evaluated on five held-out ones with identical candidates and inference; method selection and twelve tests were frozen before sealed evaluation.
After non-maximum suppression, the localisation-aware expected calibration error (LaECE$_0$) of raw scores rises from \nm{mob.raw.LaECE0.full} and \nm{fcos.raw.LaECE0.full} on the full image to \nm{mob.raw.LaECE0.held} and \nm{fcos.raw.LaECE0.held} on held-out tilings for the two detectors.
\emph{Confirmatory:} a model that calibrates each view by view type, fuses without counts, recalibrates the fused score and adds the fraction of covering views that missed the box (PVC-M) has lower held-out LaECE$_0$ than per-view calibration alone (PVC; \nm{mob.prop.LaECE0.held} vs.\ \nm{mob.pv.LaECE0.held} and \nm{fcos.prop.LaECE0.held} vs.\ \nm{fcos.pv.LaECE0.held} on COCO), class-wise isotonic calibration and gradient-boosted trees in all ten frozen LaECE$_0$ tests.
\emph{Post-hoc} analyses limit what this shows.
The margin over PVC is small (\nm{r3.os.mob.range.abslo} to \nm{r3.os.mob.range.abshi} points for one detector, depending on the detections evaluated) and comes from the recalibration stage, wholly for one detector and about half for the other.
Given the same stage, the best baseline is within \nm{r3.s2best.within} points of PVC-M in \nm{r3.s2best.nwithin} of four settings.
Against other calibrators the advantage does not carry over to absolute and squared error: gradient-boosted trees with view-count features score better, and for one detector PVC-M is near the bottom.
For one detector the frozen association rule lets a candidate inherit a neighbour's score, which costs \nm{r3.full.fcos.aploss} AP points on the full image; removing it restores AP, and PVC-M is then no longer reliably ahead of the best baseline.
On COCO, no calibrated rescoring baseline changes by more than \nm{r3.gap.coco.base.tiled.bound} points between seen and held-out tilings that keep the full image; without it PVC and PVC-M lose \nm{r3.gap.coco.pvpm.nf.min} to \nm{r3.gap.coco.pvpm.nf.max}.
\end{abstract}

\section{Introduction}
\label{sec:intro}

\begin{figure}[!htbp]
\centering
\includegraphics[width=\linewidth]{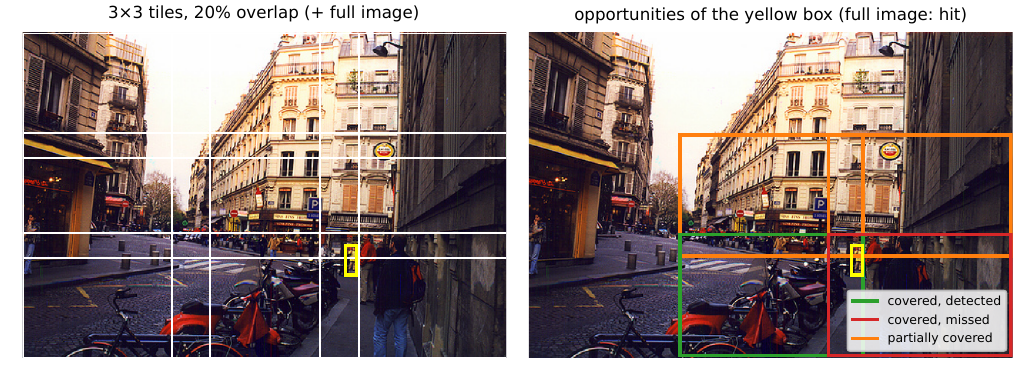}
\caption{Observation opportunities on a real COCO image (val2017 \#356387, CC BY 2.0) with cached MobileNet detections. Left: crops of the $3{\times}3$ configuration. Right: for the yellow box, crops that contain it and reported it (green), contain it but reported nothing (red), or contain only part of it (orange); all other crops cannot see it and carry no evidence. Photograph: F Delventhal, \href{https://www.flickr.com/photos/krossbow/3055048577/}{\emph{April in Paris 1999}} (\href{https://creativecommons.org/licenses/by/2.0/}{CC BY 2.0}), adapted with crop outlines and detection overlays.}
\label{fig:example}
\end{figure}

Small objects are routinely detected by running a detector on overlapping crops of an image and merging the crop-level detections with the full-image ones~\cite{unel2019tiling,akyon2022sahi}; in aerial and surveillance imagery this is standard practice~\cite{zhu2021visdrone,xia2018dota,cheng2023sodasurvey}.
Practitioners change the tiling---the grid, the overlap, whether the full image is added---to trade recall against compute, often per deployment.
The boxes that come out are thresholded or passed to downstream decisions on the strength of their confidence, so the confidence of a merged box should mean the same thing under every tiling.

There are reasons to doubt that it does.
Each crop either contains an object or not, and if it contains the object it either reports it or not, but fusion rules see only the reports.
When each crop is treated as one model of an ensemble, the averaging rules of Weighted Boxes Fusion (WBF)~\cite{solovyev2021wbf} divide by the number of views, so an object seen by one tile and the full image loses about two thirds of its score when a $2{\times}2$ grid becomes a $4{\times}4$ grid; non-maximum suppression (NMS) keeps the maximum over views, including views of upscaled tiles.
Post-hoc calibration~\cite{kuzucu2024calibration,kuppers2020multivariate,gilg2023boxsize} corrects the scores for the configuration it was fit on.
Whether it still holds on another configuration is a question of calibration under shift~\cite{ovadia2019shift,munir2022domainshift}---here a shift of the tiling configuration with images and detector unchanged---that, to our knowledge, has not been evaluated.

This paper is an evaluation study of that question, with one rescoring model as its instrument.
We fix the candidates, the inference and the targets for all methods, fit every calibrator on three tiling configurations, and evaluate on five configurations never used for fitting or selection, under the localisation-aware protocol of~\cite{kuzucu2024calibration} (localisation-aware expected calibration error, LaECE$_0$, and localisation-recall-precision error, LRP); method variants and the strongest baseline were selected on development images only, and the protocol and twelve tests were frozen before the sealed evaluation.
The scope is narrow, and it is a regime in which slicing does not pay off in overall AP: natural-image benchmarks (COCO, PASCAL VOC) as proxies and two frozen COCO-trained detectors that were not trained with slicing, a Faster R-CNN with a MobileNetV3 backbone and FCOS (``MobileNet'' and ``FCOS'' below; \cref{sec:experiments}); aerial data and slicing-trained detectors are left open (\cref{sec:limitations}).

The rescoring model starts from the distinction in \cref{fig:example}: for a candidate box, a view whose crop contains it is an \emph{observation opportunity}, and an opportunity that reported nothing is different from a view that could not see the box.
Development showed that the working part of this idea is to calibrate each view's report by view type and fuse without counts---the per-view calibrate-then-fuse recipe of~\cite{gilg2023boxsize,oksuz2024mocae}, which we call per-view calibration (PVC) and treat as the strongest baseline.
Our model, PVC-M (PVC with miss evidence), adds a second calibration stage (S2) and the fraction of opportunities that missed the box.

Our contributions, with the kind of evidence behind each, are:
(i) \emph{a protocol} for evaluating detection calibration on held-out tiling configurations---shared candidates and inference, an evaluator tested equal to the official one, development-only selection and a freeze record---which we did not find in prior work and which does not depend on the testbed;
(ii) \emph{measurements in this regime} (descriptive, five held-out configurations): raw scores degrade strongly under tiling (LaECE$_0$ \nm{mob.raw.LaECE0.full} to \nm{mob.raw.LaECE0.held} for MobileNet and \nm{fcos.raw.LaECE0.full} to \nm{fcos.raw.LaECE0.held} for FCOS); view-count normalisation makes fused scores depend on irrelevant crops, a property of the rules themselves; and on COCO no calibrated rescoring baseline changes by more than \nm{r3.gap.coco.base.tiled.bound} points between seen and held-out tilings that keep the full image, whereas dropping the full image costs PVC and PVC-M \nm{r3.gap.coco.pvpm.nf.min} to \nm{r3.gap.coco.pvpm.nf.max} points (both larger on VOC in the worst case; supplement);
(iii) \emph{a confirmatory result}: in the twelve frozen tests, all rejecting at Holm-corrected 0.05, PVC-M has lower held-out LaECE$_0$ than PVC (by \nm{test.H1mob.absdiff} / \nm{test.H1fcos.absdiff} points on COCO and \nm{test.H1vocmob.absdiff} / \nm{test.H1vocfcos.absdiff} on VOC, MobileNet / FCOS), than class-wise isotonic calibration and than the frozen gradient-boosted trees, and its LRP is not worse than PVC's on COCO; and
(iv) \emph{a post-hoc account} of what (iii) does and does not show.
The margin over PVC is small (\nm{r3.os.mob.range.abslo} to \nm{r3.os.mob.range.abshi} points for MobileNet, depending on the detections evaluated); S2 produces all of it for FCOS and about half of it for MobileNet, where the miss evidence supplies the rest.
On COCO, S2 also improves the baselines; given S2, the best baseline is within \nm{r3.s2best.within} points of PVC-M in \nm{r3.s2best.nwithin} of the four detector--dataset settings.
PVC-M is ahead of PVC on the absolute-error score LaACE$_0$ of the same protocol and on squared error as well, but its advantage over other calibrators does not carry over to these two per-detection scores: gradient-boosted trees with count features are ahead of it on both, and for FCOS it is near the bottom.
For FCOS the LaECE$_0$ advantage also rests on an association rule that lowers full-image AP from \nm{fcos.raw.AP.full} to \nm{fcos.prop.AP.full}.
Boxes at interior crop borders remain over-confident.
Apart from (i) and the count-normalisation property, every finding is bound to this testbed.

\section{Related work}
\label{sec:related}

\paragraph{Sliced inference and its merging rules.}
Tiling an image into overlapping crops recovers small objects that a detector misses at full-image resolution~\cite{unel2019tiling,akyon2022sahi}; it is standard on aerial and tiny-object benchmarks such as VisDrone, xView, DOTA, SODA and TinyPerson~\cite{zhu2021visdrone,lam2018xview,xia2018dota,cheng2023sodasurvey,yu2020tinyperson}, where crop-based detectors also choose crops by clustering or density~\cite{yang2019clusdet,li2020dmnet}.
SAHI pairs sliced inference with slicing-aided fine-tuning, adds the full-image prediction and merges slices, by default in its library with greedy non-maximum merging on intersection-over-smaller~\cite{akyon2022sahi}; we study inference only.
Later work adapts the number of slices~\cite{zhang2023asahi}, decides where to slice or how to merge across tile borders~\cite{roigated2026,taTM2026}, or reweights clusters of low-confidence tile boxes~\cite{groupevidence2025}.
QASHI combines full, tile and ROI sources with source-scale and crop-boundary reliability terms and cross-source support~\cite{tang2026qashi}; its authors state that the resulting score is used for ranking, not as a calibrated probability.
Soft-NMS~\cite{bodla2017softnms} and WBF~\cite{solovyev2021wbf} are also used to combine views; WBF was designed for ensembles whose members all see the whole image, so one crop per ``model'' is an adaptation.
None of these works evaluates whether the merged confidence stays calibrated when the tiling changes; we use them, or re-implementations of their default rules, as baselines.

\paragraph{Calibration of object detectors.}
K\"uppers \etal define detection calibration conditioned on box position and size and introduce the detection expected calibration error (D-ECE)~\cite{kuppers2020multivariate}.
Oksuz \etal~\cite{oksuz2023saod} and Kuzucu \etal~\cite{kuzucu2024calibration} replace binary targets by localisation-aware IoU targets, show that thresholds must be chosen jointly with the calibrator, and propose LaECE$_0$ and its average-absolute-error counterpart LaACE$_0$ together with LRP~\cite{oksuz2018lrp,oksuz2020lrp} at LRP-optimal operating thresholds; their class-wise Platt~\cite{platt1999} and isotonic~\cite{zadrozny2002isotonic} calibrators are strong post-hoc baselines.
Gilg \etal show a box-size confidence bias and that calibrating each test-time augmentation before fusion beats calibrating the fused output~\cite{gilg2023boxsize}; MoCaE calibrates each expert of a detector ensemble before merging~\cite{oksuz2024mocae}; ProbEn fuses modalities by summing calibrated log-odds and treats a missing modality as no evidence~\cite{chen2022proben}.
Calibration degrades under distribution shift for classifiers~\cite{ovadia2019shift} and detectors~\cite{munir2022domainshift,pathiraja2023mccl}; a change of tiling configuration is a shift of this kind that leaves the images and the detector unchanged.

\paragraph{Absence of evidence versus evidence of absence.}
A view that does not contain an object and a view that contains it but returns nothing are both silent.
Separating the two is an established principle elsewhere: occupancy mapping and inverse sensor models distinguish free from unobserved space~\cite{elfes1989occupancy,thrun2005probrob}, visibility-aware 3D detection exploits it~\cite{hu2020visibility}, and the missing-data literature distinguishes mechanisms of missingness~\cite{rubin1976missing}.
In 2D fusion the distinction is usually not made: WBF's averaging rules count every view (\cref{sec:method}), and per-view calibration~\cite{gilg2023boxsize,oksuz2024mocae} fuses calibrated views by a fixed rule.
In our searches (up to November 2026; queries in the supplement) we did not find a 2D sliced-detection method that conditions a box's evidence on the set of views able to observe it, nor an evaluation of detection calibration on tiling configurations held out from fitting.

\section{Problem and method}
\label{sec:method}

\paragraph{Sliced inference.}
A tiling configuration $\mathcal V$ is a set of crop rectangles $R_v$ of an image, here the tiles of a $g{\times}g$ grid with overlap $o$, with or without the full image.
A frozen detector is run once per crop; its detections are clipped to the crop and mapped to image coordinates.
All rescoring methods share one frozen candidate set: class-aware greedy NMS (IoU 0.55) over the detections of all views of the configuration, top 100 candidates per image by raw score.
Each candidate $b$ keeps its representative's raw score $s_b$ (the maximum over the cluster), so the geometry, the candidate set and the inference are identical for every rescoring method, and only the scores differ.
Methods that change geometry (Soft-NMS, WBF, SAHI merging) are evaluated as a separate block on the same per-view detections.

\paragraph{Target and operating point.}
We follow Kuzucu \etal~\cite{kuzucu2024calibration}: a detection's target is the IoU of its one-to-one match at TP-validation threshold $\tau{=}0$ (0 for a false positive), and every method is evaluated at its own class-wise LRP-optimal thresholds chosen on calibration images.
LaECE$_0$ is the class-averaged, bin-weighted absolute gap between mean confidence and mean target IoU (25 bins), so 10 means that confidence and realised localisation quality differ by 0.10 on average; it is the primary metric of the frozen tests.
LaACE$_0$ is the class-averaged mean absolute difference between each detection's confidence and its target; it is not a pure calibration measure, since a score that is calibrated on average but separates good from bad detections poorly has a low LaECE$_0$ and a high LaACE$_0$.
After unsealing we added MSE$_0$, its squared-error counterpart: squared error is a proper score for an expected value~\cite{gneiting2007scoring} and splits into reliability, resolution and a data term~\cite{murphy1973partition}.
LRP~\cite{oksuz2018lrp,oksuz2020lrp} is the class-averaged error over false positives, false negatives and the localisation error of true positives (0 is perfect, 100 is worst).
All of these are computed on the same thresholded detections; COCO AP is reported on unthresholded detections.
A calibrated score here estimates the expected localisation quality of a detection that survives the operating threshold, which is calibration in the forecasting sense~\cite{gneiting2007calibration} for an IoU target and not the probability that an object exists; it is assessed only above each arm's operating thresholds.

\paragraph{Why view counts are a fragile signal.}
With one crop per ``model'' and the confidence options of the WBF authors' \texttt{ensemble\_boxes} package, WBF's default score is $\sum_i s_i/T$ for $T$ views, its box-and-model variant is $\bar s\,m/T$ for $m$ contributing views, and its absent-model-aware variant divides by the cluster size plus the number of absent views, which again equals $T$ when each view contributes one box; only the max variant is count-free~\cite{solovyev2021wbf}.
For a small object visible in one tile and in the full image, moving from a $2{\times}2$ to a $4{\times}4$ grid raises $T$ from 5 to 17 and shrinks the default score roughly threefold although nothing about the object changed.
A view that cannot see the object is counted in $T$ exactly like a view that saw it and missed it, and a learned calibrator that receives such counts as features can inherit the dependence on the configurations it was fit on.

\paragraph{Observation opportunities.}
For candidate $b$ and view $v$ let $\mathrm{cov}_v(b)=|b\cap R_v|/|b|$.
View $v$ is an \emph{observation opportunity} for $b$ if $\mathrm{cov}_v(b)\ge\kappa$ ($\kappa{=}0.9$); $\mathcal O(b)$ denotes this set.
Views with $0.1<\mathrm{cov}_v(b)<\kappa$ are \emph{partial}; the remaining views are \emph{uncovered} and carry no evidence about $b$.
For $v\in\mathcal O(b)$ we record
the hit indicator $h_v$ and score $z_v$ (logit of the best same-class detection of $v$ with IoU $\ge0.5$ to $b$; $h_v{=}0$ if none),
a size term $a_v$,
the interior-edge margin $e_v$ of $b$ in $R_v$ (distance to the nearest crop side that is not an image side, divided by the shorter crop side; 1 for the full view),
and the full-view flag $f_v$.
In the candidate's own source view this best detection can be a stronger neighbour instead of the candidate itself, because the association threshold (0.5) is below the NMS threshold (0.55); \cref{sec:posthoc} examines the consequence.
$h_v{=}0$ for $v\in\mathcal O(b)$ is a covered-but-missed observation, negative evidence that WBF and probabilistic ensembling~\cite{chen2022proben} do not separate from non-coverage.
Coverage is computed from the predicted box, so it is a proxy (\cref{sec:limitations}).

\paragraph{Per-view calibration with miss evidence (PVC-M).}
The model has three steps, none of which uses a view count.
\emph{(i) Calibrate each observation (PVC).} Each view $v$ that reported a same-class detection with IoU $\ge0.5$ to $b$ contributes its score $s_v$. Views are of three types $t(v)$: the full image, a tile with $b$ away from interior crop borders, and a tile with $e_v<0.08$. For each type an isotonic map $g_t$ is fit from $s_v$ to the candidate's target, with the rows of a candidate sharing a total weight of one, and the candidate keeps the best calibrated observation,
\begin{equation}
q(b)=\max_{v:\,h_v=1} g_{t(v)}(s_v).
\label{eq:pv}
\end{equation}
This step is the per-view calibrate-then-fuse rule of~\cite{gilg2023boxsize,oksuz2024mocae} adapted to crops. It needs no opportunity set, and it is our strongest baseline (PVC).
\emph{(ii) Use the misses.} The miss fraction $\mu(b)=|\{v\in\mathcal O(b):h_v=0\}|/|\mathcal O(b)|$ (zero if $\mathcal O(b)=\emptyset$) is the share of views that had the opportunity to see $b$ and did not report it; uncovered views do not enter it, and it is a ratio, not a count. This is the only place where the opportunity set is used.
\emph{(iii) Combine and recalibrate.}
\begin{equation}
p(b)=\phi\big(\sigma(\beta_0+\beta_1\,\mathrm{logit}\,q(b)+\beta_2\,\mu(b)+\beta_3\,\mu(b)\,\mathrm{logit}\,q(b))\big),
\label{eq:ocea}
\end{equation}
where the logistic part is fit with the fractional IoU target and $\phi$ is a final isotonic map fit on its outputs.
Adding an uncovered view changes neither $q$ nor $\mu$; duplicating a covering view leaves $q$ unchanged and moves $\mu$ only if the duplicate's outcome differs from the average.
All maps are fit in seconds on a CPU.
We call the logistic map and $\phi$ with $\beta_2{=}\beta_3{=}0$ the \emph{second stage} (S2); ``PVC + S2'' is PVC-M without the miss term, and S2 can be appended to any calibrator (\cref{sec:posthoc}).

Earlier variants (a per-view logistic observation model over the opportunity set, \emph{Opp-LR}) and the choice among them on development data are described in the supplement.

\section{Experimental protocol}
\label{sec:experiments}

\paragraph{Detectors, data and roles.}
Two frozen torchvision detectors~\cite{torchvision2016,paszke2019pytorch} with COCO weights are used without any training: Faster R-CNN~\cite{ren2015fasterrcnn} with a MobileNetV3-Large-320 FPN backbone~\cite{howard2019mobilenetv3,lin2017fpn} (two-stage, 320-pixel input; ``MobileNet'' below) and FCOS~\cite{tian2019fcos} with a ResNet-50 FPN backbone (one-stage, 800-pixel input; ``FCOS'' below).
The two differ in architecture, backbone and input resolution at once, so a difference between them cannot be attributed to any one of these properties.
The first source is COCO val2017~\cite{lin2014coco}, split by a hash of the image id into calibration (973 images), development (1008) and sealed (3019) roles; every crop and configuration of an image inherits the image's role.
For the slower FCOS the first 500 development and 1500 sealed images (by id, fixed before any result) are used.
The second source is PASCAL VOC2007 test~\cite{everingham2010voc} (4952 images, split by a separate hash), with its 20 classes mapped one-to-one to COCO categories and \emph{difficult} objects treated as crowd regions (ignored); detector outputs for the other 60 COCO classes are dropped.
Calibrators and thresholds are fit on COCO only and applied unchanged to the VOC sealed role (\nm{vmob.nimages} images for MobileNet, the first \nm{vfcos.nimages} by id for FCOS); no VOC image is used for fitting.
VOC shares its categories and photographic style with COCO, so this is a mild dataset shift.
These are protocol subsets of val2017 and VOC2007 test, not official test-server results.
Neither detector was fine-tuned on crops, although slicing-aided fine-tuning is part of SAHI~\cite{akyon2022sahi}; all conclusions concern detectors not trained with slicing.

\paragraph{Tiling configurations.}
Each image is processed once per unique crop of eight configurations (``families'' in the code): seen \{\texttt{full}, \texttt{g2o20}, \texttt{g3o20}\} and held-out \{\texttt{g2o40}, \texttt{g3o40}, \texttt{g4o25}, \texttt{g3o20\_nf}, \texttt{ms23}\}, where \texttt{g}$k$\texttt{o}$xx$ is a $k{\times}k$ grid with $xx$\% overlap plus the full image, \texttt{\_nf} omits the full image and \texttt{ms23} is the union of the $2{\times}2$ and $3{\times}3$ grids (two tile scales).
Configurations share cached views, so no method gets more inference than another; per-view GPU time is measured and reported as cost.

\paragraph{Baselines.}
Rescoring baselines on the shared candidates (details in the supplement): raw NMS scores; Platt and isotonic calibration, pooled, class-wise and with the two-threshold recipe of~\cite{kuzucu2024calibration}; size-conditional isotonic~\cite{gilg2023boxsize}; logistic-regression (LR) calibrators on position, size, edge and source-view features~\cite{kuppers2020multivariate}; a QASHI-style rule~\cite{tang2026qashi}; an LR on view counts; a coverage-gated LR; gradient-boosted trees (GBM) on all features including counts; and PVC.
Geometry-changing baselines on the same per-view detections: Soft-NMS, four WBF confidence variants and SAHI merging, each raw and calibrated.

\paragraph{Protocol.}
Every rescoring and fused-score calibrator is fit on calibration images of the three seen configurations with equal weight per configuration, using the IoU target of \cref{sec:method}, and gets class-wise LRP-optimal operating thresholds from its own calibrated calibration scores~\cite{kuzucu2024calibration}.
Variants of the proposed model and the strongest baseline were chosen on development images only, by evaluating on the seen configurations and by leave-one-seen-configuration-out fits.
No hyperparameter of any arm was searched: the settings of the learned baselines (supplement) and of the proposed model were fixed a priori, and development data were used only to choose among model variants.
The protocol, the selected arms and the confirmatory tests were then frozen before any held-out configuration or sealed image was evaluated; arms evaluated in that frozen run are called \emph{frozen arms}, and the baselines among them (not the variants of our own model, such as PVC + S2) \emph{frozen baselines}.
The freeze is a hash-stamped record kept with the code (supplement), not an external registration; a reader can check it against the research artifact files but not its date.

\paragraph{Metrics and statistics.}
Our implementation of LaECE$_0$, LaACE$_0$, LRP and its components, D-ECE~\cite{kuppers2020multivariate} and the LRP-optimal thresholds matches the official evaluator of~\cite{kuzucu2024calibration} to $10^{-9}$ on cached detections, and our AP and small-object AP (AP$_\text{S}$) match pycocotools to $10^{-6}$ (unit tests in the code).
Tests use a paired image bootstrap~\cite{efron1994bootstrap} ($B{=}1000$, the same draws for all arms and configurations) with calibrators and thresholds held fixed; variability from refitting the calibrators is assessed separately (\cref{sec:results}).
The twelve frozen tests compare PVC-M with a comparator on the held-out mean: H1, lower LaECE$_0$ than PVC (four detector--dataset settings); H2, LRP not worse than PVC's by more than 0.5 (COCO, two settings); H3, lower LaECE$_0$ than class-wise isotonic calibration, the best calibrator without view information on development data (four settings); H4, lower LaECE$_0$ than GBM (COCO, two settings).
They are corrected with Holm's procedure~\cite{holm1979} and are not independent: they share two fitted proposed models and the same images.
The non-inferiority margin of H2 was fixed in the freeze as a tolerance we considered negligible, without an external reference; the observed differences are below zero, so the conclusion does not depend on it.
\emph{Evidence levels.} ``Confirmatory'' refers to these twelve tests only; all other comparisons on sealed data are descriptive, and analyses marked \emph{post-hoc} were designed after the sealed results were known.
Post-hoc contrasts reuse the frozen bootstrap seed, so their draws are paired with the frozen ones; we give the bootstrap standard error (SE, calibrators fixed) and, where available, the spread over 20 calibrator refits.

\section{Results}
\label{sec:results}
All numbers are $\times100$ on sealed images; ``held-out'' is the mean over the five held-out configurations unless a configuration is named, and pairs of numbers are MobileNet / FCOS.
Each paragraph names its evidence level (\cref{sec:experiments}); comparative calibration statements refer to LaECE$_0$ unless another score is named.

\paragraph{Slicing in this testbed (descriptive).}
COCO and VOC are not a regime where slicing is known to pay off: with raw scores, tiling lowers overall AP (full image \nm{mob.raw.AP.full} / \nm{fcos.raw.AP.full}, held-out \nm{mob.raw.AP.held} / \nm{fcos.raw.AP.held}); confident false positives on upscaled tiles are a plausible cause that we did not isolate.
It raises small-object AP for MobileNet (AP$_\text{S}$ \nm{mob.raw.APs.full} to \nm{mob.raw.APs.held}) but not for FCOS (\nm{fcos.raw.APs.full} to \nm{fcos.raw.APs.held}).
Rescoring recovers part of the loss (frozen GBM: held-out AP \nm{mob.gbm.AP.held} / \nm{fcos.gbm.AP.held}); the calibration findings below should be read with this in mind.

\begin{figure}[!htbp]
\centering
\includegraphics[width=\linewidth]{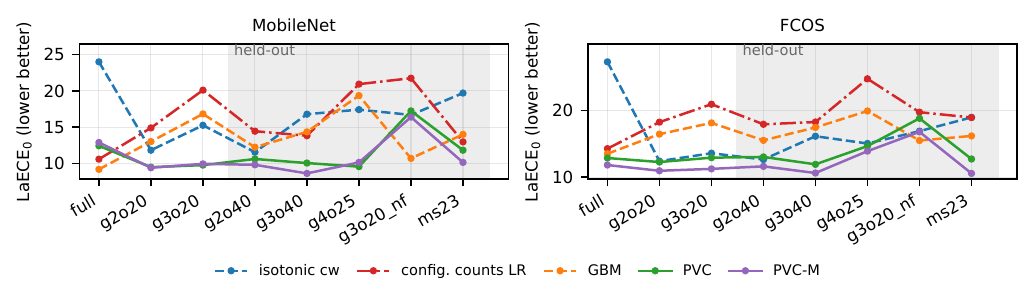}
\caption{LaECE$_0$ per tiling configuration on COCO sealed images; the shaded configurations were never used for fitting or selection. Raw NMS scores are not drawn (held-out means \nm{mob.raw.LaECE0.held} and \nm{fcos.raw.LaECE0.held}, Tab.~\ref{tab:main}); AP per configuration is in the supplement.}
\label{fig:families}
\end{figure}

\paragraph{Tiling shift and view counts (descriptive; the like-with-like comparison is post-hoc).}
Raw NMS scores are poorly calibrated on the full image and much worse with tiles (\cref{fig:families}): LaECE$_0$ rises from \nm{mob.raw.LaECE0.full} / \nm{fcos.raw.LaECE0.full} to \nm{mob.raw.LaECE0.held} / \nm{fcos.raw.LaECE0.held}.
Rules that normalise by the number of views make a box's score depend on crops that cannot see it.
This follows from their definition (\cref{sec:method}) and does not depend on the testbed; a control confirms it: adding one empty corner crop changes \nm{ctl.fcos.wbfavg.empty.frac}--\nm{ctl.mob.wbfavg.empty.frac}\% of WBF-average scores (supplement), whereas NMS, class-wise calibration and PVC are unchanged.
For learned calibrators the shift is smaller than we expected.
An LR on view counts, the worst calibrator in development fits, reaches \nm{mob.cfg.LaECE0.g4o25} / \nm{fcos.cfg.LaECE0.g4o25} on the 17-view \texttt{g4o25} but \nm{mob.cfg.LaECE0.ms23} / \nm{fcos.cfg.LaECE0.ms23} on the 14-view \texttt{ms23}, against \nm{mob.cfg.LaECE0.seen} / \nm{fcos.cfg.LaECE0.seen} on seen configurations: more views do not by themselves break it.
Comparing like with like---the two seen tiled configurations against the four held-out configurations that keep the full image---none of the \nm{r3.gap.mob.nbase} calibrated rescoring baselines, frozen or post-hoc, changes by more than \nm{r3.gap.coco.base.tiled.maxabs} points on COCO, and PVC, PVC + S2 and PVC-M change by less than one (\cref{tab:gap}); on VOC the largest change is \nm{r3.gap.voc.base.tiled.maxabs} (the frozen QASHI-style rule) and \nm{r3.gap.voc.base.tiled.second} otherwise.
Dropping the full image is a different matter: against \texttt{g3o20}, its counterpart with the full image, \texttt{g3o20\_nf} costs PVC, PVC + S2 and PVC-M between \nm{r3.gap.coco.pvfam.nf.min} and \nm{r3.gap.coco.pvfam.nf.max} points on COCO.
Both statements are about five held-out configurations and say nothing about tilings outside their range.

\begin{table}[!htbp]
\centering
\scriptsize
\setlength{\tabcolsep}{1.3pt}
\begin{adjustbox}{max width=\linewidth}\begin{tabular}{lllrrrrc}
\toprule
Data & Det. & Test: comparator, metric & $\Delta$ & $\bar\Delta^*$ & pct.\ 95\%$^*$ & $p_\text{Holm}$ & \\
\midrule
COCO & MobileNet & H1: PVC, LaECE$_0$ & -0.84 & -0.68 & [-0.97, -0.39] & 0.012 & \checkmark\\
COCO & MobileNet & H2: PVC, LRP (NI) & -0.56 & -0.56 & [-0.69, -0.42] & 0.012 & \checkmark\\
COCO & MobileNet & H3: iso.\ cw, LaECE$_0$ & -5.40 & -3.71 & [-4.42, -3.01] & 0.012 & \checkmark\\
COCO & MobileNet & H4: GBM$^\dagger$, LaECE$_0$ & -3.10 & -2.67 & [-3.11, -2.19] & 0.012 & \checkmark\\
VOC & MobileNet & H1: PVC, LaECE$_0$ & -2.00 & -1.92 & [-2.38, -1.48] & 0.012 & \checkmark\\
VOC & MobileNet & H3: iso.\ cw, LaECE$_0$ & -10.53 & -9.32 & [-10.10, -8.50] & 0.012 & \checkmark\\
COCO & FCOS & H1: PVC, LaECE$_0$ & -1.53 & -1.64 & [-2.12, -1.12] & 0.012 & \checkmark\\
COCO & FCOS & H2: PVC, LRP (NI) & -0.59 & -0.60 & [-0.80, -0.41] & 0.012 & \checkmark\\
COCO & FCOS & H3: iso.\ cw, LaECE$_0$ & -3.24 & -1.69 & [-2.57, -0.73] & 0.012 & \checkmark\\
COCO & FCOS & H4: GBM$^\dagger$, LaECE$_0$ & -4.21 & -4.19 & [-4.91, -3.39] & 0.012 & \checkmark\\
VOC & FCOS & H1: PVC, LaECE$_0$ & -1.93 & -1.91 & [-2.56, -1.16] & 0.012 & \checkmark\\
VOC & FCOS & H3: iso.\ cw, LaECE$_0$ & -6.10 & -5.12 & [-6.41, -3.92] & 0.012 & \checkmark\\
\bottomrule
\end{tabular}\end{adjustbox}
\caption{Frozen confirmatory tests on sealed images: PVC-M minus comparator, mean over the five held-out configurations ($\times100$; negative is better). $\Delta$: point estimate; $\bar\Delta^*$ and pct.\ 95\%$^*$: mean and percentile interval of the paired image bootstrap ($B{=}1000$) whose draws define the one-sided $p$ (NI: non-inferiority margin 0.5). The interval describes these draws, which are shifted towards zero for binned errors, and is not a confidence interval for $\Delta$ (supplement). All tests reach the smallest attainable Holm-adjusted $p$. $^\dagger$: frozen GBM with defective source-view features (Sec.~\ref{sec:posthoc}). \checkmark: null rejected at 0.05.}
\label{tab:tests}
\end{table}

\begin{table}[!htbp]
\centering
\small
\setlength{\tabcolsep}{2.5pt}
\begin{adjustbox}{max width=\linewidth}\begin{tabular}{lrrrrrrrrrrrr}
\toprule
 & \multicolumn{6}{c}{MobileNet} & \multicolumn{6}{c}{FCOS}\\
\cmidrule(lr){2-7}\cmidrule(lr){8-13}
 & \multicolumn{3}{c}{LaECE$_0\downarrow$} & & &  & \multicolumn{3}{c}{LaECE$_0\downarrow$}\\
Method & seen & held-out & worst & LaACE$_0\downarrow$ & LRP$\downarrow$ & AP$\uparrow$ & seen & held-out & worst & LaACE$_0\downarrow$ & LRP$\downarrow$ & AP$\uparrow$\\
\midrule
NMS, raw score & 44.6 & 60.2 & 64.6 & 60.8 & 84.1 & 13.8 & 27.0 & 39.4 & 43.7 & 45.5 & 77.6 & 23.7\\
Platt, class-wise & 18.7 & 16.3 & 18.5 & 28.2 & 84.1 & 13.8 & 21.0 & 17.1 & 18.3 & 29.8 & 77.6 & 23.7\\
Isotonic, class-wise & 17.0 & 16.4 & 19.7 & 30.1 & 84.1 & 13.8 & 17.8 & 15.9 & 19.0 & 31.5 & 77.6 & 23.7\\
Two-threshold isotonic~\cite{kuzucu2024calibration} & 17.1 & 16.4 & 19.7 & 30.1 & 84.1 & 11.5 & 17.8 & 16.0 & 19.0 & 31.5 & 77.6 & 19.5\\
Size-conditional isotonic~\cite{gilg2023boxsize} & 19.1 & 14.6 & 16.0 & 29.7 & 84.2 & 13.9 & 21.1 & 15.4 & 16.4 & 31.0 & 78.1 & 23.4\\
Source-conditional LR$^\dagger$ & 14.3 & 16.0 & 23.3 & 27.2 & 82.4 & 17.6 & 17.1 & 17.5 & 23.1 & 28.9 & 73.2 & 29.2\\
QASHI-style rule + Platt$^\dagger$ & 23.0 & 15.5 & 17.6 & 26.2 & 83.1 & 13.9 & 26.9 & 15.6 & 17.6 & \textbf{27.4} & 77.4 & 24.5\\
\midrule
Configuration counts LR & 15.2 & 16.8 & 21.7 & 28.1 & 82.9 & 15.1 & 17.8 & 19.9 & 24.8 & 31.3 & 78.5 & 23.1\\
Coverage-gated LR$^\dagger$ & 14.1 & 15.6 & 20.2 & 25.8 & 77.9 & 20.0 & 17.5 & 19.2 & 23.4 & 28.9 & 69.2 & 31.7\\
GBM, all features$^\dagger$ & 13.0 & 14.1 & 19.4 & 26.9 & 75.5 & 20.6 & 16.0 & 16.9 & 19.9 & 29.5 & 67.2 & 32.2\\
\midrule
PVC (per-view isotonic, max fusion) & \textbf{10.6} & 11.9 & 17.3 & 27.4 & 79.0 & 19.2 & 12.7 & 14.2 & 18.8 & 34.4 & 74.1 & 26.9\\
PVC + S2 (PVC-M without miss term) & 11.0 & 11.6 & 18.6 & 27.3 & 79.0 & 19.2 & 11.5 & 12.8 & 17.9 & 32.7 & 74.1 & 26.9\\
\textbf{PVC-M (proposed)} & 10.8 & 11.0 & 16.4 & 27.2 & 78.5 & 19.6 & \textbf{11.4} & \textbf{12.7} & 16.8 & 32.7 & 73.5 & 27.6\\
\midrule
\multicolumn{13}{l}{\emph{Post-hoc, after the sealed results were known (Sec.~\ref{sec:posthoc})}}\\
Coverage-gated LR$^\ddagger$ & 13.4 & 13.6 & 16.4 & \textbf{24.8} & 77.2 & 20.4 & 17.5 & 17.3 & 17.6 & 27.8 & 67.9 & 32.5\\
GBM$^\ddagger$ & 13.0 & 13.2 & 18.8 & 26.5 & \textbf{75.5} & \textbf{21.2} & 16.1 & 17.4 & 20.6 & 29.5 & \textbf{66.5} & \textbf{32.8}\\
QASHI-style rule + Platt$^\ddagger$ + S2 & 13.4 & \textbf{10.9} & \textbf{12.4} & 27.3 & 79.2 & 17.3 & 20.3 & 14.3 & \textbf{15.5} & 29.2 & 72.8 & 29.5\\
GBM$^\ddagger$ + S2 & 12.4 & 12.5 & 18.0 & 26.1 & \textbf{75.5} & 21.2 & 15.2 & 16.2 & 19.3 & 28.8 & \textbf{66.5} & 32.8\\
PVC-M, own score & 10.7 & 11.0 & 16.0 & 27.2 & 78.4 & 19.6 & 15.8 & 15.2 & 20.2 & 31.7 & 71.9 & 29.0\\
\bottomrule
\end{tabular}\end{adjustbox}
\caption{COCO sealed images. LaECE$_0$ averaged over the three seen and the five held-out configurations and on the worst held-out configuration; LaACE$_0$, LRP and AP averaged over the held-out configurations ($\times100$). Calibration metrics on detections above each arm\textquotesingle s LRP-optimal thresholds, AP on unthresholded detections; best per column in bold. $^\dagger$: frozen arm with one or two defective source-view features; $^\ddagger$: corrected features (post-hoc, Sec.~\ref{sec:posthoc}); S2: second calibration stage of PVC-M added to the arm (post-hoc). ``Own score\textquotesingle\textquotesingle: the candidate keeps its own score in its source view (Sec.~\ref{sec:posthoc}); its FCOS LaECE$_0$ with the frozen fit lies above the range of 20 refits (supplement).}
\label{tab:main}
\end{table}

\paragraph{Confirmatory tests.}
\Cref{tab:tests} lists the twelve frozen tests; all reject.
PVC-M has lower held-out LaECE$_0$ than PVC on COCO (\nm{test.H1mob.diff} / \nm{test.H1fcos.diff}) and on VOC (\nm{test.H1vocmob.diff} / \nm{test.H1vocfcos.diff}), its LRP is not worse on COCO (H2), and its LaECE$_0$ is lower than that of class-wise isotonic calibration (H3) and of the frozen GBM (H4).
On sealed data size-conditional isotonic is the better calibrator without view information; PVC-M is below it by \nm{r3.ct.mob.size.LaECE0.absd} / \nm{r3.ct.fcos.size.LaECE0.absd} (descriptive).
\Cref{tab:main} gives the comparison: PVC-M is below every frozen rescoring baseline in held-out LaECE$_0$, on VOC as well (supplement), where its own ablation PVC + S2 is lower for FCOS.
The table also reports LaACE$_0$, for which no test was frozen and which is discussed below.

\paragraph{Per-configuration evidence (descriptive).}
The confirmatory quantity is a mean over five fixed configurations; \cref{tab:percfg} (supplement) reports each one.
PVC-M is ahead of PVC in \nm{r1.pc.wins.total} of \nm{r1.pc.wins.of} held-out configuration--setting pairs; the exception is \texttt{g4o25} for MobileNet on COCO, where PVC is better by \nm{r1.pc.mob.g4o25.absd}, and \texttt{g4o25}, the configuration with the most views, is where the advantage is smallest in all four settings.
On the full image alone PVC is the better of the two for MobileNet (by \nm{r1.pc.mob.full.absd} on COCO and \nm{r1.pc.vmob.full.absd} on VOC).
Without the full image (\texttt{g3o20\_nf}) PVC-M is at \nm{mob.prop.LaECE0.g3o20nf} / \nm{fcos.prop.LaECE0.g3o20nf} and PVC at \nm{mob.pv.LaECE0.g3o20nf} / \nm{fcos.pv.LaECE0.g3o20nf}, their worst configuration; size-conditional isotonic (\nm{mob.size.LaECE0.g3o20nf} / \nm{fcos.size.LaECE0.g3o20nf}) and the frozen GBM (\nm{mob.gbm.LaECE0.g3o20nf} / \nm{fcos.gbm.LaECE0.g3o20nf}) are better there; whether fitting on such a configuration repairs this was not tested.

\paragraph{Stability of the margin (post-hoc).}
On development data (leave-one-configuration-out) the pooled selection score put PVC slightly ahead of PVC-M (\nm{dev.perviewiso.score} vs.\ \nm{dev.pvmissnosize.score}): PVC-M was behind for MobileNet (\nm{dev.pvmissnosize.mob} vs.\ \nm{dev.perviewiso.mob}) and ahead for FCOS (\nm{dev.pvmissnosize.fcos} vs.\ \nm{dev.perviewiso.fcos}).
Development thus agreed with the sealed sign for FCOS only; these are point estimates without intervals, and we have no explanation for the MobileNet reversal.
Refitting calibrators and thresholds on 20 bootstrap resamples of the calibration images, PVC-M's held-out LaECE$_0$ is lower than PVC's in \nm{r3.rf.mob.h1.neg} of the 20 refits for MobileNet and in \nm{r3.rf.fcos.h1.neg} for FCOS; the mean difference is \nm{r3.rf.mob.h1.mean1} / \nm{r3.rf.fcos.h1.mean1} (SD \nm{r3.rf.mob.h1.sd1} / \nm{r3.rf.fcos.h1.sd1}).
The size of the margin depends on which detections are evaluated (\cref{tab:opset}; COCO only).
With the frozen fit it is \nm{r3.os.mob.own.d} / \nm{r3.os.fcos.own.d} when each arm keeps its own detections, \nm{r3.os.mob.pv.d} / \nm{r3.os.fcos.pv.d} on the detections kept by PVC's thresholds and \nm{r3.os.mob.prop.d} / \nm{r3.os.fcos.prop.d} on those kept by PVC-M's (bootstrap SE at most \nm{r3.os.maxse}); the refit means on the two shared sets are \nm{r3.rf.mob.h1.pvset.mean1} and \nm{r3.rf.mob.h1.propset.mean1} for MobileNet and \nm{r3.rf.fcos.h1.pvset.mean1} and \nm{r3.rf.fcos.h1.propset.mean1} for FCOS.
For MobileNet the margin is thus between about \nm{r3.os.mob.range.abslo} and \nm{r3.os.mob.range.abshi} points, and part of the larger figure comes from PVC-M retaining a different set of detections; for FCOS it is between \nm{r3.os.fcos.range.abslo} and \nm{r3.os.fcos.range.abshi} on every set with the frozen fit.

\paragraph{What produces the margin (post-hoc).}
Across the 20 refits, S2 alone changes held-out LaECE$_0$ by \nm{r3.rf.mob.stage2.mean1} / \nm{r3.rf.fcos.stage2.mean1} relative to PVC (lower in \nm{r3.rf.mob.stage2.neg} refits for MobileNet and \nm{r3.rf.fcos.stage2.neg} for FCOS), and the miss fraction adds \nm{r3.rf.mob.miss.mean1} / \nm{r3.rf.fcos.miss.mean1} (lower in \nm{r3.rf.mob.miss.neg} and \nm{r3.rf.fcos.miss.neg} refits).
The covered-but-missed evidence thus accounts for about half of a small margin for MobileNet when each arm keeps its own detections, for less on PVC's detections (\nm{r3.rf.mob.miss.pvset.mean1}), and for none of it for FCOS, where the whole margin is S2.

\paragraph{Other scores and ranking (post-hoc).}
Against PVC, PVC-M is also lower on LaACE$_0$ and on squared error in all four settings (supplement), but its advantage over the other calibrators does not carry over to these per-detection scores.
For MobileNet PVC-M's LaACE$_0$ is \nm{mob.prop.LaACE0.held}, against \nm{mob.covfx.LaACE0.held} to \nm{mob.iso.LaACE0.held} for the other calibrated arms of \cref{tab:main}.
For FCOS the PVC-based arms have the highest LaACE$_0$ of all calibrated arms in \cref{tab:main} (\nm{fcos.propown.LaACE0.held} to \nm{fcos.pv.LaACE0.held}, against \nm{fcos.qashi.LaACE0.held} to \nm{fcos.iso.LaACE0.held} for the others), and of the \nm{r3.rank.fcos.LaACE0.of} other calibrated rescoring arms in the supplement \nm{r3.rank.fcos.LaACE0.nbetter} have lower LaACE$_0$ and \nm{r3.rank.fcos.MSE0.nbetter} lower MSE$_0$ than PVC-M (\nm{r3.rank.mob.LaACE0.nbetter} and \nm{r3.rank.mob.MSE0.nbetter} for MobileNet).
The GBM arms and the corrected coverage-gated LR are ahead of PVC-M on both scores (the LR on view counts alone is not): the corrected GBM with S2 (GBM$^\ddagger$ + S2, \cref{sec:posthoc}) by \nm{r3.rf.mob.gbmfxs2.MSE0.absmean1} / \nm{r3.rf.fcos.gbmfxs2.MSE0.absmean1} in MSE$_0$ in all 20 refits.
The binned decomposition of the squared error~\cite{murphy1973partition} (supplement) gives a reading.
PVC-M's reliability term, which is what LaECE$_0$ measures, is the smallest of the decomposed arms for FCOS and tied for smallest for MobileNet (\nm{r3.rr.mob.pvmissnosize.rel} / \nm{r3.rr.fcos.pvmissnosize.rel}, against \nm{r3.rr.mob.gbmallfxs2.rel} / \nm{r3.rr.fcos.gbmallfxs2.rel} for GBM$^\ddagger$ + S2); GBM$^\ddagger$ + S2 separates good from bad detections better and operates at thresholds that retain fewer false positives (true positives are \nm{r3.rr.mob.gbmallfxs2.tp} / \nm{r3.rr.fcos.gbmallfxs2.tp}\% of its retained detections, against \nm{r3.rr.mob.pvmissnosize.tp} / \nm{r3.rr.fcos.pvmissnosize.tp}\%).
It also reaches higher AP (\nm{mob.gbmfxs2.AP.held} / \nm{fcos.gbmfxs2.AP.held} against \nm{mob.prop.AP.held} / \nm{fcos.prop.AP.held}) and lower LRP.
On D-ECE, a binned error against precision at IoU 0.5, PVC-M is above PVC in all four settings and, on COCO, well above class-wise isotonic (\nm{mob.prop.DECE.held} / \nm{fcos.prop.DECE.held} against \nm{mob.iso.DECE.held} / \nm{fcos.iso.DECE.held}).
PVC-M's advantage is thus one of binned agreement with the IoU target, not of scoring individual detections; we did not evaluate combinations of the two kinds of arm.

\paragraph{Remaining error and fusion rules (descriptive).}
Boxes whose NMS representative comes from a tile near an interior crop border---about a third of PVC-M's retained detections for MobileNet and a quarter for FCOS---are over-confident for PVC-M (signed gap \nm{dec.mob.prop.border.gap} / \nm{dec.fcos.prop.border.gap}) and for PVC, raw scores and class-wise isotonic; a post-hoc term for the source-view type reduces this without removing it (supplement).
Calibrated Soft-NMS and WBF stay above PVC-M in held-out LaECE$_0$.
SAHI's greedy merging at our 0.01 score floor is outside its usual regime (it collapses for FCOS); at its default 0.3 threshold, added post-hoc, it reaches held-out AP \nm{mob.sahit.AP.held} / \nm{fcos.sahit.AP.held} and, calibrated, LaECE$_0$ \nm{mob.sahitiso.LaECE0.held} / \nm{fcos.sahitiso.LaECE0.held}.

\subsection{Post-hoc analyses}
\label{sec:posthoc}
Everything in this subsection was run after the sealed results were known, on cached detections; no frozen number changes.

\paragraph{Corrected baseline features.}
After the freeze we found an aggregation bug in two source-view features: the edge margin used by five baselines (position/size/edge LR, source LR, coverage-gated LR, GBM, QASHI-style rule; $^\dagger$ in the tables) was pinned to a constant, and the log input scale used by the source LR and GBM was clamped at zero for full-image representatives; PVC and PVC-M read per-view values directly and are unaffected.
The frozen tests, including H4 against the affected GBM, are reported as frozen.
Corrected arms ($^\ddagger$) would not have changed the selection of the strongest baseline on development data (best corrected arm \nm{dev.coveragelrfx.score} vs.\ \nm{dev.perviewiso.score}).
On sealed held-out configurations the corrected GBM reaches LaECE$_0$ \nm{mob.gbmfx.LaECE0.held} / \nm{fcos.gbmfx.LaECE0.held} and the corrected coverage-gated LR \nm{mob.covfx.LaECE0.held} / \nm{fcos.covfx.LaECE0.held}; PVC-M is lower than both (\nm{r3.ct.mob.gbmfx.LaECE0.d} / \nm{r3.ct.fcos.gbmfx.LaECE0.d}, SE \nm{r3.ct.mob.gbmfx.LaECE0.se} / \nm{r3.ct.fcos.gbmfx.LaECE0.se}, and \nm{r3.ct.mob.covfx.LaECE0.d} / \nm{r3.ct.fcos.covfx.LaECE0.d}).
The corrected baselines were also run on VOC: PVC-M is below all of them in held-out LaECE$_0$ (\nm{vmob.prop.LaECE0.held} / \nm{vfcos.prop.LaECE0.held}), but only by \nm{r3.ct.vmob.spfx.LaECE0.absd} (SE \nm{r3.ct.vmob.spfx.LaECE0.se}) / \nm{r3.ct.vfcos.spfx.LaECE0.absd} (SE \nm{r3.ct.vfcos.spfx.LaECE0.se}) over the corrected position/size/edge LR, which for FCOS is within noise.

\paragraph{The second stage on the baselines.}
PVC-M ends with a recalibration stage that the frozen baselines lack.
Appending S2 to the corrected baselines lowers their held-out LaECE$_0$ on COCO, by \nm{r3.ct.mob.s2gbmfx.LaECE0.absd} / \nm{r3.ct.fcos.s2gbmfx.LaECE0.absd} for GBM and by \nm{r3.ct.mob.s2qashi.LaECE0.absd} / \nm{r3.ct.fcos.s2qashi.LaECE0.absd} for the QASHI-style rule (supplement; correcting that rule's features alone had raised its LaECE$_0$ for MobileNet from \nm{mob.qashi.LaECE0.held} to \nm{mob.qashifx.LaECE0.held}).
On VOC, where S2 is applied without refitting, it raises the LaECE$_0$ of three LR baselines for MobileNet.
With S2, PVC itself is the strongest baseline in three settings and the QASHI-style rule in one, and PVC-M minus the best baseline with S2 is \nm{r3.ct.mob.s2best.d} / \nm{r3.ct.fcos.s2best.d} on COCO and \nm{r3.ct.vmob.s2best.d} / \nm{r3.ct.vfcos.s2best.d} on VOC: PVC-M is clearly ahead only for MobileNet on VOC (SE \nm{r3.ct.vmob.s2pv.LaECE0.se}).
For MobileNet on COCO the rule with S2 reaches \nm{mob.qashifxs2.LaECE0.held} against \nm{mob.prop.LaECE0.held}; the refits give \nm{r3.rf.mob.qashis2.LaECE0.mean1} (SD \nm{r3.rf.mob.qashis2.LaECE0.sd1}), and all \nm{r3.ct.mob.qashis2.LaECE0.nge0} paired bootstrap draws favour the rule (mean \nm{r3.ct.mob.qashis2.LaECE0.bmean}), so by the criterion of the frozen tests the rule would be ahead.
What the frozen tests establish is therefore an advantage over baselines without a second stage; S2 is the part of the model that carries it, and on COCO it transfers to other calibrators.

\paragraph{The association rule and full-image AP.}
For FCOS, PVC and PVC-M lower AP on the full-image configuration from \nm{fcos.raw.AP.full} to \nm{fcos.prop.AP.full} (on VOC from \nm{vfcos.raw.AP.full} to \nm{vfcos.prop.AP.full}), although a calibrator has a single view to work with there.
The cause is the association rule of \cref{sec:method}: in its own source view a candidate takes the score of the best same-class detection with IoU $\ge0.5$, and \nm{r3.inh.fcos.full.frac}\% of FCOS candidates on \texttt{full} (\nm{r3.inh.fcos.tiled.min}--\nm{r3.inh.fcos.tiled.max}\% on tiled configurations, \nm{r3.inh.mob.full.frac}\% for MobileNet) thereby inherit the score of a stronger neighbour that NMS kept as a separate box, so duplicates move up the ranking.
A variant in which a candidate keeps its own score in its source view restores full-image AP (\nm{fcos.propown.AP.full}), raises held-out AP from \nm{fcos.prop.AP.held} to \nm{fcos.propown.AP.held} and lowers LRP from \nm{fcos.prop.LRP.held} to \nm{fcos.propown.LRP.held}, but its held-out LaECE$_0$ is \nm{fcos.propown.LaECE0.held} in place of \nm{fcos.prop.LaECE0.held} (over the refits the increase is \nm{r3.rf.fcos.own.LaECE0.mean1}, SD \nm{r3.rf.fcos.own.LaECE0.sd1}).
With own scores PVC-M is not ahead of the QASHI-style rule with S2 for FCOS: PVC-M minus rule is \nm{r3.ct.fcos.ownqashis2.LaECE0.d} (SE \nm{r3.ct.fcos.ownqashis2.LaECE0.se}) with the frozen fit and \nm{r3.rf.fcos.ownqashis2.LaECE0.mean1} (SD \nm{r3.rf.fcos.ownqashis2.LaECE0.sd1}) over the refits. For MobileNet nothing changes (\nm{mob.propown.LaECE0.held}).
The frozen FCOS results of PVC and PVC-M thus contain an unintended trade of ranking quality for binned calibration.

\section{Limitations}
\label{sec:limitations}
\emph{Testbed.} COCO and VOC are natural-image proxies in which slicing lowers overall AP; aerial, surveillance or tiny-object data were not evaluated, and the measured magnitudes and rankings may not carry over.
\emph{Detectors.} Two frozen COCO-trained torchvision detectors that differ in several properties at once; no difference between them is attributed to a cause. Slicing-trained and transformer detectors were not evaluated.
\emph{Scope of the shift.} Five fixed held-out configurations; crop sizes far outside the seen range, other resize policies and video are not covered.
\emph{Metric.} The confirmatory result is for binned LaECE$_0$ at each arm's own operating thresholds; against calibrators other than PVC it does not hold for LaACE$_0$ or squared error, on D-ECE PVC-M is above PVC too, and the size of the margin depends on the evaluated detections.
\emph{Baselines.} The frozen baselines had no second stage, and five had defective source-view features; both are corrected only post-hoc, and with a second stage the best baseline is within 0.3 points of PVC-M in three of four settings.
\emph{Association rule.} The frozen rule lets a candidate inherit a neighbour's score; for FCOS this lowers AP and is entangled with the LaECE$_0$ result.
\emph{Miss evidence.} Coverage is a proxy for visibility (occlusion, truncation, the 0.01 cache floor and per-crop top-$k$ can turn an opportunity into an apparent miss), and the evidence built on it adds little.
\emph{Other.} Development data did not predict the margin for MobileNet; border boxes remain over-confident; calibrators were fit on 973 images and the effect of that number was not studied; the freeze is self-held.

\section{Conclusion}
\label{sec:conclusion}
On natural-image benchmarks with detectors not trained for slicing, tiling makes raw confidence badly miscalibrated, and view-count normalisation ties a box's score to crops that cannot see it.
On COCO, calibrated rescoring baselines fit on three tilings carry over to four held-out tilings that keep the full image with less than three points of additional LaECE$_0$; when the full image is dropped, PVC-based calibrators lose between five and nine.
PVC-M, per-view calibration with a second calibration stage and miss evidence, has lower binned calibration error than every frozen rescoring baseline, but on COCO that stage helps other calibrators too, the advantage over them does not extend to absolute or squared error, and for one detector it is entangled with an association rule that costs AP.
Treating covered-but-missed views as negative evidence, the idea this study set out to test, added about half a point for one detector on COCO and nothing for the other.
Whether this holds for aerial imagery or slicing-trained detectors is open.

\section*{LLM Usage Statement}
The authors report that they wrote the research code and the manuscript draft and performed the analyses used in this version. For these tasks, AI assistance was limited to running existing scripts. Codex (OpenAI) assisted with preprint formatting and editing this disclosure. The authors take responsibility for the final work.

\bibliographystyle{unsrtnat}
\bibliography{refs}

\begin{thebibliography}{47}
\providecommand{\natexlab}[1]{#1}
\providecommand{\url}[1]{\texttt{#1}}
\expandafter\ifx\csname urlstyle\endcsname\relax
  \providecommand{\doi}[1]{doi: #1}\else
  \providecommand{\doi}{doi: \begingroup \urlstyle{rm}\Url}\fi

\bibitem[Unel et~al.(2019)Unel, Ozkalayci, and Cigla]{unel2019tiling}
F.~Ozge Unel, Burak~O. Ozkalayci, and Cevahir Cigla.
\newblock The power of tiling for small object detection.
\newblock In \emph{Proceedings of the IEEE/CVF Conference on Computer Vision
  and Pattern Recognition Workshops (CVPRW)}, pages 582--591, 2019.
\newblock \doi{10.1109/CVPRW.2019.00084}.

\bibitem[Akyon et~al.(2022)Akyon, Altinuc, and Temizel]{akyon2022sahi}
Fatih~Cagatay Akyon, Sinan~Onur Altinuc, and Alptekin Temizel.
\newblock Slicing aided hyper inference and fine-tuning for small object
  detection.
\newblock In \emph{Proceedings of the IEEE International Conference on Image
  Processing (ICIP)}, pages 966--970, 2022.
\newblock \doi{10.1109/ICIP46576.2022.9897990}.

\bibitem[Zhu et~al.(2022)Zhu, Wen, Du, Bian, Fan, Hu, and
  Ling]{zhu2021visdrone}
Pengfei Zhu, Longyin Wen, Dawei Du, Xiao Bian, Heng Fan, Qinghua Hu, and Haibin
  Ling.
\newblock Detection and tracking meet drones challenge.
\newblock \emph{IEEE Transactions on Pattern Analysis and Machine
  Intelligence}, 44\penalty0 (11):\penalty0 7380--7399, 2022.
\newblock \doi{10.1109/TPAMI.2021.3119563}.

\bibitem[Xia et~al.(2018)Xia, Bai, Ding, Zhu, Belongie, Luo, Datcu, Pelillo,
  and Zhang]{xia2018dota}
Gui-Song Xia, Xiang Bai, Jian Ding, Zhen Zhu, Serge Belongie, Jiebo Luo, Mihai
  Datcu, Marcello Pelillo, and Liangpei Zhang.
\newblock {DOTA}: A large-scale dataset for object detection in aerial images.
\newblock In \emph{Proceedings of the IEEE/CVF Conference on Computer Vision
  and Pattern Recognition (CVPR)}, pages 3974--3983, 2018.
\newblock \doi{10.1109/CVPR.2018.00418}.

\bibitem[Cheng et~al.(2023)Cheng, Yuan, Yao, Yan, Zeng, Xie, and
  Han]{cheng2023sodasurvey}
Gong Cheng, Xiang Yuan, Xiwen Yao, Kebing Yan, Qinghua Zeng, Xingxing Xie, and
  Junwei Han.
\newblock Towards large-scale small object detection: Survey and benchmarks.
\newblock \emph{IEEE Transactions on Pattern Analysis and Machine
  Intelligence}, 45\penalty0 (11):\penalty0 13467--13488, 2023.
\newblock \doi{10.1109/TPAMI.2023.3290594}.

\bibitem[Solovyev et~al.(2021)Solovyev, Wang, and Gabruseva]{solovyev2021wbf}
Roman Solovyev, Weimin Wang, and Tatiana Gabruseva.
\newblock Weighted boxes fusion: Ensembling boxes from different object
  detection models.
\newblock \emph{Image and Vision Computing}, 107:\penalty0 104117, 2021.
\newblock \doi{10.1016/j.imavis.2021.104117}.

\bibitem[Kuzucu et~al.(2024)Kuzucu, Oksuz, Sadeghi, and
  Dokania]{kuzucu2024calibration}
Selim Kuzucu, Kemal Oksuz, Jonathan Sadeghi, and Puneet~K. Dokania.
\newblock On calibration of object detectors: Pitfalls, evaluation and
  baselines.
\newblock In \emph{Computer Vision -- {ECCV} 2024}, Lecture Notes in Computer
  Science, pages 185--204. Springer Nature Switzerland, 2024.
\newblock \doi{10.1007/978-3-031-72664-4_11}.

\bibitem[K{\"u}ppers et~al.(2020)K{\"u}ppers, Kronenberger, Shantia, and
  Haselhoff]{kuppers2020multivariate}
Fabian K{\"u}ppers, Jan Kronenberger, Amirhossein Shantia, and Anselm
  Haselhoff.
\newblock Multivariate confidence calibration for object detection.
\newblock In \emph{Proceedings of the IEEE/CVF Conference on Computer Vision
  and Pattern Recognition Workshops (CVPRW)}, pages 1322--1330, 2020.
\newblock \doi{10.1109/CVPRW50498.2020.00171}.

\bibitem[Gilg et~al.(2023)Gilg, Teepe, Herzog, and Rigoll]{gilg2023boxsize}
Johannes Gilg, Torben Teepe, Fabian Herzog, and Gerhard Rigoll.
\newblock The box size confidence bias harms your object detector.
\newblock In \emph{Proceedings of the IEEE/CVF Winter Conference on
  Applications of Computer Vision (WACV)}, pages 1471--1480, 2023.
\newblock \doi{10.1109/WACV56688.2023.00152}.

\bibitem[Ovadia et~al.(2019)Ovadia, Fertig, Ren, Nado, Sculley, Nowozin,
  Dillon, Lakshminarayanan, and Snoek]{ovadia2019shift}
Yaniv Ovadia, Emily Fertig, Jie Ren, Zachary Nado, D.~Sculley, Sebastian
  Nowozin, Joshua Dillon, Balaji Lakshminarayanan, and Jasper Snoek.
\newblock Can you trust your model's uncertainty? {E}valuating predictive
  uncertainty under dataset shift.
\newblock In \emph{Advances in Neural Information Processing Systems},
  volume~32, 2019.

\bibitem[Munir et~al.(2022)Munir, Khan, Sarfraz, and Ali]{munir2022domainshift}
Muhammad~Akhtar Munir, Muhammad~Haris Khan, M.~Saquib Sarfraz, and Mohsen Ali.
\newblock Towards improving calibration in object detection under domain shift.
\newblock In \emph{Advances in Neural Information Processing Systems},
  volume~35, pages 38706--38718, 2022.
\newblock \doi{10.52202/068431-2805}.

\bibitem[Oksuz et~al.(2024)Oksuz, Kuzucu, Joy, and Dokania]{oksuz2024mocae}
Kemal Oksuz, Selim Kuzucu, Tom Joy, and Puneet~K. Dokania.
\newblock {MoCaE}: Mixture of calibrated experts significantly improves object
  detection.
\newblock \emph{Transactions on Machine Learning Research}, 2024.
\newblock URL \url{https://openreview.net/forum?id=fJEsas1z8J}.

\bibitem[Lam et~al.(2018)Lam, Kuzma, McGee, Dooley, Laielli, Klaric, Bulatov,
  and McCord]{lam2018xview}
Darius Lam, Richard Kuzma, Kevin McGee, Samuel Dooley, Michael Laielli, Matthew
  Klaric, Yaroslav Bulatov, and Brendan McCord.
\newblock {xView}: Objects in context in overhead imagery.
\newblock arXiv preprint arXiv:1802.07856, 2018.

\bibitem[Yu et~al.(2020)Yu, Gong, Jiang, Ye, and Han]{yu2020tinyperson}
Xuehui Yu, Yuqi Gong, Nan Jiang, Qixiang Ye, and Zhenjun Han.
\newblock Scale match for tiny person detection.
\newblock In \emph{Proceedings of the IEEE Winter Conference on Applications of
  Computer Vision (WACV)}, pages 1246--1254, 2020.
\newblock \doi{10.1109/WACV45572.2020.9093394}.

\bibitem[Yang et~al.(2019)Yang, Fan, Chu, Blasch, and Ling]{yang2019clusdet}
Fan Yang, Heng Fan, Peng Chu, Erik Blasch, and Haibin Ling.
\newblock Clustered object detection in aerial images.
\newblock In \emph{Proceedings of the IEEE/CVF International Conference on
  Computer Vision (ICCV)}, pages 8310--8319, 2019.
\newblock \doi{10.1109/ICCV.2019.00840}.

\bibitem[Li et~al.(2020)Li, Yang, Zhu, Chen, and Guan]{li2020dmnet}
Changlin Li, Taojiannan Yang, Sijie Zhu, Chen Chen, and Shanyue Guan.
\newblock Density map guided object detection in aerial images.
\newblock In \emph{Proceedings of the IEEE/CVF Conference on Computer Vision
  and Pattern Recognition Workshops (CVPRW)}, pages 737--746, 2020.
\newblock \doi{10.1109/CVPRW50498.2020.00103}.

\bibitem[Zhang et~al.(2023)Zhang, Hao, Song, Jiang, and Li]{zhang2023asahi}
Hao Zhang, Chuanyan Hao, Wanru Song, Bo~Jiang, and Baozhu Li.
\newblock Adaptive slicing-aided hyper inference for small object detection in
  high-resolution remote sensing images.
\newblock \emph{Remote Sensing}, 15\penalty0 (5):\penalty0 1249, 2023.
\newblock \doi{10.3390/rs15051249}.

\bibitem[Riyadh et~al.(2026)Riyadh, Khan, Gohar, and Behzad]{roigated2026}
Rashid Riyadh, Abd~Ullah Khan, Imad Gohar, and Muzammil Behzad.
\newblock {ROI}-gated {SAHI}: Content-adaptive slicing-based inference for
  efficient object detection.
\newblock arXiv preprint arXiv:2608.23923, 2026.

\bibitem[Shalmani et~al.(2026)Shalmani, Boroujeni, Amini, and Yuan]{taTM2026}
Mohammad~Alijanpour Shalmani, Alale~Rezvani Boroujeni, Ali Amini, and
  Jiann~Shiun Yuan.
\newblock From full boards to tiny defects: Scale-aware tile inference with
  topology-aware merging for high-resolution {PCB} defect detection.
\newblock arXiv preprint arXiv:2605.24726, 2026.

\bibitem[Xiao(2025)]{groupevidence2025}
Yilun Xiao.
\newblock Group evidence matters: Tiling-based semantic gating for dense object
  detection.
\newblock arXiv preprint arXiv:2509.10779, 2025.

\bibitem[Tang et~al.(2026)Tang, He, Tao, Yuan, Qian, Li, Shi, and
  Zhang]{tang2026qashi}
Pingpeng Tang, Lixing He, Mo~Tao, Gangshuo Yuan, Pengyu Qian, Yinlin Li, Qiao
  Shi, and Lei Zhang.
\newblock {QASHI}: Quality-aware scale-protected hybrid inference for
  small-object detection in optical and {SAR} remote sensing imagery.
\newblock \emph{Remote Sensing}, 18\penalty0 (20):\penalty0 3587, 2026.
\newblock \doi{10.3390/rs18203587}.

\bibitem[Bodla et~al.(2017)Bodla, Singh, Chellappa, and
  Davis]{bodla2017softnms}
Navaneeth Bodla, Bharat Singh, Rama Chellappa, and Larry~S. Davis.
\newblock Soft-{NMS} -- improving object detection with one line of code.
\newblock In \emph{Proceedings of the IEEE International Conference on Computer
  Vision (ICCV)}, pages 5562--5570, 2017.
\newblock \doi{10.1109/ICCV.2017.593}.

\bibitem[Oksuz et~al.(2023)Oksuz, Joy, and Dokania]{oksuz2023saod}
Kemal Oksuz, Tom Joy, and Puneet~K. Dokania.
\newblock Towards building self-aware object detectors via reliable uncertainty
  quantification and calibration.
\newblock In \emph{Proceedings of the IEEE/CVF Conference on Computer Vision
  and Pattern Recognition (CVPR)}, pages 9263--9274, 2023.
\newblock \doi{10.1109/CVPR52729.2023.00894}.

\bibitem[Oksuz et~al.(2018)Oksuz, Cam, Akbas, and Kalkan]{oksuz2018lrp}
Kemal Oksuz, Baris~Can Cam, Emre Akbas, and Sinan Kalkan.
\newblock Localization recall precision ({LRP}): A new performance metric for
  object detection.
\newblock In \emph{Computer Vision -- {ECCV} 2018}, Lecture Notes in Computer
  Science, pages 521--537. Springer International Publishing, 2018.
\newblock \doi{10.1007/978-3-030-01234-2_31}.

\bibitem[Oksuz et~al.(2022)Oksuz, Cam, Kalkan, and Akbas]{oksuz2020lrp}
Kemal Oksuz, Baris~Can Cam, Sinan Kalkan, and Emre Akbas.
\newblock One metric to measure them all: Localisation recall precision ({LRP})
  for evaluating visual detection tasks.
\newblock \emph{IEEE Transactions on Pattern Analysis and Machine
  Intelligence}, 44\penalty0 (12):\penalty0 9446--9463, 2022.
\newblock \doi{10.1109/TPAMI.2021.3130188}.

\bibitem[Platt(2000)]{platt1999}
John~C. Platt.
\newblock Probabilities for {SV} machines.
\newblock In Alexander~J. Smola, Peter Bartlett, Bernhard Sch{\"o}lkopf, and
  Dale Schuurmans, editors, \emph{Advances in Large-Margin Classifiers}, pages
  61--74. The MIT Press, 2000.
\newblock \doi{10.7551/mitpress/1113.003.0008}.

\bibitem[Zadrozny and Elkan(2002)]{zadrozny2002isotonic}
Bianca Zadrozny and Charles Elkan.
\newblock Transforming classifier scores into accurate multiclass probability
  estimates.
\newblock In \emph{Proceedings of the Eighth {ACM} {SIGKDD} International
  Conference on Knowledge Discovery and Data Mining}, pages 694--699. ACM,
  2002.
\newblock \doi{10.1145/775047.775151}.

\bibitem[Chen et~al.(2022)Chen, Shi, Ye, Mertz, Ramanan, and
  Kong]{chen2022proben}
Yi-Ting Chen, Jinghao Shi, Zelin Ye, Christoph Mertz, Deva Ramanan, and Shu
  Kong.
\newblock Multimodal object detection via probabilistic ensembling.
\newblock In \emph{Computer Vision -- {ECCV} 2022}, Lecture Notes in Computer
  Science, pages 139--158. Springer Nature Switzerland, 2022.
\newblock \doi{10.1007/978-3-031-20077-9_9}.

\bibitem[Pathiraja et~al.(2023)Pathiraja, Gunawardhana, and
  Khan]{pathiraja2023mccl}
Bimsara Pathiraja, Malitha Gunawardhana, and Muhammad~Haris Khan.
\newblock Multiclass confidence and localization calibration for object
  detection.
\newblock In \emph{Proceedings of the IEEE/CVF Conference on Computer Vision
  and Pattern Recognition (CVPR)}, pages 19734--19743, 2023.
\newblock \doi{10.1109/CVPR52729.2023.01890}.

\bibitem[Elfes(1989)]{elfes1989occupancy}
A.~Elfes.
\newblock Using occupancy grids for mobile robot perception and navigation.
\newblock \emph{Computer}, 22\penalty0 (6):\penalty0 46--57, 1989.
\newblock \doi{10.1109/2.30720}.

\bibitem[Thrun et~al.(2005)Thrun, Burgard, and Fox]{thrun2005probrob}
Sebastian Thrun, Wolfram Burgard, and Dieter Fox.
\newblock \emph{Probabilistic Robotics}.
\newblock Intelligent Robotics and Autonomous Agents. The MIT Press, 2005.
\newblock ISBN 9780262201629.

\bibitem[Hu et~al.(2020)Hu, Ziglar, Held, and Ramanan]{hu2020visibility}
Peiyun Hu, Jason Ziglar, David Held, and Deva Ramanan.
\newblock What you see is what you get: Exploiting visibility for {3D} object
  detection.
\newblock In \emph{Proceedings of the IEEE/CVF Conference on Computer Vision
  and Pattern Recognition (CVPR)}, pages 10998--11006, 2020.
\newblock \doi{10.1109/CVPR42600.2020.01101}.

\bibitem[Rubin(1976)]{rubin1976missing}
Donald~B. Rubin.
\newblock Inference and missing data.
\newblock \emph{Biometrika}, 63\penalty0 (3):\penalty0 581--592, 1976.
\newblock \doi{10.1093/biomet/63.3.581}.

\bibitem[Gneiting and Raftery(2007)]{gneiting2007scoring}
Tilmann Gneiting and Adrian~E. Raftery.
\newblock Strictly proper scoring rules, prediction, and estimation.
\newblock \emph{Journal of the American Statistical Association}, 102\penalty0
  (477):\penalty0 359--378, 2007.
\newblock \doi{10.1198/016214506000001437}.

\bibitem[Murphy(1973)]{murphy1973partition}
Allan~H. Murphy.
\newblock A new vector partition of the probability score.
\newblock \emph{Journal of Applied Meteorology}, 12\penalty0 (4):\penalty0
  595--600, 1973.
\newblock \doi{10.1175/1520-0450(1973)012<0595:ANVPOT>2.0.CO;2}.

\bibitem[Gneiting et~al.(2007)Gneiting, Balabdaoui, and
  Raftery]{gneiting2007calibration}
Tilmann Gneiting, Fadoua Balabdaoui, and Adrian~E. Raftery.
\newblock Probabilistic forecasts, calibration and sharpness.
\newblock \emph{Journal of the Royal Statistical Society Series B: Statistical
  Methodology}, 69\penalty0 (2):\penalty0 243--268, 2007.
\newblock \doi{10.1111/j.1467-9868.2007.00587.x}.

\bibitem[{TorchVision maintainers and contributors}(2016)]{torchvision2016}
{TorchVision maintainers and contributors}.
\newblock {TorchVision}: {PyTorch}'s computer vision library.
\newblock Open-source software library, 2016.

\bibitem[Paszke et~al.(2019)Paszke, Gross, Massa, Lerer, Bradbury, Chanan,
  Killeen, Lin, Gimelshein, Antiga, Desmaison, Kopf, Yang, DeVito, Raison,
  Tejani, Chilamkurthy, Steiner, Fang, Bai, and Chintala]{paszke2019pytorch}
Adam Paszke, Sam Gross, Francisco Massa, Adam Lerer, James Bradbury, Gregory
  Chanan, Trevor Killeen, Zeming Lin, Natalia Gimelshein, Luca Antiga, Alban
  Desmaison, Andreas Kopf, Edward Yang, Zachary DeVito, Martin Raison, Alykhan
  Tejani, Sasank Chilamkurthy, Benoit Steiner, Lu~Fang, Junjie Bai, and Soumith
  Chintala.
\newblock {PyTorch}: An imperative style, high-performance deep learning
  library.
\newblock In \emph{Advances in Neural Information Processing Systems},
  volume~32, 2019.

\bibitem[Ren et~al.(2015)Ren, He, Girshick, and Sun]{ren2015fasterrcnn}
Shaoqing Ren, Kaiming He, Ross Girshick, and Jian Sun.
\newblock Faster {R-CNN}: Towards real-time object detection with region
  proposal networks.
\newblock In \emph{Advances in Neural Information Processing Systems},
  volume~28, 2015.

\bibitem[Howard et~al.(2019)Howard, Sandler, Chen, Wang, Chen, Tan, Chu,
  Vasudevan, Zhu, Pang, Adam, and Le]{howard2019mobilenetv3}
Andrew Howard, Mark Sandler, Bo~Chen, Weijun Wang, Liang-Chieh Chen, Mingxing
  Tan, Grace Chu, Vijay Vasudevan, Yukun Zhu, Ruoming Pang, Hartwig Adam, and
  Quoc Le.
\newblock Searching for {MobileNetV3}.
\newblock In \emph{Proceedings of the IEEE/CVF International Conference on
  Computer Vision (ICCV)}, pages 1314--1324, 2019.
\newblock \doi{10.1109/ICCV.2019.00140}.

\bibitem[Lin et~al.(2017)Lin, Doll{\'a}r, Girshick, He, Hariharan, and
  Belongie]{lin2017fpn}
Tsung-Yi Lin, Piotr Doll{\'a}r, Ross Girshick, Kaiming He, Bharath Hariharan,
  and Serge Belongie.
\newblock Feature pyramid networks for object detection.
\newblock In \emph{Proceedings of the IEEE Conference on Computer Vision and
  Pattern Recognition (CVPR)}, pages 936--944, 2017.
\newblock \doi{10.1109/CVPR.2017.106}.

\bibitem[Tian et~al.(2019)Tian, Shen, Chen, and He]{tian2019fcos}
Zhi Tian, Chunhua Shen, Hao Chen, and Tong He.
\newblock {FCOS}: Fully convolutional one-stage object detection.
\newblock In \emph{Proceedings of the IEEE/CVF International Conference on
  Computer Vision (ICCV)}, pages 9626--9635, 2019.
\newblock \doi{10.1109/ICCV.2019.00972}.

\bibitem[Lin et~al.(2014)Lin, Maire, Belongie, Hays, Perona, Ramanan,
  Doll{\'a}r, and Zitnick]{lin2014coco}
Tsung-Yi Lin, Michael Maire, Serge Belongie, James Hays, Pietro Perona, Deva
  Ramanan, Piotr Doll{\'a}r, and C.~Lawrence Zitnick.
\newblock Microsoft {COCO}: Common objects in context.
\newblock In \emph{Computer Vision -- {ECCV} 2014}, Lecture Notes in Computer
  Science, pages 740--755. Springer International Publishing, 2014.
\newblock \doi{10.1007/978-3-319-10602-1_48}.

\bibitem[Everingham et~al.(2010)Everingham, Van~Gool, Williams, Winn, and
  Zisserman]{everingham2010voc}
Mark Everingham, Luc Van~Gool, Christopher K.~I. Williams, John Winn, and
  Andrew Zisserman.
\newblock The {PASCAL} visual object classes ({VOC}) challenge.
\newblock \emph{International Journal of Computer Vision}, 88\penalty0
  (2):\penalty0 303--338, 2010.
\newblock \doi{10.1007/s11263-009-0275-4}.

\bibitem[Efron and Tibshirani(1994)]{efron1994bootstrap}
Bradley Efron and Robert~J. Tibshirani.
\newblock \emph{An Introduction to the Bootstrap}.
\newblock Chapman and Hall/CRC, 1994.
\newblock \doi{10.1201/9780429246593}.

\bibitem[Holm(1979)]{holm1979}
Sture Holm.
\newblock A simple sequentially rejective multiple test procedure.
\newblock \emph{Scandinavian Journal of Statistics}, 6\penalty0 (2):\penalty0
  65--70, 1979.
\newblock URL \url{https://www.jstor.org/stable/4615733}.

\bibitem[Pedregosa et~al.(2011)Pedregosa, Varoquaux, Gramfort, Michel, Thirion,
  Grisel, Blondel, Prettenhofer, Weiss, Dubourg, Vanderplas, Passos,
  Cournapeau, Brucher, Perrot, and Duchesnay]{pedregosa2011sklearn}
Fabian Pedregosa, Ga{\"e}l Varoquaux, Alexandre Gramfort, Vincent Michel,
  Bertrand Thirion, Olivier Grisel, Mathieu Blondel, Peter Prettenhofer, Ron
  Weiss, Vincent Dubourg, Jake Vanderplas, Alexandre Passos, David Cournapeau,
  Matthieu Brucher, Matthieu Perrot, and {\'E}douard Duchesnay.
\newblock Scikit-learn: Machine learning in {P}ython.
\newblock \emph{Journal of Machine Learning Research}, 12\penalty0
  (85):\penalty0 2825--2830, 2011.

\end{thebibliography}

\clearpage
\appendix
\setcounter{figure}{0}
\renewcommand{\thefigure}{S\arabic{figure}}
\renewcommand{\theHfigure}{supp.\arabic{figure}}
\setcounter{table}{0}
\renewcommand{\thetable}{S\arabic{table}}
\renewcommand{\theHtable}{supp.\arabic{table}}
\renewcommand{\thesection}{S\arabic{section}}
\section*{Appendices}
\section{Metric implementation}
\label{sec:supp_metrics}
We re-implemented the official evaluator of~\cite{kuzucu2024calibration} (\nolinkurl{fiveai/detection_calibration}, commit \texttt{bf59c92}) in vectorised form so that thousands of bootstrap draws are affordable, and test equality against the official code on real cached detections (\nolinkurl{tests/test_metrics_official.py}).
LaECE$_0$, LaACE$_0$, LRP with its localisation/FP/FN components, D-ECE and the class-wise LRP-optimal thresholds agree to $10^{-9}$; COCO AP and AP$_\text{S}$ agree with \texttt{pycocotools} to $10^{-6}$.
The implementation reproduces the official semantics, including the following quirks.
(i) With $\tau{=}0$ a detection with zero overlap can be matched to any unmatched same-class ground truth of the image; it is then a true positive with IoU 0 and consumes that ground truth.
(ii) Classes whose binned error is exactly zero are dropped from the class mean.
(iii) LaACE$_0$ averages over all detections of a class, including those ignored by crowd regions (target 0).
(iv) A class without true positives receives threshold NaN, and a NaN threshold keeps all detections of that class; a class without ground truth keeps all detections.
(v) In the official \texttt{CalibrationCOCO} class, D-ECE raises an exception when a category has no ground truth in the evaluated subset; our test drops such empty entries, which is what the code intends.
Bootstrap draws reweight images, which is equivalent to duplicating them; a unit test checks that unit and constant weights reproduce the unweighted metrics exactly.

\section{Tiling families and inference}
\label{sec:supp_families}
Every image of every role was run once through each of 43 unique crop rectangles (the union of all families) on an Apple M1 Pro GPU (PyTorch MPS), with detector-internal score threshold 0.001, at most 300 detections per crop, and a cache floor of 0.01.
Crops are resized by torchvision's transform (MobileNet: shorter side 320, longer side at most 640; FCOS: 800/1333), so a $3{\times}3$ tile is seen at roughly three times the resolution of the full image.
The cost of a family is the sum of the measured per-crop times of its crops; families never share or copy a crop's result as if it were new inference.
Grid tiles of a $g{\times}g$ family with overlap $o$ have side $W/(g-(g-1)o)$ (and analogously in height) and are placed at uniform strides; \texttt{ms23} is the union of the \texttt{g2o20} and \texttt{g3o20} tiles with the full image.

\section{Baselines}
\label{sec:supp_baselines}
All calibrators below are fit on the same rows (candidates of the three seen families on calibration images, equal total weight per family), with the same IoU target, and get their own LRP-optimal thresholds.
\begin{itemize}
\item \textbf{Platt / isotonic}~\cite{platt1999,zadrozny2002isotonic}, pooled or class-wise (classes with fewer than 50 rows fall back to the pooled map); Platt is fit with a fractional-target logistic loss on the logit of the score, as in~\cite{kuzucu2024calibration}.
\item \textbf{Two-threshold class-wise Platt / isotonic}~\cite{kuzucu2024calibration}: class-wise LRP-optimal pre-threshold on raw scores, calibrator fit on the surviving detections, operating threshold re-selected after calibration; detections below the pre-threshold are removed at test time as in the official transform.
\item \textbf{Size-conditional isotonic}~\cite{gilg2023boxsize}: three equal-count groups of relative box area, one isotonic map each.
\item \textbf{Position/size/edge LR} and \textbf{source-conditional LR}~\cite{kuppers2020multivariate}: logistic calibration on the score logit, log relative area, box centre, log aspect ratio and the source crop's interior-edge margin; the source variant adds full-view flag, input scale and apparent size of the source view.
\item \textbf{QASHI-style rule + Platt}~\cite{tang2026qashi}: $r=s\cdot\mathrm{clip}(1+0.2u,1,1.2)\cdot\mathrm{clip}(e^{-0.15q},0.7,1)$ with $u$ the strongest same-class support from another view and $q$ the crop-boundary risk of the source view ($\tau_b{=}0.08$). The constants are the defaults stated in the QASHI paper ($\alpha{=}0.20$, $\beta{=}0.15$, gain limits 1.20 and 0.70, $\tau_b{=}0.08$) and were not tuned; the conflict term and the ROI branch of QASHI are not used, since the views are fixed, so this is an adaptation, not QASHI itself. Because QASHI's score is a ranking score, it is followed by Platt scaling.
\item \textbf{Configuration-counts LR}: score logit, log relative area, log number of views $T$, log number of views with a same-class hit $m$, $m/T$ and cluster size; this is the ``knowing $T$ is enough'' baseline.
\item \textbf{Coverage-gated LR}: the score logit with statistics of the views that cover the candidate (fraction of covering views with a hit, number of covering views and of hits, mean and standard deviation of the covering views' score logits).
\item \textbf{GBM}: histogram gradient-boosted trees (scikit-learn~\cite{pedregosa2011sklearn}, 300 iterations, learning rate 0.05, 31 leaves, min.\ 100 samples per leaf, $\ell_2$ 1.0) on the union of all candidate features, including counts. These settings, like the regularisation of the logistic baselines (scikit-learn default $C{=}1$ on standardised features), were fixed before any result and not searched; the proposed model has no tuned hyperparameter either (its border threshold 0.08 and $\kappa{=}0.9$ were also fixed a priori).
\item \textbf{Per-view isotonic, max fusion (PVC)} (calibrate-then-fuse~\cite{gilg2023boxsize,oksuz2024mocae}): one isotonic map per view type (full image, tile interior, tile within 0.08 of an interior border) from each view's associated detection score to the candidate's target, rows weighted $1/|\text{views}|$ per candidate; the candidate takes the maximum calibrated score over its views. The associated score of a view is that of its best same-class detection with IoU $\ge0.5$ to the candidate, in the candidate's source view as well (\cref{sec:supp_r3}).
\item \textbf{Second stage (S2), post-hoc}: for any calibrator with output $c$, a logistic map of $\mathrm{logit}\,c$ fit with the fractional IoU target, followed by an isotonic map fit on its outputs; this is \cref{eq:ocea} with $\beta_2{=}\beta_3{=}0$ and $q$ replaced by $c$. ``PVC + S2'' computed this way is identical to the frozen ablation ``PVC-M without miss term'' (unit test).
\item \textbf{Fusion arms}: Soft-NMS (Gaussian, $\sigma{=}0.5$, IoU 0.5, threshold 0.001) and WBF (\nolinkurl{ensemble_boxes} 1.0.10; IoU 0.55, no skip threshold; avg, max, box\&model avg, absent-model-aware avg), one ``model'' per view; SAHI greedy non-maximum merging (IoS 0.5, class-aware, union box, max score), re-implemented following \nolinkurl{sahi/postprocess/combine.py}. Each is evaluated raw, with Platt and with class-wise isotonic on the fused score.
\end{itemize}

\section{Development, selection and freeze}
\label{sec:supp_dev}
The proposed model went through four development rounds on development images and the seen families only; all rounds are reported.
Opp-LR is a per-view logistic observation model on $(h_v,z_v,a_v,e_v,f_v)$ over the opportunity set, with $z_v$ the score logit and $a_v$ a size term, whose view logits are pooled by mean, maximum and minimum over size groups; on development data it was competitive for MobileNet and not for FCOS.
Round 1 evaluated Opp-LR with apparent size and its pooling/miss/count ablations; round 2 added the remaining baselines; round 3 replaced the hit-score input of Opp-LR by per-view-type isotonic calibration; round 4 added the covered-but-missed fraction and a second calibration stage on top of the strongest baseline (the PVC-M family).
The selection rule, fixed in \nolinkurl{scripts/freeze.py} before the record was written, takes the mean over both detectors of the leave-one-seen-family-out LaECE$_0$, excludes arms whose LOFO AP falls more than one point below raw NMS for either detector ($\ast$), and picks the best arm of the opportunity family (all Opp-LR and PVC-M variants) as the proposed method and the best other arm as the strongest baseline. The four development rounds gave the proposed family more variants than any baseline had; this asymmetry is one reason the confirmatory comparison is made on sealed data only.
\Cref{tab:dev_selection} lists all arms.
The record (\nolinkurl{research/freeze/FREEZE.json}, SHA-256 \texttt{64a4effc\ldots}) stores the rule, the development table, the hashes of all development result files and of all code, and the twelve confirmatory tests; it was written before any held-out family or sealed image was evaluated.
It is kept with the code and is not an external registration.
Seven of the 27 hashed code files changed after the freeze (\nolinkurl{tilecal/methods.py}, \nolinkurl{tilecal/metrics.py}, \nolinkurl{tilecal/fusion.py}, \nolinkurl{tilecal/experiment.py}, \nolinkurl{scripts/run_eval.py}, \nolinkurl{scripts/build_fusion.py}, \nolinkurl{scripts/final_analysis.py}): the changes add the post-hoc arms (corrected features, source-view type, SAHI at 0.3, the second stage on baselines, own-score variants), the post-hoc MSE$_0$ score, output options and the interval columns of the test table.
They leave the frozen arms' outputs unchanged: re-running all arms with the current code reproduces the \nm{r3.check.n} frozen point values to within \nm{r3.check.maxdiff} and the frozen bootstrap draws exactly (\nolinkurl{scripts/posthoc_r3.py}).
\begin{table}[!htbp]
\centering\scriptsize
\begin{adjustbox}{max width=\linewidth}\begin{tabular}{lrrrrrrr}
\toprule
 & \multicolumn{3}{c}{MobileNet} & \multicolumn{3}{c}{FCOS} & \\
\cmidrule(lr){2-4}\cmidrule(lr){5-7}
Arm & LaECE$_0$ & LRP & AP & LaECE$_0$ & LRP & AP & mean LaECE$_0$\\
\midrule
PVC (per-view isotonic, max fusion) [strongest baseline] & 18.4 & 74.5 & 24.8 & 16.7 & 68.7 & 34.2 & 17.55\\
PVC-M [selected] & 19.2 & 73.6 & 25.0 & 16.4 & 68.4 & 34.7 & 17.83\\
PVC + S2 (PVC-M without miss term) & 19.4 & 74.5 & 24.8 & 16.6 & 68.7 & 34.2 & 18.02\\
PVC-M + size terms$^{\ast}$ & 18.3 & 73.6 & 24.9 & 19.0 & 71.0 & 33.1 & 18.62\\
PVC-M + size, no final iso.$^{\ast}$ & 18.8 & 73.6 & 24.9 & 19.3 & 71.0 & 33.1 & 19.05\\
Opp-LR on iso.\ scores + final iso. & 18.5 & 73.6 & 25.1 & 19.8 & 68.8 & 34.9 & 19.17\\
Opp-LR on iso.\ scores, rel.\ size + final iso. & 17.5 & 73.5 & 24.9 & 21.3 & 68.7 & 35.1 & 19.39\\
Opp-LR on iso.\ scores, rel.\ size & 17.2 & 73.5 & 24.9 & 21.8 & 68.7 & 35.1 & 19.52\\
PVC + S2 + size terms$^{\ast}$ & 19.7 & 75.1 & 24.4 & 19.4 & 71.4 & 32.6 & 19.53\\
Opp-LR on isotonic-calibrated scores & 18.7 & 73.6 & 25.1 & 20.9 & 68.8 & 34.9 & 19.80\\
Opp-LR, relative size & 18.4 & 74.4 & 24.5 & 23.7 & 68.9 & 35.1 & 21.06\\
Opp-LR rel.\ size, without misses$^{\ast}$ & 19.8 & 75.6 & 23.7 & 22.7 & 71.0 & 33.5 & 21.28\\
Opp-LR, plain mean pooling & 19.6 & 74.2 & 24.7 & 23.1 & 68.7 & 34.8 & 21.32\\
Opp-LR (logistic per-view model) & 19.7 & 74.2 & 24.6 & 23.2 & 68.7 & 34.8 & 21.41\\
Opp-LR rel.\ size + view count & 20.2 & 74.3 & 24.5 & 22.9 & 68.4 & 35.0 & 21.55\\
Opp-LR without misses$^{\ast}$ & 20.8 & 75.7 & 23.9 & 22.5 & 70.5 & 33.8 & 21.68\\
Coverage-gated LR$^\dagger$ & 21.5 & 74.5 & 25.1 & 22.1 & 61.4 & 40.4 & 21.78\\
Opp-LR + view count & 21.0 & 74.4 & 24.6 & 23.2 & 68.6 & 34.9 & 22.13\\
Isotonic, class-wise & 23.4 & 81.4 & 21.0 & 22.2 & 71.7 & 34.8 & 22.77\\
Two-threshold isotonic~\cite{kuzucu2024calibration}$^{\ast}$ & 23.4 & 81.4 & 16.0 & 22.2 & 71.7 & 26.8 & 22.80\\
Opp-LR, sum pooling$^{\ast}$ & 20.3 & 77.9 & 23.4 & 25.4 & 75.0 & 33.6 & 22.83\\
Source-conditional LR$^\dagger$ & 23.5 & 78.4 & 22.7 & 22.4 & 65.4 & 38.2 & 22.99\\
Opp-LR rel.\ size, sum pooling$^{\ast}$ & 20.4 & 78.0 & 23.3 & 25.7 & 75.1 & 33.5 & 23.05\\
GBM, all features$^\dagger$ & 24.2 & 73.4 & 25.3 & 22.2 & 60.2 & 40.4 & 23.20\\
Two-threshold Platt~\cite{kuzucu2024calibration}$^{\ast}$ & 25.4 & 81.7 & 15.8 & 24.7 & 72.1 & 26.8 & 25.08\\
Platt, class-wise & 25.6 & 81.4 & 21.0 & 25.6 & 71.7 & 34.8 & 25.58\\
Isotonic & 26.9 & 81.4 & 21.0 & 26.5 & 71.7 & 34.8 & 26.74\\
Platt & 27.9 & 81.4 & 21.0 & 27.4 & 71.7 & 34.8 & 27.64\\
Size-conditional isotonic~\cite{gilg2023boxsize} & 28.1 & 82.1 & 20.9 & 27.6 & 72.1 & 34.5 & 27.85\\
Position/size/edge LR$^\dagger$ & 28.0 & 82.0 & 20.9 & 28.2 & 72.0 & 34.6 & 28.11\\
QASHI-style rule + Platt$^\dagger$ & 30.2 & 82.7 & 21.4 & 32.4 & 73.3 & 35.9 & 31.31\\
NMS, raw score & 43.3 & 81.4 & 21.0 & 28.7 & 71.7 & 34.8 & 36.02\\
Configuration counts LR & 38.6 & 85.8 & 22.0 & 42.8 & 83.7 & 33.9 & 40.69\\
\bottomrule
\end{tabular}\end{adjustbox}

\caption{Development results (leave-one-seen-family-out means, $\times100$) used for selection, all arms with results for both detectors. Opp-LR: logistic per-view opportunity model; ``rel.\ size'': relative box area instead of apparent size as the size term. $^{\ast}$: excluded by the AP rule; $^\dagger$: frozen arm with defective source-view features (main text, Sec.~\ref{sec:posthoc}).}
\label{tab:dev_selection}
\end{table}

\section{Literature search}
\label{sec:supp_search}
Prior work was located with web searches (November 2026) for combinations of \emph{slicing/tiling/SAHI}, \emph{small object}, \emph{calibration}, \emph{confidence}, \emph{fusion}, \emph{WBF}, \emph{coverage}, \emph{missing view}, \emph{test-time augmentation}, followed by reading the full texts or official code of the closest hits (\cref{sec:related}).
Search-based absence is not proof of absence; we therefore state novelty only as ``we did not find''.

\section{Reproduction, data and licences}
\label{sec:supp_repro}
Code, cache recipe, frozen protocol, development and sealed result files, and commands are in the separate research artifact (\texttt{REPRODUCE.md}).
The full COCO val2017 and PASCAL VOC2007 test image sets can be downloaded from their official hosts and verified by SHA-256.
Detector weights are torchvision's public COCO weights.
The example image in \cref{fig:example} is COCO val2017 image 356387 (Flickr, CC BY 2.0).
No new data were collected and no paid service was used.

\section{Per-configuration results}
\label{sec:supp_perfam}
\begin{figure}[!htbp]\centering
\includegraphics[width=\linewidth]{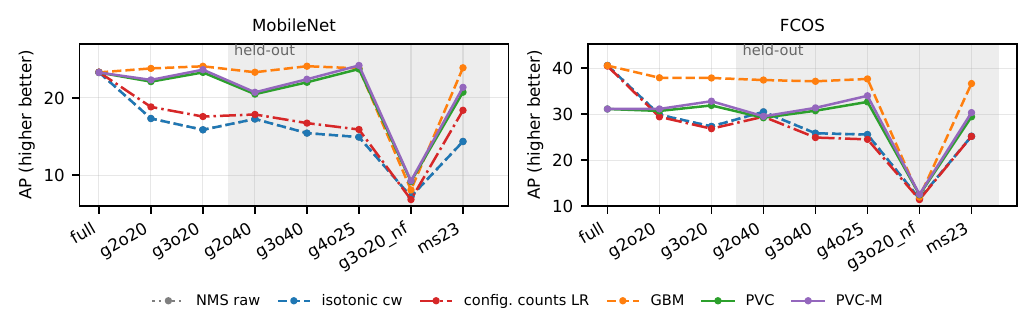}
\caption{AP per tiling configuration on COCO sealed images (unthresholded detections); the shaded configurations were never used for fitting or selection. Class-wise isotonic calibration leaves the ranking of raw scores nearly unchanged, so its curve lies on the raw one.}
\label{fig:families_ap}
\end{figure}

\Cref{tab:perfam_laece,tab:perfam_ap,tab:perfam_aps} give LaECE$_0$, AP and AP$_\text{S}$ of the frozen arms on each of the eight configurations (\cref{fig:families_ap} plots AP), and \cref{tab:counts} the number of detections on which the calibration metrics are computed.
Detector names are abbreviated as in the main text: MobileNet is Faster R-CNN with a MobileNetV3-Large-320 FPN backbone, FCOS is FCOS with a ResNet-50 FPN backbone.
\begin{table}[!htbp]\centering\scriptsize
\begin{adjustbox}{max width=\linewidth}\begin{tabular}{lrrrrrrrr}
\toprule
Method & \texttt{full} & \texttt{g2o20} & \texttt{g3o20} & \texttt{g2o40} & \texttt{g3o40} & \texttt{g4o25} & \texttt{g3o20\_nf} & \texttt{ms23}\\
\midrule
NMS, raw score & 21.8 & 52.8 & 59.1 & 51.7 & 60.7 & 62.0 & 61.8 & 64.6\\
Platt, class-wise & 27.3 & 13.9 & 14.8 & 14.5 & 16.5 & 15.9 & 15.9 & 18.5\\
Isotonic, class-wise & 24.0 & 11.8 & 15.3 & 11.6 & 16.8 & 17.4 & 16.7 & 19.7\\
Two-threshold isotonic~\cite{kuzucu2024calibration} & 24.0 & 11.9 & 15.3 & 11.6 & 16.8 & 17.4 & 16.7 & 19.7\\
Size-conditional isotonic~\cite{gilg2023boxsize} & 31.3 & 12.6 & 13.5 & 12.7 & 14.7 & 15.6 & 14.0 & 16.0\\
Source-conditional LR$^\dagger$ & 14.8 & 14.4 & 13.6 & 15.1 & 14.2 & 13.4 & 23.3 & 14.2\\
QASHI-style rule + Platt$^\dagger$ & 42.8 & 13.5 & 12.7 & 16.0 & 16.9 & 13.1 & 13.9 & 17.6\\
Configuration counts LR & 10.6 & 14.9 & 20.1 & 14.5 & 13.8 & 20.9 & 21.7 & 13.0\\
Coverage-gated LR$^\dagger$ & 13.5 & 15.1 & 13.7 & 16.2 & 14.4 & 12.9 & 20.2 & 14.2\\
GBM, all features$^\dagger$ & 9.2 & 13.0 & 16.8 & 12.3 & 14.4 & 19.4 & 10.7 & 14.0\\
PVC (per-view isotonic, max fusion) & 12.4 & 9.5 & 9.8 & 10.6 & 10.1 & 9.6 & 17.3 & 11.8\\
PVC + S2 (PVC-M without miss term) & 13.9 & 9.5 & 9.6 & 9.7 & 9.3 & 10.0 & 18.6 & 10.3\\
\textbf{PVC-M (proposed)} & 12.9 & 9.4 & 10.0 & 9.8 & 8.7 & 10.2 & 16.4 & 10.2\\
\bottomrule
\end{tabular}\end{adjustbox}
\\[4pt]
\begin{adjustbox}{max width=\linewidth}\begin{tabular}{lrrrrrrrr}
\toprule
Method & \texttt{full} & \texttt{g2o20} & \texttt{g3o20} & \texttt{g2o40} & \texttt{g3o40} & \texttt{g4o25} & \texttt{g3o20\_nf} & \texttt{ms23}\\
\midrule
NMS, raw score & 12.3 & 31.7 & 36.9 & 31.3 & 39.6 & 39.4 & 43.0 & 43.7\\
Platt, class-wise & 30.9 & 16.4 & 15.7 & 16.4 & 17.3 & 16.0 & 17.6 & 18.3\\
Isotonic, class-wise & 27.3 & 12.4 & 13.6 & 12.7 & 16.1 & 15.1 & 16.9 & 19.0\\
Two-threshold isotonic~\cite{kuzucu2024calibration} & 27.3 & 12.4 & 13.6 & 12.7 & 16.1 & 15.1 & 17.0 & 19.0\\
Size-conditional isotonic~\cite{gilg2023boxsize} & 33.9 & 14.5 & 15.0 & 14.3 & 14.6 & 15.9 & 15.8 & 16.4\\
Source-conditional LR$^\dagger$ & 18.4 & 16.7 & 16.3 & 16.5 & 15.7 & 16.5 & 23.1 & 15.9\\
QASHI-style rule + Platt$^\dagger$ & 48.9 & 16.8 & 15.0 & 17.6 & 15.3 & 14.7 & 15.8 & 14.9\\
Configuration counts LR & 14.3 & 18.3 & 20.9 & 17.9 & 18.3 & 24.8 & 19.8 & 19.0\\
Coverage-gated LR$^\dagger$ & 17.2 & 17.9 & 17.3 & 19.3 & 17.9 & 18.0 & 23.4 & 17.3\\
GBM, all features$^\dagger$ & 13.5 & 16.5 & 18.1 & 15.5 & 17.5 & 19.9 & 15.5 & 16.2\\
PVC (per-view isotonic, max fusion) & 12.9 & 12.3 & 12.9 & 13.0 & 11.9 & 14.7 & 18.8 & 12.7\\
PVC + S2 (PVC-M without miss term) & 12.0 & 11.1 & 11.5 & 11.5 & 10.7 & 13.5 & 17.9 & 10.6\\
\textbf{PVC-M (proposed)} & 11.8 & 11.0 & 11.3 & 11.6 & 10.6 & 13.9 & 16.8 & 10.6\\
\bottomrule
\end{tabular}\end{adjustbox}

\caption{LaECE$_0$ ($\times100$) per configuration on COCO sealed images; top: MobileNet, bottom: FCOS. The first three columns are seen configurations.}
\label{tab:perfam_laece}
\end{table}
\begin{table}[!htbp]\centering\scriptsize
\begin{adjustbox}{max width=\linewidth}\begin{tabular}{lrrrrrrrr}
\toprule
Method & \texttt{full} & \texttt{g2o20} & \texttt{g3o20} & \texttt{g2o40} & \texttt{g3o40} & \texttt{g4o25} & \texttt{g3o20\_nf} & \texttt{ms23}\\
\midrule
NMS, raw score & 23.3 & 17.3 & 15.9 & 17.3 & 15.4 & 14.9 & 7.2 & 14.3\\
Platt, class-wise & 23.3 & 17.3 & 15.9 & 17.3 & 15.4 & 14.9 & 7.2 & 14.3\\
Isotonic, class-wise & 23.3 & 17.3 & 15.9 & 17.3 & 15.4 & 14.9 & 7.2 & 14.3\\
Two-threshold isotonic~\cite{kuzucu2024calibration} & 16.2 & 13.9 & 13.0 & 13.9 & 12.9 & 12.5 & 5.8 & 12.3\\
Size-conditional isotonic~\cite{gilg2023boxsize} & 23.3 & 17.3 & 15.9 & 17.4 & 15.5 & 14.8 & 7.5 & 14.5\\
Source-conditional LR$^\dagger$ & 23.2 & 20.5 & 21.2 & 19.5 & 20.1 & 21.8 & 7.3 & 19.3\\
QASHI-style rule + Platt$^\dagger$ & 23.3 & 18.0 & 16.7 & 17.5 & 15.2 & 15.0 & 7.0 & 14.8\\
Configuration counts LR & 23.3 & 18.8 & 17.6 & 17.8 & 16.7 & 15.9 & 6.8 & 18.4\\
Coverage-gated LR$^\dagger$ & 23.1 & 23.3 & 24.0 & 22.1 & 23.3 & 24.1 & 7.7 & 22.7\\
GBM, all features$^\dagger$ & 23.3 & 23.8 & 24.1 & 23.3 & 24.1 & 23.8 & 8.1 & 23.9\\
PVC (per-view isotonic, max fusion) & 23.3 & 22.1 & 23.3 & 20.5 & 22.0 & 23.7 & 9.2 & 20.7\\
PVC + S2 (PVC-M without miss term) & 23.3 & 22.1 & 23.3 & 20.5 & 22.0 & 23.7 & 9.2 & 20.7\\
\textbf{PVC-M (proposed)} & 23.3 & 22.3 & 23.6 & 20.7 & 22.4 & 24.2 & 9.3 & 21.3\\
\bottomrule
\end{tabular}\end{adjustbox}
\\[4pt]
\begin{adjustbox}{max width=\linewidth}\begin{tabular}{lrrrrrrrr}
\toprule
Method & \texttt{full} & \texttt{g2o20} & \texttt{g3o20} & \texttt{g2o40} & \texttt{g3o40} & \texttt{g4o25} & \texttt{g3o20\_nf} & \texttt{ms23}\\
\midrule
NMS, raw score & 40.6 & 29.9 & 27.3 & 30.5 & 25.8 & 25.6 & 11.6 & 25.2\\
Platt, class-wise & 40.6 & 29.9 & 27.3 & 30.5 & 25.8 & 25.6 & 11.6 & 25.2\\
Isotonic, class-wise & 40.6 & 29.9 & 27.3 & 30.5 & 25.8 & 25.6 & 11.6 & 25.2\\
Two-threshold isotonic~\cite{kuzucu2024calibration} & 26.4 & 23.8 & 22.3 & 24.3 & 21.3 & 21.3 & 9.0 & 21.6\\
Size-conditional isotonic~\cite{gilg2023boxsize} & 40.4 & 29.7 & 26.7 & 30.4 & 25.5 & 24.5 & 11.7 & 24.7\\
Source-conditional LR$^\dagger$ & 40.2 & 34.5 & 35.0 & 33.9 & 33.1 & 35.6 & 11.6 & 31.9\\
QASHI-style rule + Platt$^\dagger$ & 40.6 & 31.4 & 28.8 & 31.5 & 26.6 & 26.0 & 11.1 & 27.2\\
Configuration counts LR & 40.5 & 29.4 & 26.8 & 29.4 & 24.9 & 24.5 & 11.4 & 25.2\\
Coverage-gated LR$^\dagger$ & 40.2 & 37.5 & 37.7 & 36.9 & 36.5 & 37.4 & 12.7 & 35.1\\
GBM, all features$^\dagger$ & 40.6 & 37.9 & 37.9 & 37.4 & 37.1 & 37.7 & 12.0 & 36.7\\
PVC (per-view isotonic, max fusion) & 31.1 & 30.7 & 31.9 & 29.2 & 30.7 & 32.7 & 12.5 & 29.4\\
PVC + S2 (PVC-M without miss term) & 31.1 & 30.7 & 31.9 & 29.2 & 30.7 & 32.7 & 12.5 & 29.4\\
\textbf{PVC-M (proposed)} & 31.1 & 31.1 & 32.8 & 29.5 & 31.4 & 34.0 & 12.6 & 30.3\\
\bottomrule
\end{tabular}\end{adjustbox}

\caption{AP ($\times100$) per configuration on COCO sealed images; top: MobileNet, bottom: FCOS.}
\label{tab:perfam_ap}
\end{table}
\begin{table}[!htbp]\centering\scriptsize
\begin{adjustbox}{max width=\linewidth}\begin{tabular}{lrrrrrrrr}
\toprule
Method & \texttt{full} & \texttt{g2o20} & \texttt{g3o20} & \texttt{g2o40} & \texttt{g3o40} & \texttt{g4o25} & \texttt{g3o20\_nf} & \texttt{ms23}\\
\midrule
NMS, raw score & 2.7 & 7.5 & 9.1 & 7.7 & 9.9 & 8.8 & 9.0 & 9.4\\
GBM, all features$^\dagger$ & 2.8 & 8.1 & 10.2 & 8.0 & 10.3 & 9.4 & 8.9 & 10.8\\
PVC (per-view isotonic, max fusion) & 2.7 & 6.9 & 9.1 & 7.1 & 9.6 & 9.3 & 9.4 & 9.3\\
\textbf{PVC-M (proposed)} & 2.7 & 7.1 & 9.3 & 7.4 & 9.7 & 9.6 & 9.6 & 10.1\\
\bottomrule
\end{tabular}\end{adjustbox}
\\[4pt]
\begin{adjustbox}{max width=\linewidth}\begin{tabular}{lrrrrrrrr}
\toprule
Method & \texttt{full} & \texttt{g2o20} & \texttt{g3o20} & \texttt{g2o40} & \texttt{g3o40} & \texttt{g4o25} & \texttt{g3o20\_nf} & \texttt{ms23}\\
\midrule
NMS, raw score & 23.5 & 24.5 & 20.1 & 25.9 & 22.7 & 17.4 & 17.4 & 22.3\\
GBM, all features$^\dagger$ & 23.6 & 26.9 & 24.9 & 27.6 & 26.9 & 23.9 & 16.1 & 26.5\\
PVC (per-view isotonic, max fusion) & 21.8 & 24.3 & 22.2 & 25.1 & 24.3 & 20.0 & 17.8 & 23.2\\
\textbf{PVC-M (proposed)} & 21.8 & 24.9 & 23.3 & 25.5 & 25.4 & 21.9 & 18.2 & 24.2\\
\bottomrule
\end{tabular}\end{adjustbox}

\caption{Small-object AP (AP$_\text{S}$, $\times100$) per configuration on COCO sealed images; top: MobileNet, bottom: FCOS. Tiling raises AP$_\text{S}$ for MobileNet and not for FCOS.}
\label{tab:perfam_aps}
\end{table}
\begin{table}[!htbp]\centering\scriptsize
\begin{adjustbox}{max width=\linewidth}\begin{tabular}{lrrrrrrrr}
\toprule
Arm & \texttt{full} & \texttt{g2o20} & \texttt{g3o20} & \texttt{g2o40} & \texttt{g3o40} & \texttt{g4o25} & \texttt{g3o20\_nf} & \texttt{ms23}\\
\midrule
NMS, raw score & 7872 & 21864 & 31600 & 20526 & 33032 & 40777 & 27000 & 41829\\
Isotonic, class-wise & 7872 & 21864 & 31600 & 20526 & 33032 & 40777 & 27000 & 41829\\
GBM, all features$^\dagger$ & 15351 & 16388 & 16412 & 16309 & 17163 & 15850 & 29300 & 16691\\
PVC (per-view isotonic, max fusion) & 11643 & 16973 & 18362 & 17783 & 19951 & 19494 & 7092 & 23268\\
\textbf{PVC-M (proposed)} & 13560 & 17558 & 18110 & 18492 & 19959 & 18679 & 11755 & 22524\\
\bottomrule
\end{tabular}\end{adjustbox}
\\[4pt]
\begin{adjustbox}{max width=\linewidth}\begin{tabular}{lrrrrrrrr}
\toprule
Arm & \texttt{full} & \texttt{g2o20} & \texttt{g3o20} & \texttt{g2o40} & \texttt{g3o40} & \texttt{g4o25} & \texttt{g3o20\_nf} & \texttt{ms23}\\
\midrule
NMS, raw score & 6044 & 12532 & 15846 & 12039 & 16863 & 18623 & 13127 & 20648\\
Isotonic, class-wise & 6044 & 12532 & 15846 & 12039 & 16863 & 18623 & 13127 & 20648\\
GBM, all features$^\dagger$ & 9984 & 9948 & 9251 & 10064 & 9638 & 9100 & 8325 & 10068\\
PVC (per-view isotonic, max fusion) & 10113 & 11025 & 10468 & 11638 & 11211 & 10171 & 3891 & 12088\\
\textbf{PVC-M (proposed)} & 10304 & 11116 & 10338 & 11765 & 11181 & 9819 & 4158 & 11936\\
\bottomrule
\end{tabular}\end{adjustbox}

\caption{Number of detections above each arm's LRP-optimal thresholds on COCO sealed images (the set on which calibration is measured); top: MobileNet (3019 images), bottom: FCOS (1500 images).}
\label{tab:counts}
\end{table}

\begin{table}[!htbp]
\centering\small\setlength{\tabcolsep}{2.5pt}
\begin{adjustbox}{max width=\linewidth}\begin{tabular}{lrrrr}
\toprule
 & \multicolumn{2}{c}{COCO} & \multicolumn{2}{c}{VOC}\\
\cmidrule(lr){2-3}\cmidrule(lr){4-5}
Configuration & MobileNet & FCOS & MobileNet & FCOS\\
\midrule
\texttt{full} & $+0.5$\,(0.2) & $-1.0$\,(0.5) & $+0.9$\,(0.2) & $-1.9$\,(0.6)\\
\texttt{g2o20} & $-0.1$\,(0.3) & $-1.3$\,(0.4) & $-0.7$\,(0.3) & $-1.9$\,(0.6)\\
\texttt{g3o20} & $+0.2$\,(0.2) & $-1.7$\,(0.5) & $-0.3$\,(0.3) & $-1.1$\,(0.7)\\
\midrule
\texttt{g2o40} & $-0.8$\,(0.3) & $-1.4$\,(0.4) & $-2.6$\,(0.3) & $-2.6$\,(0.5)\\
\texttt{g3o40} & $-1.4$\,(0.3) & $-1.3$\,(0.4) & $-1.3$\,(0.3) & $-2.1$\,(0.6)\\
\texttt{g4o25} & $+0.6$\,(0.2) & $-0.8$\,(0.5) & $-0.2$\,(0.3) & $-1.1$\,(0.6)\\
\texttt{g3o20\_nf} & $-0.9$\,(0.4) & $-2.0$\,(0.5) & $-3.5$\,(0.8) & $-1.6$\,(0.9)\\
\texttt{ms23} & $-1.7$\,(0.3) & $-2.2$\,(0.4) & $-2.4$\,(0.3) & $-2.2$\,(0.7)\\
\midrule
held-out won & 4/5 & 5/5 & 5/5 & 5/5\\
\bottomrule
\end{tabular}\end{adjustbox}

\caption{PVC-M minus PVC in LaECE$_0$ per configuration ($\times100$, bootstrap SE in parentheses; negative favours PVC-M). The first three rows are seen configurations.}
\label{tab:percfg}
\end{table}

\section{Mechanism controls}
\label{sec:supp_controls}
\Cref{tab:controls} reports two controls that change the set of crops without adding evidence about any box.
\begin{table}[!htbp]
\centering
\small
\setlength{\tabcolsep}{3pt}
\begin{adjustbox}{max width=\linewidth}\begin{tabular}{lrrrr}
\toprule
 & \multicolumn{2}{c}{MobileNet} & \multicolumn{2}{c}{FCOS}\\
Arm & dup. & empty & dup. & empty\\
\midrule
NMS, raw score & 0\% / 0.000 & 0\% / 0.000 & 0\% / 0.000 & 0\% / 0.000\\
Isotonic, class-wise & 0\% / 0.000 & 0\% / 0.000 & 0\% / 0.000 & 0\% / 0.000\\
Configuration counts LR & 100\% / 0.046 & 100\% / 0.022 & 100\% / 0.028 & 100\% / 0.033\\
Coverage-gated LR$^\dagger$ & 28\% / 0.002 & $<$1\% / 0.000 & 27\% / 0.004 & $<$1\% / 0.000\\
GBM, all features$^\dagger$ & 34\% / 0.006 & 12\% / 0.001 & 34\% / 0.007 & 13\% / 0.001\\
PVC (per-view isotonic, max fusion) & 0\% / 0.000 & 0\% / 0.000 & 0\% / 0.000 & 0\% / 0.000\\
\textbf{PVC-M (proposed)} & 20\% / 0.001 & $<$1\% / 0.000 & 13\% / 0.000 & $<$1\% / 0.000\\
WBF avg & 100\% / 0.044 & 100\% / 0.033 & 97\% / 0.068 & 97\% / 0.050\\
WBF absent-aware avg & 100\% / 0.043 & 100\% / 0.033 & 100\% / 0.043 & 100\% / 0.033\\
WBF max & 0\% / 0.000 & 0\% / 0.000 & 0\% / 0.000 & 0\% / 0.000\\
Soft-NMS & 0\% / 0.000 & 0\% / 0.000 & $<$1\% / 0.000 & $<$1\% / 0.000\\
SAHI greedy NMM, floor 0.01 & 0\% / 0.000 & 0\% / 0.000 & 0\% / 0.000 & 0\% / 0.000\\
\bottomrule
\end{tabular}\end{adjustbox}
\caption{Mechanism controls on 300 development images (\texttt{g2o20}): share of candidates whose score changes and 95th-percentile absolute change when one tile is duplicated (dup.) or an empty corner crop is added (empty).}
\label{tab:controls}
\end{table}

A duplicated crop adds no pixels and a small empty corner crop covers almost no candidate; a score that changes under either depends on the configuration rather than on evidence about the box. For the count-normalised rules the dependence follows from their formulas (\cref{sec:method}); the control measures how many scores it affects and by how much. WBF's averaging variants and count features change every score; the max-type rules, class-wise calibration and PVC change none; PVC-M and GBM change a minority of scores slightly (through the miss fraction and count features): under duplication PVC-M changes \nm{ctl.mob.pvmissnosize.dup.frac}\% / \nm{ctl.fcos.pvmissnosize.dup.frac}\% of scores, with a mean absolute change of \nm{ctl.mob.pvmissnosize.dup.mean} / \nm{ctl.fcos.pvmissnosize.dup.mean}.

\section{Second source, full tables, ablations and fusion block}
\label{sec:supp_more}
\Cref{tab:voc} is the VOC counterpart of the main comparison; \cref{tab:full_mob,tab:full_fcos} add small-object AP to the COCO comparison; \cref{tab:abl_mob,tab:abl_fcos,tab:ablvoc_mob,tab:ablvoc_fcos} list the variants of our own model, the development variants and the post-hoc arms; \cref{tab:fused_mob,tab:fused_fcos} give the geometry-changing fusion arms.
\IfFileExists{tables/voc.tex}{\begin{table}[!htbp]
\centering
\small
\setlength{\tabcolsep}{2.5pt}
\begin{adjustbox}{max width=\linewidth}\begin{tabular}{lrrrrrrrrrrrr}
\toprule
 & \multicolumn{6}{c}{MobileNet} & \multicolumn{6}{c}{FCOS}\\
\cmidrule(lr){2-7}\cmidrule(lr){8-13}
 & \multicolumn{3}{c}{LaECE$_0\downarrow$} & & &  & \multicolumn{3}{c}{LaECE$_0\downarrow$}\\
Method & seen & held-out & worst & LaACE$_0\downarrow$ & LRP$\downarrow$ & AP$\uparrow$ & seen & held-out & worst & LaACE$_0\downarrow$ & LRP$\downarrow$ & AP$\uparrow$\\
\midrule
NMS, raw score & 48.1 & 66.7 & 71.5 & 68.4 & 80.2 & 22.7 & 28.3 & 42.8 & 51.3 & 50.4 & 75.8 & 30.1\\
Platt, class-wise & 19.0 & 20.7 & 24.7 & 31.6 & 80.2 & 22.7 & 20.5 & 19.6 & 22.0 & 31.8 & 75.8 & 30.1\\
Isotonic, class-wise & 19.1 & 21.3 & 25.5 & 33.3 & 80.2 & 22.7 & 18.2 & 19.3 & 24.1 & 33.7 & 75.8 & 30.1\\
Two-threshold isotonic~\cite{kuzucu2024calibration} & 19.1 & 21.3 & 25.5 & 33.2 & 80.2 & 19.9 & 18.2 & 19.3 & 24.2 & 33.7 & 75.8 & 26.3\\
Size-conditional isotonic~\cite{gilg2023boxsize} & 19.3 & 16.4 & 19.5 & 31.6 & 80.2 & 22.5 & 20.0 & 16.0 & 19.3 & 31.6 & 76.5 & 28.9\\
Source-conditional LR$^\dagger$ & 11.3 & 13.0 & 15.8 & 26.0 & 72.0 & 32.9 & 14.4 & 14.5 & 16.9 & \textbf{27.4} & 65.5 & 40.7\\
QASHI-style rule + Platt$^\dagger$ & 21.7 & 16.9 & 20.5 & 28.1 & 79.3 & 21.1 & 25.3 & 15.1 & 17.9 & 27.4 & 76.4 & 29.5\\
\midrule
Configuration counts LR & 12.0 & 15.3 & 20.6 & 29.1 & 76.6 & 23.9 & 16.5 & 19.7 & 29.3 & 31.9 & 76.5 & 27.5\\
Coverage-gated LR$^\dagger$ & 10.3 & 13.8 & 26.9 & 25.3 & 66.0 & 35.9 & 14.8 & 17.6 & 29.0 & 29.0 & 58.0 & 43.7\\
GBM, all features$^\dagger$ & 12.8 & 14.9 & 25.0 & 28.5 & \textbf{60.3} & 35.7 & 14.9 & 15.2 & 19.0 & 30.2 & 56.5 & 42.4\\
\midrule
PVC (per-view isotonic, max fusion) & 10.2 & 12.8 & 16.4 & 29.2 & 67.5 & 34.2 & 11.8 & 15.2 & 20.6 & 36.5 & 70.0 & 33.6\\
PVC + S2 (PVC-M without miss term) & 10.5 & 11.7 & 15.9 & 28.7 & 67.5 & 34.2 & \textbf{9.9} & \textbf{13.0} & 18.6 & 34.0 & 70.0 & 33.6\\
\textbf{PVC-M (proposed)} & 10.1 & \textbf{10.8} & 12.9 & 28.3 & 66.5 & 34.7 & 10.2 & 13.2 & 19.0 & 34.3 & 69.5 & 34.1\\
\midrule
\multicolumn{13}{l}{\emph{Post-hoc, after the sealed results were known (Sec.~\ref{sec:posthoc})}}\\
Coverage-gated LR$^\ddagger$ & \textbf{9.8} & 11.8 & 19.4 & \textbf{24.4} & 65.6 & \textbf{36.7} & 13.9 & 15.3 & 21.5 & 27.8 & 57.2 & \textbf{44.6}\\
GBM$^\ddagger$ & 12.7 & 13.5 & 21.9 & 28.1 & 61.2 & 36.2 & 14.4 & 15.2 & 18.8 & 30.2 & \textbf{56.1} & 43.4\\
QASHI-style rule + Platt$^\ddagger$ + S2 & 13.4 & 11.9 & 13.2 & 29.4 & 70.4 & 28.7 & 19.7 & 14.1 & \textbf{15.3} & 30.6 & 69.0 & 38.2\\
GBM$^\ddagger$ + S2 & 12.2 & 12.8 & 21.3 & 27.7 & 61.2 & 36.2 & 13.5 & 14.3 & 17.0 & 29.5 & \textbf{56.1} & 43.4\\
PVC-M, own score & 10.3 & 10.9 & \textbf{12.7} & 28.2 & 66.5 & 34.9 & 14.7 & 15.5 & 19.6 & 33.7 & 66.1 & 37.2\\
\bottomrule
\end{tabular}\end{adjustbox}
\caption{PASCAL VOC2007 sealed images with calibrators and thresholds fit on COCO calibration images (no refitting); same columns and marks as Tab.~\ref{tab:main}.}
\label{tab:voc}
\end{table}
}{}
\begin{table}[!htbp]
\centering
\small
\setlength{\tabcolsep}{3pt}
\begin{adjustbox}{max width=\linewidth}\begin{tabular}{lrrrrrr}
\toprule
 & \multicolumn{1}{c}{seen} & \multicolumn{5}{c}{held-out configurations (mean of 5)}\\
\cmidrule(lr){2-2}\cmidrule(lr){3-7}
Method & LaECE$_0\downarrow$ seen & LaECE$_0\downarrow$ & LaACE$_0\downarrow$ & LRP$\downarrow$ & AP$\uparrow$ & AP$_\text{S}\uparrow$\\
\midrule
NMS, raw score & 44.6 & 60.2 & 60.8 & 84.1 & 13.8 & 9.0\\
Platt, class-wise & 18.7 & 16.3 & 28.2 & 84.1 & 13.8 & 9.0\\
Isotonic, class-wise & 17.0 & 16.4 & 30.1 & 84.1 & 13.8 & 9.0\\
Two-threshold isotonic~\cite{kuzucu2024calibration} & 17.1 & 16.4 & 30.1 & 84.1 & 11.5 & 5.4\\
Size-conditional isotonic~\cite{gilg2023boxsize} & 19.1 & 14.6 & 29.7 & 84.2 & 13.9 & 8.9\\
Source-conditional LR$^\dagger$ & 14.3 & 16.0 & 27.2 & 82.4 & 17.6 & 7.3\\
QASHI-style rule + Platt$^\dagger$ & 23.0 & 15.5 & 26.2 & 83.1 & 13.9 & 8.8\\
\midrule
Configuration counts LR & 15.2 & 16.8 & 28.1 & 82.9 & 15.1 & 8.3\\
Coverage-gated LR$^\dagger$ & 14.1 & 15.6 & \textbf{25.8} & 77.9 & 20.0 & 9.4\\
GBM, all features$^\dagger$ & 13.0 & 14.1 & 26.9 & \textbf{75.5} & \textbf{20.6} & \textbf{9.5}\\
\midrule
PVC (per-view isotonic, max fusion) & \textbf{10.6} & 11.9 & 27.4 & 79.0 & 19.2 & 8.9\\
PVC + S2 (PVC-M without miss term) & 11.0 & 11.6 & 27.3 & 79.0 & 19.2 & 8.9\\
\textbf{PVC-M (proposed)} & 10.8 & \textbf{11.0} & 27.2 & 78.5 & 19.6 & 9.3\\
\bottomrule
\end{tabular}\end{adjustbox}
\caption{COCO sealed images, MobileNet. Calibration metrics on thresholded detections, AP on unthresholded ones; all values $\times100$; best per column in bold. $^\dagger$: frozen arm with one or two defective source-view features (Sec.~\ref{sec:posthoc}); S2: second calibration stage of PVC-M.}
\label{tab:full_mob}
\end{table}

\begin{table}[!htbp]
\centering
\small
\setlength{\tabcolsep}{3pt}
\begin{adjustbox}{max width=\linewidth}\begin{tabular}{lrrrrrr}
\toprule
 & \multicolumn{1}{c}{seen} & \multicolumn{5}{c}{held-out configurations (mean of 5)}\\
\cmidrule(lr){2-2}\cmidrule(lr){3-7}
Method & LaECE$_0\downarrow$ seen & LaECE$_0\downarrow$ & LaACE$_0\downarrow$ & LRP$\downarrow$ & AP$\uparrow$ & AP$_\text{S}\uparrow$\\
\midrule
NMS, raw score & 27.0 & 39.4 & 45.5 & 77.6 & 23.7 & 21.1\\
Platt, class-wise & 21.0 & 17.1 & 29.8 & 77.6 & 23.7 & 21.1\\
Isotonic, class-wise & 17.8 & 15.9 & 31.5 & 77.6 & 23.7 & 21.1\\
Two-threshold isotonic~\cite{kuzucu2024calibration} & 17.8 & 16.0 & 31.5 & 77.6 & 19.5 & 14.8\\
Size-conditional isotonic~\cite{gilg2023boxsize} & 21.1 & 15.4 & 31.0 & 78.1 & 23.4 & 20.7\\
Source-conditional LR$^\dagger$ & 17.1 & 17.5 & 28.9 & 73.2 & 29.2 & 21.8\\
QASHI-style rule + Platt$^\dagger$ & 26.9 & 15.6 & \textbf{27.4} & 77.4 & 24.5 & 21.8\\
\midrule
Configuration counts LR & 17.8 & 19.9 & 31.3 & 78.5 & 23.1 & 21.3\\
Coverage-gated LR$^\dagger$ & 17.5 & 19.2 & 28.9 & 69.2 & 31.7 & 23.9\\
GBM, all features$^\dagger$ & 16.0 & 16.9 & 29.5 & \textbf{67.2} & \textbf{32.2} & \textbf{24.2}\\
\midrule
PVC (per-view isotonic, max fusion) & 12.7 & 14.2 & 34.4 & 74.1 & 26.9 & 22.1\\
PVC + S2 (PVC-M without miss term) & 11.5 & 12.8 & 32.7 & 74.1 & 26.9 & 22.1\\
\textbf{PVC-M (proposed)} & \textbf{11.4} & \textbf{12.7} & 32.7 & 73.5 & 27.6 & 23.0\\
\bottomrule
\end{tabular}\end{adjustbox}
\caption{COCO sealed images, FCOS. Calibration metrics on thresholded detections, AP on unthresholded ones; all values $\times100$; best per column in bold. $^\dagger$: frozen arm with one or two defective source-view features (Sec.~\ref{sec:posthoc}); S2: second calibration stage of PVC-M.}
\label{tab:full_fcos}
\end{table}

\begin{table}[!htbp]
\centering
\small
\setlength{\tabcolsep}{3pt}
\begin{adjustbox}{max width=\linewidth}\begin{tabular}{lrrrrrr}
\toprule
 & \multicolumn{1}{c}{seen} & \multicolumn{5}{c}{held-out configurations (mean of 5)}\\
\cmidrule(lr){2-2}\cmidrule(lr){3-7}
Method & LaECE$_0\downarrow$ seen & LaECE$_0\downarrow$ & LaACE$_0\downarrow$ & LRP$\downarrow$ & AP$\uparrow$ & AP$_\text{S}\uparrow$\\
\midrule
\textbf{PVC-M (proposed)} & 10.8 & 11.0 & 27.2 & 78.5 & 19.6 & 9.3\\
PVC + S2 (PVC-M without miss term) & 11.0 & 11.6 & 27.3 & 79.0 & 19.2 & 8.9\\
PVC-M + size terms & 11.3 & 11.9 & 27.0 & 79.0 & 19.3 & 8.9\\
PVC + S2 + size terms & 11.3 & 12.3 & 26.8 & 79.8 & 18.8 & 8.7\\
PVC (per-view isotonic, max fusion) & \textbf{10.6} & 11.9 & 27.4 & 79.0 & 19.2 & 8.9\\
PVC-M + source-view type (post-hoc) & 10.7 & \textbf{10.9} & 26.0 & 77.9 & 21.1 & 9.5\\
\midrule
Opp-LR (logistic per-view model) & 13.5 & 15.3 & 26.9 & 78.0 & 19.7 & 8.9\\
Opp-LR without misses & 13.1 & 14.5 & 27.0 & 80.5 & 18.7 & 7.8\\
Opp-LR + view count & 13.4 & 15.2 & 26.7 & 77.9 & 19.7 & 8.9\\
Opp-LR, sum pooling & 17.8 & 19.3 & 29.9 & 81.2 & 18.8 & 8.2\\
Opp-LR, max pooling & 14.0 & 14.0 & 26.5 & 80.7 & 17.5 & 8.1\\
Opp-LR on isotonic-calibrated scores & 11.1 & 12.0 & 25.5 & 77.9 & 20.3 & 9.1\\
Opp-LR on iso.\ scores + final iso. & 10.8 & 11.5 & 26.1 & 77.9 & 20.3 & 9.1\\
\midrule
Position/size/edge LR$^\ddagger$ & 14.0 & 15.3 & 26.4 & 81.6 & 18.5 & 7.6\\
Source-conditional LR$^\ddagger$ & 13.5 & 14.3 & 26.0 & 81.1 & 18.8 & 7.4\\
QASHI-style rule + Platt$^\ddagger$ & 23.4 & 18.7 & 26.9 & 79.2 & 17.3 & 9.3\\
Coverage-gated LR$^\ddagger$ & 13.4 & 13.6 & \textbf{24.8} & 77.2 & 20.4 & 9.1\\
GBM$^\ddagger$ & 13.0 & 13.2 & 26.5 & \textbf{75.5} & \textbf{21.2} & \textbf{9.9}\\
\bottomrule
\end{tabular}\end{adjustbox}
\caption{PVC-M variants, development variants and post-hoc arms on COCO sealed images, MobileNet. $^\ddagger$: corrected features (post-hoc); S2: second calibration stage of PVC-M.}
\label{tab:abl_mob}
\end{table}

\begin{table}[!htbp]
\centering
\small
\setlength{\tabcolsep}{3pt}
\begin{adjustbox}{max width=\linewidth}\begin{tabular}{lrrrrrr}
\toprule
 & \multicolumn{1}{c}{seen} & \multicolumn{5}{c}{held-out configurations (mean of 5)}\\
\cmidrule(lr){2-2}\cmidrule(lr){3-7}
Method & LaECE$_0\downarrow$ seen & LaECE$_0\downarrow$ & LaACE$_0\downarrow$ & LRP$\downarrow$ & AP$\uparrow$ & AP$_\text{S}\uparrow$\\
\midrule
\textbf{PVC-M (proposed)} & \textbf{11.4} & \textbf{12.7} & 32.7 & 73.5 & 27.6 & 23.0\\
PVC + S2 (PVC-M without miss term) & 11.5 & 12.8 & 32.7 & 74.1 & 26.9 & 22.1\\
PVC-M + size terms & 12.8 & 14.6 & 32.1 & 75.2 & 26.5 & 22.4\\
PVC + S2 + size terms & 13.5 & 15.0 & 32.0 & 75.9 & 25.9 & 21.5\\
PVC (per-view isotonic, max fusion) & 12.7 & 14.2 & 34.4 & 74.1 & 26.9 & 22.1\\
PVC-M + source-view type (post-hoc) & 11.7 & 13.6 & 32.0 & 73.5 & 28.9 & 22.9\\
\midrule
Opp-LR (logistic per-view model) & 18.6 & 19.0 & 31.5 & 72.9 & 28.6 & 22.9\\
Opp-LR without misses & 18.1 & 18.9 & 31.6 & 74.9 & 27.3 & 21.1\\
Opp-LR + view count & 18.7 & 18.6 & 31.0 & 72.9 & 28.5 & 23.1\\
Opp-LR, sum pooling & 19.5 & 23.5 & 34.3 & 76.6 & 27.1 & 21.7\\
Opp-LR, max pooling & 17.9 & 17.5 & 30.5 & 77.9 & 24.9 & 20.6\\
Opp-LR on isotonic-calibrated scores & 15.2 & 16.9 & 31.8 & 72.9 & 29.0 & 23.5\\
Opp-LR on iso.\ scores + final iso. & 14.8 & 16.5 & 32.1 & 72.9 & 29.0 & 23.5\\
\midrule
Position/size/edge LR$^\ddagger$ & 17.3 & 17.1 & 28.7 & 72.3 & 30.0 & 21.8\\
Source-conditional LR$^\ddagger$ & 17.1 & 17.2 & 28.7 & 72.3 & 30.3 & 21.9\\
QASHI-style rule + Platt$^\ddagger$ & 22.8 & 15.6 & \textbf{27.4} & 72.8 & 29.5 & 23.0\\
Coverage-gated LR$^\ddagger$ & 17.5 & 17.3 & 27.8 & 67.9 & 32.5 & 24.2\\
GBM$^\ddagger$ & 16.1 & 17.4 & 29.5 & \textbf{66.5} & \textbf{32.8} & \textbf{24.6}\\
\bottomrule
\end{tabular}\end{adjustbox}
\caption{PVC-M variants, development variants and post-hoc arms on COCO sealed images, FCOS. $^\ddagger$: corrected features (post-hoc); S2: second calibration stage of PVC-M.}
\label{tab:abl_fcos}
\end{table}

\IfFileExists{tables/ablvoc_mob.tex}{\begin{table}[!htbp]
\centering
\small
\setlength{\tabcolsep}{3pt}
\begin{adjustbox}{max width=\linewidth}\begin{tabular}{lrrrrrr}
\toprule
 & \multicolumn{1}{c}{seen} & \multicolumn{5}{c}{held-out configurations (mean of 5)}\\
\cmidrule(lr){2-2}\cmidrule(lr){3-7}
Method & LaECE$_0\downarrow$ seen & LaECE$_0\downarrow$ & LaACE$_0\downarrow$ & LRP$\downarrow$ & AP$\uparrow$ & AP$_\text{S}\uparrow$\\
\midrule
\textbf{PVC-M (proposed)} & 10.1 & 10.8 & 28.3 & 66.5 & 34.7 & 16.3\\
PVC + S2 (PVC-M without miss term) & 10.5 & 11.7 & 28.7 & 67.5 & 34.2 & 15.6\\
PVC-M + size terms & 10.5 & 12.0 & 28.1 & 67.9 & 33.5 & 15.8\\
PVC + S2 + size terms & 10.5 & 12.3 & 27.9 & 69.4 & 32.8 & 15.1\\
PVC (per-view isotonic, max fusion) & 10.2 & 12.8 & 29.2 & 67.5 & 34.2 & 15.6\\
PVC-M + source-view type (post-hoc) & 10.6 & 12.0 & 26.7 & 66.3 & \textbf{37.9} & 16.8\\
\midrule
Opp-LR (logistic per-view model) & 10.4 & 11.0 & 26.1 & 64.4 & 34.6 & 14.6\\
Opp-LR without misses & 10.7 & 11.6 & 26.7 & 68.3 & 33.3 & 10.8\\
Opp-LR + view count & 10.4 & 11.0 & 26.1 & 64.3 & 34.6 & 14.5\\
Opp-LR, sum pooling & 18.5 & 18.1 & 31.5 & 64.5 & 34.8 & 12.5\\
Opp-LR, max pooling & 12.3 & 12.4 & 27.3 & 71.2 & 29.3 & 11.5\\
Opp-LR on isotonic-calibrated scores & \textbf{9.6} & \textbf{10.2} & 25.9 & 64.9 & 36.3 & 14.4\\
Opp-LR on iso.\ scores + final iso. & 9.8 & 10.2 & 26.6 & 64.9 & 36.3 & 14.4\\
\midrule
Position/size/edge LR$^\ddagger$ & 10.4 & 11.6 & 24.8 & 71.3 & 34.3 & 12.6\\
Source-conditional LR$^\ddagger$ & 10.5 & 11.6 & 24.9 & 70.3 & 34.7 & 12.8\\
QASHI-style rule + Platt$^\ddagger$ & 23.3 & 20.3 & 28.9 & 70.4 & 28.7 & 16.2\\
Coverage-gated LR$^\ddagger$ & 9.8 & 11.8 & \textbf{24.4} & 65.6 & 36.7 & 18.8\\
GBM$^\ddagger$ & 12.7 & 13.5 & 28.1 & \textbf{61.2} & 36.2 & \textbf{19.0}\\
\bottomrule
\end{tabular}\end{adjustbox}
\caption{PVC-M variants, development variants and post-hoc arms on PASCAL VOC2007 sealed images (calibrators fit on COCO), MobileNet. $^\ddagger$: corrected features (post-hoc); S2: second calibration stage of PVC-M.}
\label{tab:ablvoc_mob}
\end{table}
}{}
\IfFileExists{tables/ablvoc_fcos.tex}{\begin{table}[!htbp]
\centering
\small
\setlength{\tabcolsep}{3pt}
\begin{adjustbox}{max width=\linewidth}\begin{tabular}{lrrrrrr}
\toprule
 & \multicolumn{1}{c}{seen} & \multicolumn{5}{c}{held-out configurations (mean of 5)}\\
\cmidrule(lr){2-2}\cmidrule(lr){3-7}
Method & LaECE$_0\downarrow$ seen & LaECE$_0\downarrow$ & LaACE$_0\downarrow$ & LRP$\downarrow$ & AP$\uparrow$ & AP$_\text{S}\uparrow$\\
\midrule
\textbf{PVC-M (proposed)} & 10.2 & 13.2 & 34.3 & 69.5 & 34.1 & 31.0\\
PVC + S2 (PVC-M without miss term) & \textbf{9.9} & \textbf{13.0} & 34.0 & 70.0 & 33.6 & 30.2\\
PVC-M + size terms & 13.2 & 15.1 & 33.3 & 73.5 & 30.7 & 27.5\\
PVC + S2 + size terms & 13.1 & 15.3 & 32.7 & 74.6 & 30.3 & 27.3\\
PVC (per-view isotonic, max fusion) & 11.8 & 15.2 & 36.5 & 70.0 & 33.6 & 30.2\\
PVC-M + source-view type (post-hoc) & 11.3 & 13.9 & 33.0 & 68.9 & 37.6 & 32.3\\
\midrule
Opp-LR (logistic per-view model) & 17.4 & 16.2 & 31.5 & 68.0 & 34.8 & 29.4\\
Opp-LR without misses & 16.2 & 16.5 & 31.6 & 70.7 & 33.3 & 28.0\\
Opp-LR + view count & 17.5 & 17.0 & 31.7 & 68.5 & 34.3 & 29.1\\
Opp-LR, sum pooling & 16.2 & 19.7 & 33.5 & 66.2 & 36.0 & 29.1\\
Opp-LR, max pooling & 16.8 & 17.0 & 30.8 & 77.1 & 28.6 & 25.7\\
Opp-LR on isotonic-calibrated scores & 14.8 & 15.6 & 32.9 & 68.0 & 35.8 & 30.0\\
Opp-LR on iso.\ scores + final iso. & 14.7 & 15.8 & 33.1 & 68.0 & 35.8 & 30.0\\
\midrule
Position/size/edge LR$^\ddagger$ & 13.9 & 13.6 & \textbf{26.8} & 64.4 & 42.2 & 37.1\\
Source-conditional LR$^\ddagger$ & 15.0 & 14.1 & 27.0 & 63.4 & 42.2 & 36.2\\
QASHI-style rule + Platt$^\ddagger$ & 22.7 & 15.2 & 28.4 & 69.0 & 38.2 & 33.8\\
Coverage-gated LR$^\ddagger$ & 13.9 & 15.3 & 27.8 & 57.2 & \textbf{44.6} & \textbf{38.0}\\
GBM$^\ddagger$ & 14.4 & 15.2 & 30.2 & \textbf{56.1} & 43.4 & 36.0\\
\bottomrule
\end{tabular}\end{adjustbox}
\caption{PVC-M variants, development variants and post-hoc arms on PASCAL VOC2007 sealed images (calibrators fit on COCO), FCOS. $^\ddagger$: corrected features (post-hoc); S2: second calibration stage of PVC-M.}
\label{tab:ablvoc_fcos}
\end{table}
}{}
\IfFileExists{tables/fused_mob.tex}{\begin{table}[!htbp]
\centering
\small
\setlength{\tabcolsep}{3pt}
\begin{adjustbox}{max width=\linewidth}\begin{tabular}{lrrrrrr}
\toprule
 & \multicolumn{1}{c}{seen} & \multicolumn{5}{c}{held-out configurations (mean of 5)}\\
\cmidrule(lr){2-2}\cmidrule(lr){3-7}
Method & LaECE$_0\downarrow$ seen & LaECE$_0\downarrow$ & LaACE$_0\downarrow$ & LRP$\downarrow$ & AP$\uparrow$ & AP$_\text{S}\uparrow$\\
\midrule
SAHI greedy NMM, conf.\ 0.3 (post-hoc) + iso.\ cw & 14.6 & 16.8 & 30.0 & \textbf{78.2} & 17.4 & 7.4\\
SAHI greedy NMM, conf.\ 0.3 (post-hoc) + Platt & 16.3 & 15.7 & 29.7 & \textbf{78.2} & 17.4 & 7.4\\
SAHI greedy NMM, conf.\ 0.3 (post-hoc) & 37.9 & 50.3 & 51.4 & \textbf{78.2} & 17.4 & 7.4\\
SAHI greedy NMM, floor 0.01 + iso.\ cw & 13.2 & 14.8 & 26.8 & 81.6 & 11.6 & 5.0\\
SAHI greedy NMM, floor 0.01 + Platt & 15.5 & 14.1 & \textbf{24.6} & 81.6 & 11.6 & 5.0\\
SAHI greedy NMM, floor 0.01 & 42.6 & 54.1 & 54.8 & 81.6 & 11.6 & 5.0\\
SAHI NMS, conf.\ 0.3 (post-hoc) + iso.\ cw & 17.9 & 19.1 & 31.8 & 83.7 & 13.3 & 8.2\\
SAHI NMS, conf.\ 0.3 (post-hoc) + Platt & 19.8 & 15.9 & 30.6 & 83.7 & 13.3 & 8.2\\
SAHI NMS, conf.\ 0.3 (post-hoc) & 44.9 & 60.4 & 61.1 & 83.7 & 13.3 & 8.2\\
Soft-NMS + iso.\ cw & 18.4 & 16.6 & 30.3 & 86.3 & 12.8 & 8.8\\
Soft-NMS + Platt & 21.8 & 14.0 & 26.9 & 86.3 & 12.8 & 8.8\\
Soft-NMS & 47.4 & 65.2 & 65.7 & 86.3 & 12.8 & 8.8\\
WBF absent-aware avg + iso.\ cw & 20.2 & 28.5 & 37.1 & 86.6 & 16.5 & 9.1\\
WBF absent-aware avg + Platt & 24.4 & 35.0 & 40.0 & 86.6 & 16.5 & 9.1\\
WBF absent-aware avg & 23.3 & 29.0 & 37.1 & 86.6 & 16.5 & 9.1\\
WBF avg + iso.\ cw & 20.2 & 28.6 & 37.2 & 86.6 & 16.5 & 9.1\\
WBF avg + Platt & 24.5 & 35.1 & 40.1 & 86.6 & 16.5 & 9.1\\
WBF avg & 23.2 & 28.9 & 37.1 & 86.6 & 16.5 & 9.1\\
WBF box\&model avg + iso.\ cw & 20.1 & 28.5 & 37.1 & 86.7 & 16.5 & 9.1\\
WBF box\&model avg + Platt & 24.2 & 34.9 & 39.9 & 86.7 & 16.5 & 9.1\\
WBF box\&model avg & 23.1 & 28.9 & 37.1 & 86.7 & 16.5 & 9.1\\
WBF max + iso.\ cw & 17.0 & 16.4 & 30.1 & 84.0 & 14.2 & 9.0\\
WBF max + Platt & 21.6 & 15.4 & 27.7 & 84.0 & 14.2 & 9.0\\
WBF max & 44.5 & 60.1 & 60.8 & 84.0 & 14.2 & 9.0\\
\midrule
PVC (per-view isotonic, max fusion) & \textbf{10.6} & 11.9 & 27.4 & 79.0 & 19.2 & 8.9\\
\textbf{PVC-M (proposed)} & 10.8 & \textbf{11.0} & 27.2 & 78.5 & \textbf{19.6} & \textbf{9.3}\\
\bottomrule
\end{tabular}\end{adjustbox}
\caption{Geometry-changing fusion arms, COCO sealed, MobileNet.}
\label{tab:fused_mob}
\end{table}
}{}
\IfFileExists{tables/fused_fcos.tex}{\begin{table}[!htbp]
\centering
\small
\setlength{\tabcolsep}{3pt}
\begin{adjustbox}{max width=\linewidth}\begin{tabular}{lrrrrrr}
\toprule
 & \multicolumn{1}{c}{seen} & \multicolumn{5}{c}{held-out configurations (mean of 5)}\\
\cmidrule(lr){2-2}\cmidrule(lr){3-7}
Method & LaECE$_0\downarrow$ seen & LaECE$_0\downarrow$ & LaACE$_0\downarrow$ & LRP$\downarrow$ & AP$\uparrow$ & AP$_\text{S}\uparrow$\\
\midrule
SAHI greedy NMM, conf.\ 0.3 (post-hoc) + iso.\ cw & 14.0 & 17.0 & 28.9 & 77.0 & 16.4 & 15.2\\
SAHI greedy NMM, conf.\ 0.3 (post-hoc) + Platt & 16.9 & 17.1 & 27.0 & 77.0 & 16.4 & 15.2\\
SAHI greedy NMM, conf.\ 0.3 (post-hoc) & 28.1 & 37.9 & 42.8 & 77.0 & 16.4 & 15.2\\
SAHI greedy NMM, floor 0.01 + iso.\ cw & \textbf{8.0} & \textbf{6.9} & \textbf{14.7} & 91.2 & 0.8 & 1.9\\
SAHI greedy NMM, floor 0.01 + Platt & 12.1 & 9.3 & 14.8 & 91.2 & 0.8 & 1.9\\
SAHI greedy NMM, floor 0.01 & 52.1 & 57.0 & 57.6 & 91.2 & 0.8 & 1.9\\
SAHI NMS, conf.\ 0.3 (post-hoc) + iso.\ cw & 18.1 & 20.6 & 33.7 & 77.3 & 23.6 & 21.0\\
SAHI NMS, conf.\ 0.3 (post-hoc) + Platt & 20.3 & 18.8 & 31.2 & 77.3 & 23.6 & 21.0\\
SAHI NMS, conf.\ 0.3 (post-hoc) & 26.9 & 39.0 & 45.2 & 77.3 & 23.6 & 21.0\\
Soft-NMS + iso.\ cw & 19.8 & 15.3 & 32.1 & 80.7 & 21.7 & 19.3\\
Soft-NMS + Platt & 23.9 & 15.7 & 29.1 & 80.7 & 21.7 & 19.3\\
Soft-NMS & 31.0 & 44.5 & 49.7 & 80.7 & 21.7 & 19.3\\
WBF absent-aware avg + iso.\ cw & 30.6 & 37.3 & 41.2 & 96.5 & 17.0 & 16.7\\
WBF absent-aware avg + Platt & 33.7 & 42.1 & 44.6 & 96.5 & 17.0 & 16.7\\
WBF absent-aware avg & 29.6 & 33.5 & 37.8 & 96.5 & 17.0 & 16.7\\
WBF avg + iso.\ cw & 23.1 & 24.4 & 30.1 & 94.1 & 16.3 & 16.1\\
WBF avg + Platt & 26.8 & 28.7 & 32.7 & 94.1 & 16.3 & 16.1\\
WBF avg & 23.2 & 20.4 & 29.7 & 94.1 & 16.3 & 16.1\\
WBF box\&model avg + iso.\ cw & 33.5 & 32.1 & 35.3 & 97.9 & 13.8 & 14.2\\
WBF box\&model avg + Platt & 37.8 & 35.1 & 37.4 & 97.9 & 13.8 & 14.2\\
WBF box\&model avg & 32.1 & 27.3 & 31.8 & 97.9 & 13.8 & 14.2\\
WBF max + iso.\ cw & 16.7 & 15.2 & 29.9 & 78.5 & 21.6 & 20.2\\
WBF max + Platt & 21.0 & 15.7 & 27.8 & 78.5 & 21.6 & 20.2\\
WBF max & 27.5 & 40.4 & 44.7 & 78.5 & 21.6 & 20.2\\
\midrule
PVC (per-view isotonic, max fusion) & 12.7 & 14.2 & 34.4 & 74.1 & 26.9 & 22.1\\
\textbf{PVC-M (proposed)} & 11.4 & 12.7 & 32.7 & \textbf{73.5} & \textbf{27.6} & \textbf{23.0}\\
\bottomrule
\end{tabular}\end{adjustbox}
\caption{Geometry-changing fusion arms, COCO sealed, FCOS.}
\label{tab:fused_fcos}
\end{table}
}{}
The corrected-feature baselines in the VOC tables were run post-hoc; the frozen VOC run did not contain them.
In the fusion tables, SAHI greedy merging at the 0.01 cache floor merges long chains of low-score boxes and is not representative of SAHI (for FCOS it leaves almost no usable detections); the post-hoc rows apply SAHI's default confidence threshold 0.3 before merging, with its greedy-merging and NMS postprocess options.

\section{Post-hoc stability analyses}
\label{sec:supp_stability}
All analyses in this section and the next were added after the sealed results were known and are descriptive (post-hoc).
\begin{table}[p]\centering\scriptsize\setlength{\tabcolsep}{4pt}\renewcommand{\arraystretch}{0.92}
\begin{adjustbox}{max width=\linewidth}\begin{tabular}{lllrrrr}
\toprule
Det. & Contrast & Metric, detections & mean & SD & range & $<0$\\
\midrule
MobileNet & PVC-M $-$ PVC & LaECE$_0$, own thresholds & $-0.71$ & 0.34 & [$-1.31$, $-0.10$] & 20/20\\
MobileNet & PVC-M $-$ PVC & LaECE$_0$, PVC's thresholds & $-0.47$ & 0.32 & [$-1.07$, $+0.09$] & 18/20\\
MobileNet & PVC-M $-$ PVC & LaECE$_0$, PVC-M's thresholds & $-0.56$ & 0.33 & [$-1.22$, $+0.03$] & 19/20\\
MobileNet & (PVC + S2) $-$ PVC & LaECE$_0$, own thresholds & $-0.33$ & 0.28 & [$-0.80$, $+0.19$] & 17/20\\
MobileNet & (PVC + S2) $-$ PVC & LaECE$_0$, PVC-M's thresholds & $-0.23$ & 0.29 & [$-0.65$, $+0.39$] & 17/20\\
MobileNet & PVC-M $-$ (PVC + S2) & LaECE$_0$, own thresholds & $-0.38$ & 0.25 & [$-0.74$, $+0.05$] & 19/20\\
MobileNet & PVC-M $-$ (PVC + S2) & LaECE$_0$, PVC's thresholds & $-0.13$ & 0.20 & [$-0.47$, $+0.36$] & 16/20\\
MobileNet & PVC-M $-$ (PVC + S2) & LaECE$_0$, PVC-M's thresholds & $-0.34$ & 0.23 & [$-0.64$, $+0.14$] & 18/20\\
MobileNet & PVC-M $-$ PVC & LaACE$_0$, own thresholds & $-0.06$ & 0.21 & [$-0.53$, $+0.24$] & 11/20\\
MobileNet & PVC-M $-$ PVC & MSE$_0$, own thresholds & $-0.24$ & 0.12 & [$-0.50$, $-0.04$] & 20/20\\
MobileNet & PVC-M $-$ GBM$^\ddagger$ & LaECE$_0$, own thresholds & $-2.27$ & 0.47 & [$-3.10$, $-1.48$] & 20/20\\
MobileNet & PVC-M $-$ (GBM$^\ddagger$ + S2) & LaECE$_0$, own thresholds & $-1.14$ & 0.41 & [$-1.94$, $-0.48$] & 20/20\\
MobileNet & PVC-M $-$ (GBM$^\ddagger$ + S2) & LaACE$_0$, own thresholds & $+1.36$ & 0.34 & [$+0.92$, $+1.95$] & 0/20\\
MobileNet & PVC-M $-$ (GBM$^\ddagger$ + S2) & MSE$_0$, own thresholds & $+0.56$ & 0.18 & [$+0.23$, $+0.83$] & 0/20\\
MobileNet & (GBM$^\ddagger$ + S2) $-$ GBM$^\ddagger$ & LaECE$_0$, own thresholds & $-1.12$ & 0.25 & [$-1.58$, $-0.66$] & 20/20\\
MobileNet & PVC-M own score $-$ PVC-M & LaECE$_0$, own thresholds & $-0.04$ & 0.16 & [$-0.31$, $+0.31$] & 14/20\\
MobileNet & PVC-M own score $-$ PVC-M & LaACE$_0$, own thresholds & $-0.00$ & 0.07 & [$-0.13$, $+0.18$] & 10/20\\
MobileNet & PVC-M own score $-$ PVC-M & MSE$_0$, own thresholds & $-0.03$ & 0.04 & [$-0.08$, $+0.07$] & 15/20\\
MobileNet & PVC-M own score $-$ PVC-M & AP & $+0.02$ & 0.02 & [$-0.01$, $+0.06$] & 1/20\\
MobileNet & PVC-M own score $-$ PVC-M & LRP, own thresholds & $-0.04$ & 0.08 & [$-0.33$, $+0.04$] & 16/20\\
MobileNet & PVC-M $-$ PVC, both own score & LaECE$_0$, own thresholds & $-0.69$ & 0.25 & [$-1.13$, $-0.21$] & 20/20\\
MobileNet & PVC-M own score $-$ (GBM$^\ddagger$ + S2) & LaECE$_0$, own thresholds & $-1.18$ & 0.46 & [$-2.06$, $-0.42$] & 20/20\\
MobileNet & PVC-M $-$ (QASHI-style rule$^\ddagger$ + S2) & LaECE$_0$, own thresholds & $+0.17$ & 0.37 & [$-0.60$, $+0.97$] & 6/20\\
MobileNet & PVC-M own score $-$ (QASHI-style rule$^\ddagger$ + S2) & LaECE$_0$, own thresholds & $+0.13$ & 0.33 & [$-0.40$, $+0.94$] & 6/20\\
MobileNet & (QASHI-style rule$^\ddagger$ + S2) $-$ rule$^\ddagger$ & LaECE$_0$, own thresholds & $-7.98$ & 0.39 & [$-8.60$, $-7.02$] & 20/20\\
MobileNet & PVC-M $-$ isotonic, class-wise & LaECE$_0$, own thresholds & $-6.57$ & 0.67 & [$-7.81$, $-5.05$] & 20/20\\
MobileNet & PVC-M own score $-$ isotonic, class-wise & LaECE$_0$, own thresholds & $-6.60$ & 0.65 & [$-8.12$, $-5.33$] & 20/20\\
MobileNet & PVC-M own score $-$ size-conditional isotonic & LaECE$_0$, own thresholds & $-3.62$ & 0.33 & [$-4.23$, $-2.90$] & 20/20\\
\midrule
FCOS & PVC-M $-$ PVC & LaECE$_0$, own thresholds & $-1.31$ & 0.53 & [$-2.50$, $-0.40$] & 20/20\\
FCOS & PVC-M $-$ PVC & LaECE$_0$, PVC's thresholds & $-1.22$ & 0.54 & [$-2.41$, $-0.31$] & 20/20\\
FCOS & PVC-M $-$ PVC & LaECE$_0$, PVC-M's thresholds & $-1.23$ & 0.52 & [$-2.36$, $-0.34$] & 20/20\\
FCOS & (PVC + S2) $-$ PVC & LaECE$_0$, own thresholds & $-1.37$ & 0.53 & [$-2.54$, $-0.67$] & 20/20\\
FCOS & (PVC + S2) $-$ PVC & LaECE$_0$, PVC-M's thresholds & $-1.13$ & 0.51 & [$-2.23$, $-0.41$] & 20/20\\
FCOS & PVC-M $-$ (PVC + S2) & LaECE$_0$, own thresholds & $+0.06$ & 0.23 & [$-0.35$, $+0.56$] & 8/20\\
FCOS & PVC-M $-$ (PVC + S2) & LaECE$_0$, PVC's thresholds & $+0.15$ & 0.18 & [$-0.17$, $+0.64$] & 3/20\\
FCOS & PVC-M $-$ (PVC + S2) & LaECE$_0$, PVC-M's thresholds & $-0.10$ & 0.18 & [$-0.51$, $+0.35$] & 16/20\\
FCOS & PVC-M $-$ PVC & LaACE$_0$, own thresholds & $-1.94$ & 0.33 & [$-2.37$, $-1.32$] & 20/20\\
FCOS & PVC-M $-$ PVC & MSE$_0$, own thresholds & $-0.57$ & 0.18 & [$-0.85$, $-0.19$] & 20/20\\
FCOS & PVC-M $-$ GBM$^\ddagger$ & LaECE$_0$, own thresholds & $-4.52$ & 0.76 & [$-5.72$, $-3.03$] & 20/20\\
FCOS & PVC-M $-$ (GBM$^\ddagger$ + S2) & LaECE$_0$, own thresholds & $-3.40$ & 0.73 & [$-4.61$, $-2.20$] & 20/20\\
FCOS & PVC-M $-$ (GBM$^\ddagger$ + S2) & LaACE$_0$, own thresholds & $+3.92$ & 0.76 & [$+2.64$, $+5.56$] & 0/20\\
FCOS & PVC-M $-$ (GBM$^\ddagger$ + S2) & MSE$_0$, own thresholds & $+1.76$ & 0.45 & [$+1.07$, $+2.70$] & 0/20\\
FCOS & (GBM$^\ddagger$ + S2) $-$ GBM$^\ddagger$ & LaECE$_0$, own thresholds & $-1.12$ & 0.31 & [$-1.92$, $-0.70$] & 20/20\\
FCOS & PVC-M own score $-$ PVC-M & LaECE$_0$, own thresholds & $+0.96$ & 0.73 & [$-0.02$, $+2.36$] & 1/20\\
FCOS & PVC-M own score $-$ PVC-M & LaACE$_0$, own thresholds & $-0.81$ & 0.41 & [$-1.41$, $+0.19$] & 19/20\\
FCOS & PVC-M own score $-$ PVC-M & MSE$_0$, own thresholds & $-0.41$ & 0.18 & [$-0.70$, $-0.04$] & 20/20\\
FCOS & PVC-M own score $-$ PVC-M & AP & $+1.37$ & 0.11 & [$+1.14$, $+1.54$] & 0/20\\
FCOS & PVC-M own score $-$ PVC-M & LRP, own thresholds & $-1.76$ & 0.33 & [$-2.39$, $-1.11$] & 20/20\\
FCOS & PVC-M $-$ PVC, both own score & LaECE$_0$, own thresholds & $-1.69$ & 0.53 & [$-2.55$, $-0.47$] & 20/20\\
FCOS & PVC-M own score $-$ (GBM$^\ddagger$ + S2) & LaECE$_0$, own thresholds & $-2.44$ & 0.79 & [$-3.83$, $-1.39$] & 20/20\\
FCOS & PVC-M $-$ (QASHI-style rule$^\ddagger$ + S2) & LaECE$_0$, own thresholds & $-1.18$ & 0.79 & [$-2.73$, $+0.04$] & 19/20\\
FCOS & PVC-M own score $-$ (QASHI-style rule$^\ddagger$ + S2) & LaECE$_0$, own thresholds & $-0.22$ & 0.57 & [$-1.24$, $+0.60$] & 12/20\\
FCOS & (QASHI-style rule$^\ddagger$ + S2) $-$ rule$^\ddagger$ & LaECE$_0$, own thresholds & $-1.52$ & 0.32 & [$-2.16$, $-0.85$] & 20/20\\
FCOS & PVC-M $-$ isotonic, class-wise & LaECE$_0$, own thresholds & $-3.91$ & 0.74 & [$-5.58$, $-2.57$] & 20/20\\
FCOS & PVC-M own score $-$ isotonic, class-wise & LaECE$_0$, own thresholds & $-2.95$ & 0.70 & [$-3.87$, $-1.15$] & 20/20\\
FCOS & PVC-M own score $-$ size-conditional isotonic & LaECE$_0$, own thresholds & $-1.26$ & 0.55 & [$-2.31$, $-0.10$] & 20/20\\
\bottomrule
\end{tabular}\end{adjustbox}

\caption{Calibrator-refit variability: calibrators and thresholds refit on 20 bootstrap resamples of the COCO calibration images (all arms on the same resamples), evaluated on sealed held-out configurations (differences $\times100$; last column: refits with a negative difference). ``Own thresholds'': each arm on the detections above its own thresholds; otherwise both arms on the detections above the named arm's thresholds. $^\ddagger$: corrected features; S2: second stage.}
\label{tab:refit}
\end{table}
\begin{table}[!htbp]\centering\small\setlength{\tabcolsep}{4pt}
\begin{adjustbox}{max width=\linewidth}\begin{tabular}{llrrrrrr}
\toprule
Det. & Detections kept by & $n$ & PVC & PVC + S2 & PVC-M & PVC-M $-$ PVC & refits\\
\midrule
MobileNet & PVC's thresholds & 17518 & 11.9 & 11.6 & 11.5 & $-0.4$\,(0.1) & $-0.47$ (0.32), 18/20\\
MobileNet & PVC-M's thresholds & 18282 & 11.6 & 11.5 & 11.0 & $-0.6$\,(0.1) & $-0.56$ (0.33), 19/20\\
MobileNet & each arm's own thresholds & -- & 11.9 & 11.6 & 11.0 & $-0.8$\,(0.2) & $-0.71$ (0.34), 20/20\\
\midrule
FCOS & PVC's thresholds & 9800 & 14.2 & 12.8 & 12.9 & $-1.3$\,(0.3) & $-1.22$ (0.54), 20/20\\
FCOS & PVC-M's thresholds & 9772 & 14.1 & 12.8 & 12.7 & $-1.3$\,(0.3) & $-1.23$ (0.52), 20/20\\
FCOS & each arm's own thresholds & -- & 14.2 & 12.8 & 12.7 & $-1.5$\,(0.3) & $-1.31$ (0.53), 20/20\\
\bottomrule
\end{tabular}\end{adjustbox}

\caption{Operating sets: held-out LaECE$_0$ ($\times100$) of PVC, PVC + S2 and PVC-M scores on the detections retained by one arm's thresholds ($n$: mean retained detections per held-out configuration), with the paired image-bootstrap SE of the difference (calibrators fixed) and its mean (SD) and sign count over the 20 refits.}
\label{tab:opset}
\end{table}
\begin{table}[!htbp]\centering\small\setlength{\tabcolsep}{4pt}
\begin{adjustbox}{max width=\linewidth}\begin{tabular}{lrrrrrr}
\toprule
 & \multicolumn{3}{c}{MobileNet} & \multicolumn{3}{c}{FCOS}\\
\cmidrule(lr){2-4}\cmidrule(lr){5-7}
Arm & tiled & no full & all & tiled & no full & all\\
\midrule
NMS, raw score & $+3.8$\,(0.2) & $+2.7$\,(0.3) & $+15.6$\,(0.2) & $+4.2$\,(0.3) & $+6.2$\,(0.5) & $+12.4$\,(0.3)\\
Isotonic, class-wise & $+2.8$\,(0.2) & $+1.4$\,(0.3) & $-0.6$\,(0.3) & $+2.7$\,(0.3) & $+3.3$\,(0.6) & $-1.8$\,(0.4)\\
Configuration counts LR & $-2.0$\,(0.3) & $+1.6$\,(0.6) & $+1.6$\,(0.2) & $+0.4$\,(0.3) & $-1.2$\,(0.6) & $+2.1$\,(0.3)\\
Coverage-gated LR$^\ddagger$ & $-0.4$\,(0.2) & $+3.1$\,(0.5) & $+0.2$\,(0.2) & $-0.5$\,(0.2) & $-0.4$\,(0.7) & $-0.2$\,(0.2)\\
GBM, frozen & $+0.1$\,(0.2) & $-6.1$\,(0.5) & $+1.1$\,(0.2) & $-0.0$\,(0.2) & $-2.6$\,(0.8) & $+0.9$\,(0.2)\\
GBM$^\ddagger$ & $-1.0$\,(0.2) & $-6.1$\,(0.5) & $+0.2$\,(0.2) & $-0.4$\,(0.2) & $+0.4$\,(0.9) & $+1.3$\,(0.3)\\
GBM$^\ddagger$ + S2 & $-1.1$\,(0.2) & $-5.9$\,(0.5) & $+0.2$\,(0.2) & $-0.5$\,(0.2) & $+0.4$\,(0.9) & $+1.0$\,(0.3)\\
QASHI-style rule + Platt$^\ddagger$ + S2 & $+2.1$\,(0.3) & $+2.3$\,(0.6) & $-2.5$\,(0.3) & $+0.6$\,(0.2) & $+1.7$\,(0.7) & $-6.1$\,(0.3)\\
PVC & $+0.9$\,(0.2) & $+7.5$\,(0.6) & $+1.3$\,(0.2) & $+0.5$\,(0.3) & $+5.9$\,(0.8) & $+1.5$\,(0.3)\\
PVC + S2 & $+0.3$\,(0.2) & $+9.0$\,(0.6) & $+0.6$\,(0.2) & $+0.3$\,(0.3) & $+6.4$\,(0.9) & $+1.3$\,(0.3)\\
PVC-M & $+0.0$\,(0.2) & $+6.4$\,(0.6) & $+0.3$\,(0.2) & $+0.6$\,(0.3) & $+5.5$\,(0.9) & $+1.4$\,(0.3)\\
\bottomrule
\end{tabular}\end{adjustbox}

\caption{Change in LaECE$_0$ from seen to held-out configurations on COCO ($\times100$, bootstrap SE in parentheses where draws exist). ``tiled'': mean of the four held-out configurations that keep the full image minus mean of the two seen tiled configurations; ``no full'': \texttt{g3o20\_nf} minus \texttt{g3o20}; ``all'': all five held-out minus all three seen configurations, which mixes the two effects and the full-image configuration.}
\label{tab:gap}
\end{table}
\Cref{tab:refit} separates the two components of PVC-M under refitting and gives the refit spread of the post-hoc contrasts.
Dropping any one held-out configuration from the mean leaves the frozen PVC-M minus PVC difference between \nm{r1.pc.mob.loo.min} and \nm{r1.pc.mob.loo.max} (MobileNet) and between \nm{r1.pc.fcos.loo.min} and \nm{r1.pc.fcos.loo.max} (FCOS) on COCO.
\Cref{tab:opset} shows that the size of the margin depends on which arm's thresholds define the evaluated detections: for MobileNet it is \nm{r3.os.mob.pv.d} on PVC's detections and \nm{r3.os.mob.own.d} when each arm keeps its own, for FCOS \nm{r3.os.fcos.pv.d} and \nm{r3.os.fcos.own.d}; its sign does not change.
On PVC's detections the miss term contributes \nm{r3.os.mob.pv.miss.d} (SE \nm{r3.os.mob.pv.miss.se}) for MobileNet and \nm{r3.os.fcos.pv.miss.d} (SE \nm{r3.os.fcos.pv.miss.se}) for FCOS.
\Cref{tab:gap} reports two like-with-like comparisons in place of a single held-out-minus-seen gap, whose seen mean would include the full-image configuration.
Over all \nm{r3.gap.mob.nbase} baseline calibrators (every rescoring arm except raw scores and the variants of our own model), the largest absolute ``tiled'' change is \nm{r3.gap.mob.base.tiled.maxabs} / \nm{r3.gap.fcos.base.tiled.maxabs} on COCO and \nm{r3.gap.vmob.base.tiled.maxabs} / \nm{r3.gap.vfcos.base.tiled.maxabs} on VOC (MobileNet: the frozen QASHI-style rule; \nm{r3.gap.vmob.base.tiled.second} without it); two discarded development variants of our own model reach \nm{r3.gap.coco.allarms.tiled.maxabs} on COCO.
Without the full image PVC, PVC + S2 and PVC-M lose \nm{r3.gap.vmob.pvfam.nf.min} to \nm{r3.gap.vmob.pvfam.nf.max} (MobileNet) and \nm{r3.gap.vfcos.pvfam.nf.min} to \nm{r3.gap.vfcos.pvfam.nf.max} (FCOS) on VOC.
The operating-set analysis was run on COCO only.
VOC LRP (descriptive, not in the confirmatory family): PVC-M \nm{vmob.prop.LRP.held} / \nm{vfcos.prop.LRP.held} against PVC \nm{vmob.pv.LRP.held} / \nm{vfcos.pv.LRP.held}.

\section{Post-hoc: other scores, the second stage and the association rule}
\label{sec:supp_r3}
\begin{table}[!htbp]\centering\scriptsize\setlength{\tabcolsep}{3pt}
\begin{adjustbox}{max width=\linewidth}\begin{tabular}{lrrrrrrrrrrrr}
\toprule
 & \multicolumn{6}{c}{MobileNet} & \multicolumn{6}{c}{FCOS}\\
\cmidrule(lr){2-7}\cmidrule(lr){8-13}
Arm & LaECE$_0$ & LaACE$_0$ & MSE$_0$ & D-ECE & LRP & AP & LaECE$_0$ & LaACE$_0$ & MSE$_0$ & D-ECE & LRP & AP\\
\midrule
NMS, raw score & 60.2 & 60.8 & 48.3 & 55.3 & 84.1 & 13.8 & 39.4 & 45.5 & 28.1 & 31.9 & 77.6 & 23.7\\
Isotonic, class-wise & 16.4 & 30.1 & 12.3 & 7.3 & 84.1 & 13.8 & 15.9 & 31.5 & 13.6 & 5.2 & 77.6 & 23.7\\
Size-conditional isotonic & 14.6 & 29.7 & 11.2 & 7.5 & 84.2 & 13.9 & 15.4 & 31.0 & 12.4 & 5.6 & 78.1 & 23.4\\
QASHI-style rule + Platt$^\ddagger$ & 18.7 & 26.9 & 13.8 & 16.2 & 79.2 & 17.3 & 15.6 & \textbf{27.4} & 12.2 & 11.0 & 72.8 & 29.5\\
Position/size/edge LR$^\ddagger$ & 15.3 & 26.4 & 11.5 & 13.1 & 81.6 & 18.5 & 17.1 & 28.7 & 12.7 & 12.5 & 72.3 & 30.0\\
Source-conditional LR$^\ddagger$ & 14.3 & 26.0 & 11.1 & 12.3 & 81.1 & 18.8 & 17.2 & 28.7 & 12.8 & 13.0 & 72.3 & 30.3\\
Configuration counts LR & 16.8 & 28.1 & 12.6 & 11.6 & 82.9 & 15.1 & 19.9 & 31.3 & 15.0 & 15.1 & 78.5 & 23.1\\
Coverage-gated LR$^\ddagger$ & 13.6 & \textbf{24.8} & 10.4 & 11.8 & 77.2 & 20.4 & 17.3 & 27.8 & 12.1 & 17.7 & 67.9 & 32.5\\
GBM$^\ddagger$ & 13.2 & 26.5 & 10.1 & 20.8 & \textbf{75.5} & \textbf{21.2} & 17.4 & 29.5 & 12.1 & 22.6 & \textbf{66.5} & \textbf{32.8}\\
PVC & 11.9 & 27.4 & 10.8 & 10.9 & 79.0 & 19.2 & 14.2 & 34.4 & 14.4 & 13.1 & 74.1 & 26.9\\
\midrule
Isotonic, class-wise + S2 & 16.4 & 30.1 & 12.3 & 7.3 & 84.1 & 13.8 & 15.9 & 31.5 & 13.6 & \textbf{5.2} & 77.6 & 23.6\\
Size-conditional isotonic + S2 & 14.6 & 29.7 & 11.2 & 7.5 & 84.2 & 13.9 & 15.4 & 31.0 & 12.4 & 5.6 & 78.1 & 23.4\\
QASHI-style rule + Platt$^\ddagger$ + S2 & \textbf{10.9} & 27.3 & 11.0 & \textbf{7.0} & 79.2 & 17.3 & 14.3 & 29.2 & 11.7 & 8.7 & 72.8 & 29.5\\
Position/size/edge LR$^\ddagger$ + S2 & 14.0 & 27.8 & 10.8 & 8.6 & 81.6 & 18.5 & 15.8 & 29.9 & 12.4 & 10.9 & 72.3 & 30.0\\
Source-conditional LR$^\ddagger$ + S2 & 13.4 & 27.7 & 10.6 & 7.6 & 81.1 & 18.8 & 15.5 & 29.8 & 12.3 & 11.5 & 72.3 & 30.3\\
Configuration counts LR + S2 & 15.2 & 28.4 & 11.8 & 7.3 & 82.9 & 15.1 & 17.7 & 31.8 & 14.1 & 11.0 & 78.5 & 23.1\\
Coverage-gated LR$^\ddagger$ + S2 & 12.6 & 26.1 & 10.0 & 9.4 & 77.2 & 20.4 & 16.0 & 28.7 & \textbf{11.6} & 16.5 & 67.9 & 32.5\\
GBM$^\ddagger$ + S2 & 12.5 & 26.1 & \textbf{9.9} & 20.2 & \textbf{75.5} & 21.2 & 16.2 & 28.8 & 11.9 & 21.5 & \textbf{66.5} & 32.8\\
PVC + S2 & 11.6 & 27.3 & 10.7 & 13.9 & 79.0 & 19.2 & 12.8 & 32.7 & 14.0 & 15.9 & 74.1 & 26.9\\
\midrule
PVC-M & 11.0 & 27.2 & 10.6 & 13.1 & 78.5 & 19.6 & \textbf{12.7} & 32.7 & 13.9 & 16.4 & 73.5 & 27.6\\
\midrule
PVC, own score & 11.9 & 27.4 & 10.8 & 10.9 & 79.0 & 19.3 & 15.6 & 32.3 & 14.1 & 8.4 & 72.4 & 28.5\\
PVC + S2, own score & 11.7 & 27.4 & 10.7 & 13.8 & 79.0 & 19.3 & 15.2 & 31.7 & 13.6 & 14.2 & 72.4 & 28.5\\
PVC-M, own score & 11.0 & 27.2 & 10.6 & 13.1 & 78.4 & 19.6 & 15.2 & 31.7 & 13.5 & 14.4 & 71.9 & 29.0\\
\bottomrule
\end{tabular}\end{adjustbox}

\caption{COCO sealed images, means over the five held-out configurations ($\times100$): baselines, the same baselines followed by the second stage (S2), PVC-M, and the variants in which a candidate keeps its own score in its source view. MSE$_0$ is the class-averaged squared error on the detections on which LaACE$_0$ is computed. $^\ddagger$: corrected features. Best calibrated arm per column in bold (raw scores excluded from the calibration columns).}
\label{tab:r3_coco}
\end{table}
\begin{table}[!htbp]\centering\scriptsize\setlength{\tabcolsep}{3pt}
\begin{adjustbox}{max width=\linewidth}\begin{tabular}{lrrrrrrrrrrrr}
\toprule
 & \multicolumn{6}{c}{MobileNet} & \multicolumn{6}{c}{FCOS}\\
\cmidrule(lr){2-7}\cmidrule(lr){8-13}
Arm & LaECE$_0$ & LaACE$_0$ & MSE$_0$ & D-ECE & LRP & AP & LaECE$_0$ & LaACE$_0$ & MSE$_0$ & D-ECE & LRP & AP\\
\midrule
NMS, raw score & 66.7 & 68.4 & 57.2 & 65.0 & 80.2 & 22.7 & 42.8 & 50.4 & 32.3 & 41.8 & 75.8 & 30.1\\
Isotonic, class-wise & 21.3 & 33.3 & 14.3 & 13.6 & 80.2 & 22.7 & 19.3 & 33.7 & 14.7 & 9.5 & 75.8 & 30.1\\
Size-conditional isotonic & 16.4 & 31.6 & 11.9 & 11.3 & 80.2 & 22.5 & 16.0 & 31.6 & 12.3 & 8.7 & 76.5 & 28.9\\
QASHI-style rule + Platt$^\ddagger$ & 20.3 & 28.9 & 15.1 & 13.5 & 70.4 & 28.7 & 15.2 & 28.4 & 12.2 & \textbf{5.1} & 69.0 & 38.2\\
Position/size/edge LR$^\ddagger$ & 11.6 & 24.8 & 9.7 & \textbf{6.3} & 71.3 & 34.3 & 13.6 & \textbf{26.8} & \textbf{10.7} & 6.1 & 64.4 & 42.2\\
Source-conditional LR$^\ddagger$ & 11.6 & 24.9 & 9.7 & 6.8 & 70.3 & 34.7 & 14.1 & 27.0 & 11.0 & 8.3 & 63.4 & 42.2\\
Configuration counts LR & 15.3 & 29.1 & 12.5 & 8.0 & 76.6 & 23.9 & 19.7 & 31.9 & 14.7 & 9.7 & 76.5 & 27.5\\
Coverage-gated LR$^\ddagger$ & 11.8 & \textbf{24.4} & \textbf{9.5} & 8.5 & 65.6 & 36.7 & 15.3 & 27.8 & 11.6 & 13.9 & 57.2 & \textbf{44.6}\\
GBM$^\ddagger$ & 13.5 & 28.1 & 10.6 & 18.7 & \textbf{61.2} & 36.2 & 15.2 & 30.2 & 12.0 & 15.3 & \textbf{56.1} & 43.4\\
PVC & 12.8 & 29.2 & 11.9 & 7.2 & 67.5 & 34.2 & 15.2 & 36.5 & 15.4 & 6.8 & 70.0 & 33.6\\
\midrule
Isotonic, class-wise + S2 & 21.3 & 33.3 & 14.3 & 13.6 & 80.2 & 22.7 & 19.3 & 33.7 & 14.7 & 9.5 & 75.8 & 30.0\\
Size-conditional isotonic + S2 & 16.4 & 31.6 & 11.9 & 11.3 & 80.2 & 22.5 & 16.0 & 31.6 & 12.3 & 8.7 & 76.5 & 28.9\\
QASHI-style rule + Platt$^\ddagger$ + S2 & 11.9 & 29.4 & 12.1 & 7.4 & 70.4 & 28.7 & 14.1 & 30.6 & 12.3 & 7.0 & 69.0 & 38.2\\
Position/size/edge LR$^\ddagger$ + S2 & 13.7 & 28.4 & 10.4 & 8.5 & 71.3 & 34.3 & 13.9 & 29.2 & 11.2 & 8.0 & 64.4 & 42.2\\
Source-conditional LR$^\ddagger$ + S2 & 13.3 & 28.3 & 10.4 & 7.3 & 70.3 & 34.7 & 13.5 & 29.1 & 11.3 & 8.3 & 63.4 & 42.2\\
Configuration counts LR + S2 & 13.9 & 30.0 & 12.2 & 6.5 & 76.6 & 23.9 & 17.7 & 32.7 & 14.2 & 6.6 & 76.5 & 27.5\\
Coverage-gated LR$^\ddagger$ + S2 & 13.2 & 27.4 & 10.3 & 12.1 & 65.6 & \textbf{36.7} & 15.0 & 29.8 & 11.9 & 14.6 & 57.2 & 44.6\\
GBM$^\ddagger$ + S2 & 12.8 & 27.7 & 10.5 & 18.1 & \textbf{61.2} & 36.2 & 14.3 & 29.5 & 11.9 & 14.2 & \textbf{56.1} & 43.4\\
PVC + S2 & 11.7 & 28.7 & 11.3 & 8.8 & 67.5 & 34.2 & \textbf{13.0} & 34.0 & 14.1 & 7.5 & 70.0 & 33.6\\
\midrule
PVC-M & \textbf{10.8} & 28.3 & 10.9 & 7.4 & 66.5 & 34.7 & 13.2 & 34.3 & 14.2 & 7.8 & 69.5 & 34.1\\
\midrule
PVC, own score & 12.8 & 29.1 & 11.9 & 7.2 & 67.5 & 34.4 & 18.1 & 35.6 & 16.4 & 7.0 & 66.6 & 36.9\\
PVC + S2, own score & 11.9 & 28.7 & 11.2 & 8.8 & 67.5 & 34.4 & 15.5 & 33.5 & 14.3 & 7.0 & 66.6 & 36.9\\
PVC-M, own score & 10.9 & 28.2 & 10.9 & 7.5 & 66.5 & 34.9 & 15.5 & 33.7 & 14.3 & 7.0 & 66.1 & 37.2\\
\bottomrule
\end{tabular}\end{adjustbox}

\caption{PASCAL VOC2007 sealed images with calibrators, second stages and thresholds fit on COCO; same rows and columns as Tab.~\ref{tab:r3_coco}.}
\label{tab:r3_voc}
\end{table}
\begin{table}[!htbp]\centering\scriptsize\setlength{\tabcolsep}{3pt}
\begin{adjustbox}{max width=\linewidth}\begin{tabular}{llrrrrrr}
\toprule
 & & \multicolumn{3}{c}{MobileNet} & \multicolumn{3}{c}{FCOS}\\
\cmidrule(lr){3-5}\cmidrule(lr){6-8}
Data & PVC-M minus & LaECE$_0$ & LaACE$_0$ & MSE$_0$ & LaECE$_0$ & LaACE$_0$ & MSE$_0$\\
\midrule
COCO & PVC & $-0.8$\,(0.2) & $-0.2$\,(0.1) & $-0.2$\,(0.1) & $-1.5$\,(0.3) & $-1.7$\,(0.1) & $-0.5$\,(0.1)\\
COCO & PVC + S2 & $-0.5$\,(0.1) & $-0.1$\,(0.1) & $-0.1$\,(0.0) & $-0.1$\,(0.1) & $-0.1$\,(0.1) & $-0.1$\,(0.1)\\
COCO & Isotonic, class-wise & $-5.4$\,(0.3) & $-2.9$\,(0.2) & $-1.7$\,(0.2) & $-3.2$\,(0.5) & $+1.2$\,(0.3) & $+0.4$\,(0.3)\\
COCO & Size-conditional isotonic & $-3.5$\,(0.3) & $-2.5$\,(0.2) & $-0.7$\,(0.1) & $-2.7$\,(0.4) & $+1.7$\,(0.2) & $+1.5$\,(0.2)\\
COCO & Position/size/edge LR$^\ddagger$ & $-4.2$\,(0.3) & $+0.9$\,(0.3) & $-0.9$\,(0.2) & $-4.4$\,(0.4) & $+4.0$\,(0.3) & $+1.2$\,(0.3)\\
COCO & Coverage-gated LR$^\ddagger$ & $-2.6$\,(0.3) & $+2.4$\,(0.2) & $+0.2$\,(0.1) & $-4.6$\,(0.4) & $+4.9$\,(0.3) & $+1.9$\,(0.3)\\
COCO & GBM$^\ddagger$ & $-2.2$\,(0.3) & $+0.7$\,(0.2) & $+0.5$\,(0.1) & $-4.7$\,(0.4) & $+3.2$\,(0.3) & $+1.8$\,(0.2)\\
COCO & QASHI-style rule + Platt$^\ddagger$ + S2 & $+0.2$\,(0.3) & $-0.0$\,(0.2) & $-0.4$\,(0.1) & $-1.5$\,(0.3) & $+3.5$\,(0.2) & $+2.2$\,(0.2)\\
COCO & Coverage-gated LR$^\ddagger$ + S2 & $-1.6$\,(0.2) & $+1.1$\,(0.1) & $+0.6$\,(0.1) & $-3.3$\,(0.4) & $+4.0$\,(0.3) & $+2.4$\,(0.2)\\
COCO & GBM$^\ddagger$ + S2 & $-1.5$\,(0.3) & $+1.1$\,(0.2) & $+0.6$\,(0.1) & $-3.5$\,(0.4) & $+3.9$\,(0.3) & $+2.0$\,(0.2)\\
\midrule
VOC & PVC & $-2.0$\,(0.2) & $-0.9$\,(0.1) & $-1.0$\,(0.1) & $-1.9$\,(0.4) & $-2.2$\,(0.1) & $-1.1$\,(0.1)\\
VOC & PVC + S2 & $-0.9$\,(0.2) & $-0.4$\,(0.1) & $-0.3$\,(0.1) & $+0.3$\,(0.1) & $+0.3$\,(0.1) & $+0.1$\,(0.0)\\
VOC & Isotonic, class-wise & $-10.5$\,(0.4) & $-5.0$\,(0.3) & $-3.3$\,(0.2) & $-6.1$\,(0.6) & $+0.5$\,(0.4) & $-0.5$\,(0.3)\\
VOC & Size-conditional isotonic & $-5.6$\,(0.3) & $-3.3$\,(0.2) & $-0.9$\,(0.2) & $-2.7$\,(0.5) & $+2.6$\,(0.3) & $+1.9$\,(0.2)\\
VOC & Position/size/edge LR$^\ddagger$ & $-0.8$\,(0.4) & $+3.5$\,(0.3) & $+1.2$\,(0.2) & $-0.4$\,(0.6) & $+7.5$\,(0.4) & $+3.5$\,(0.3)\\
VOC & Coverage-gated LR$^\ddagger$ & $-1.0$\,(0.4) & $+3.9$\,(0.2) & $+1.4$\,(0.1) & $-2.1$\,(0.6) & $+6.5$\,(0.4) & $+2.7$\,(0.3)\\
VOC & GBM$^\ddagger$ & $-2.7$\,(0.4) & $+0.2$\,(0.2) & $+0.4$\,(0.2) & $-2.0$\,(0.7) & $+4.1$\,(0.4) & $+2.2$\,(0.3)\\
VOC & QASHI-style rule + Platt$^\ddagger$ + S2 & $-1.1$\,(0.3) & $-1.1$\,(0.2) & $-1.2$\,(0.2) & $-0.9$\,(0.6) & $+3.6$\,(0.4) & $+1.9$\,(0.3)\\
VOC & Coverage-gated LR$^\ddagger$ + S2 & $-2.4$\,(0.3) & $+0.9$\,(0.2) & $+0.7$\,(0.1) & $-1.8$\,(0.5) & $+4.5$\,(0.4) & $+2.3$\,(0.3)\\
VOC & GBM$^\ddagger$ + S2 & $-2.0$\,(0.4) & $+0.6$\,(0.2) & $+0.4$\,(0.2) & $-1.1$\,(0.6) & $+4.8$\,(0.4) & $+2.3$\,(0.3)\\
\bottomrule
\end{tabular}\end{adjustbox}

\caption{PVC-M minus comparator, means over the five held-out configurations ($\times100$; negative favours PVC-M), with the paired image-bootstrap SE (calibrators fixed) where draws were computed.}
\label{tab:r3_contrasts}
\end{table}
\begin{table}[!htbp]\centering\scriptsize\setlength{\tabcolsep}{3pt}
\begin{adjustbox}{max width=\linewidth}\begin{tabular}{lrrrrrrrrrr}
\toprule
 & \multicolumn{5}{c}{MobileNet} & \multicolumn{5}{c}{FCOS}\\
\cmidrule(lr){2-6}\cmidrule(lr){7-11}
Arm & MSE & REL & RES & UNC & TP\,\% & MSE & REL & RES & UNC & TP\,\%\\
\midrule
Isotonic, class-wise & 12.4 & 4.0 & 2.2 & 10.5 & 47.6 & 13.7 & 4.1 & 3.3 & 12.8 & 55.2\\
Size-conditional isotonic & 11.3 & 3.4 & 2.4 & 10.4 & 47.8 & 12.5 & 4.0 & 4.2 & 12.7 & 54.1\\
Coverage-gated LR$^\ddagger$ + S2 & 10.1 & 2.9 & 4.8 & 12.0 & 62.0 & 11.6 & 4.4 & 5.4 & 12.7 & 73.1\\
GBM$^\ddagger$ & 10.1 & 3.0 & 4.3 & 11.4 & 68.2 & 12.2 & 5.1 & 5.6 & 12.7 & 75.8\\
GBM$^\ddagger$ + S2 & 10.0 & 2.8 & 4.2 & 11.4 & 68.2 & 12.0 & 4.7 & 5.4 & 12.7 & 75.8\\
QASHI-style rule + Platt$^\ddagger$ + S2 & 11.0 & 2.2 & 3.2 & 12.0 & 59.8 & 11.8 & 3.5 & 5.7 & 14.0 & 62.4\\
PVC & 10.9 & 2.5 & 3.9 & 12.3 & 64.7 & 14.5 & 3.6 & 3.8 & 14.7 & 65.9\\
PVC + S2 & 10.7 & 2.4 & 3.9 & 12.3 & 64.7 & 14.1 & 2.9 & 3.5 & 14.7 & 65.9\\
PVC-M & 10.6 & 2.2 & 3.9 & 12.3 & 64.3 & 14.0 & 2.8 & 3.4 & 14.6 & 66.7\\
PVC-M, own score & 10.6 & 2.2 & 3.9 & 12.2 & 64.4 & 13.6 & 4.0 & 5.0 & 14.5 & 68.4\\
\bottomrule
\end{tabular}\end{adjustbox}

\caption{Binned decomposition of the squared error on COCO held-out configurations ($\times100$, class means, 25 bins, detections above each arm's thresholds that are not ignored): MSE $\approx$ REL $-$ RES $+$ UNC up to the within-bin variance of the scores~\cite{murphy1973partition}. REL: reliability (calibration) term; RES: resolution; UNC: variance of the target on the retained detections; TP: share of true positives among them.}
\label{tab:r3_relres}
\end{table}
\begin{table}[!htbp]\centering\scriptsize\setlength{\tabcolsep}{3pt}
\begin{adjustbox}{max width=\linewidth}\begin{tabular}{lrrrrrrrr}
\toprule
Detector & \texttt{full} & \texttt{g2o20} & \texttt{g3o20} & \texttt{g2o40} & \texttt{g3o40} & \texttt{g4o25} & \texttt{g3o20\_nf} & \texttt{ms23}\\
\midrule
MobileNet & 0.1\% / 0.10 & 0.1\% / 0.17 & 0.1\% / 0.16 & 0.1\% / 0.13 & 0.1\% / 0.18 & 0.1\% / 0.17 & 0.1\% / 0.15 & 0.1\% / 0.19\\
FCOS & 16.7\% / 0.13 & 11.4\% / 0.16 & 7.7\% / 0.15 & 12.8\% / 0.16 & 8.9\% / 0.16 & 5.8\% / 0.14 & 7.7\% / 0.14 & 7.1\% / 0.15\\
\bottomrule
\end{tabular}\end{adjustbox}

\caption{Share of candidates whose associated score in their own source view is higher than their own score (they inherit a neighbour's score under the frozen rule), and mean size of the increase, on COCO sealed images.}
\label{tab:r3_inherit}
\end{table}
\paragraph{Intervals.}
The percentile interval of the confirmatory table describes the bootstrap draws behind each $p$ value. Binned errors are inflated by resampling, more for the better-calibrated arm, so the distribution of LaECE$_0$ differences is shifted towards zero; the interval is therefore not a confidence interval for $\Delta$ and can exclude it. In several rows all draws lie on one side of $\Delta$, so a bias-corrected interval is undefined. With $B{=}1000$ the smallest attainable Holm-adjusted $p$ is 0.012. For descriptive contrasts we report the point estimate with the bootstrap SE and, where available, the spread over refits, and no interval.

\paragraph{Border boxes.}
The border-type map of \cref{eq:pv} is fit on all observations made near a border, most of which belong to candidates represented by another view; candidates \emph{represented} by a border view, typically fragments of truncated objects, are a worse subpopulation, which may be why the map does not remove their over-confidence (we did not test this). With the source-view type in the logistic stage, held-out LaECE$_0$ is \nm{mob.src.LaECE0.held} / \nm{fcos.src.LaECE0.held}: it helps MobileNet and does not help FCOS overall.

\paragraph{Scores.}
\Cref{tab:r3_coco,tab:r3_voc} report four calibration scores.
LaECE$_0$ and D-ECE are binned gaps between mean confidence and a mean target (IoU of the match at $\tau{=}0$ for LaECE$_0$; precision at IoU 0.5 for D-ECE, 10 bins).
LaACE$_0$ and MSE$_0$ are per-detection errors; the squared error is a proper score for the expected target~\cite{gneiting2007scoring}, and the absolute error is minimised by the conditional median, not the mean.
Arms rank differently under them.
PVC-M has the lowest LaECE$_0$ of the listed arms for FCOS on COCO and for MobileNet on VOC and is \nm{r3.ct.mob.s2best.absd} / \nm{r3.ct.vfcos.s2best.absd} above the lowest (the QASHI-style rule with S2 / PVC + S2) for MobileNet on COCO / FCOS on VOC; it is never the lowest in LaACE$_0$, MSE$_0$ or D-ECE.
Against PVC it is lower on all three per-detection or binned IoU scores in all four settings (\cref{tab:r3_contrasts}).
\Cref{tab:r3_relres} shows why the per-detection scores disagree with LaECE$_0$: PVC-M's reliability term is the smallest for FCOS and tied for smallest for MobileNet (two arms are lower in the third decimal), but arms that use count and coverage features have a larger resolution term and retain a set with more true positives (lower UNC).
For FCOS the frozen PVC-based arms have the lowest resolution of the arms that use view information and the highest UNC; with own scores (last row) resolution rises and reliability worsens, which the paragraph on the association rule takes up.

\paragraph{Second stage.}
S2 lowers held-out LaECE$_0$ of every learned baseline with corrected features on COCO except class-wise and size-conditional isotonic, which S2 leaves unchanged; over the 20 refits it lowers GBM's by \nm{r3.rf.mob.s2gbmfx.absmean1} / \nm{r3.rf.fcos.s2gbmfx.absmean1}.
On VOC, where S2 is applied without refitting, it raises the LaECE$_0$ of the position/size/edge, source-conditional and coverage-gated LR for MobileNet and, slightly, of the position/size/edge LR for FCOS (\cref{tab:r3_voc}).
For MobileNet the largest effect is on the QASHI-style rule, whose Platt-scaled score is poorly calibrated on the seen configurations as well (LaECE$_0$ \nm{mob.qashifx.LaECE0.seen} / \nm{fcos.qashifx.LaECE0.seen}).

\paragraph{Association rule.}
Pool NMS keeps two same-class boxes of one view apart when their IoU is below 0.55, and the frozen association rule assigns a candidate the best same-class score of a view at IoU $\ge0.5$.
A candidate with a stronger neighbour at IoU between 0.5 and 0.55 in its own source view therefore inherits the neighbour's score (\cref{tab:r3_inherit}); for FCOS this affects one candidate in six on the full image.
Such candidates are mostly duplicates, which are false positives under one-to-one matching, so their promotion lowers AP (full image \nm{fcos.raw.AP.full} to \nm{fcos.prop.AP.full} on COCO and \nm{vfcos.raw.AP.full} to \nm{vfcos.prop.AP.full} on VOC) and the share of true positives among retained detections.
The own-score variants (\cref{tab:r3_coco}) restore AP.
Their LaECE$_0$ for FCOS is higher than that of the frozen arms: \nm{fcos.propown.LaECE0.held} against \nm{fcos.prop.LaECE0.held} for PVC-M with the frozen fit, and \nm{r3.rf.fcos.lvl.pvmissnosizeown.mean} (SD \nm{r3.rf.fcos.lvl.pvmissnosizeown.sd}) against \nm{r3.rf.fcos.lvl.pvmissnosize.mean} (SD \nm{r3.rf.fcos.lvl.pvmissnosize.sd}) on average over the refits; the frozen-fit value of the own-score variant lies above its refit range (\nm{r3.rf.fcos.lvl.pvmissnosizeown.min}--\nm{r3.rf.fcos.lvl.pvmissnosizeown.max}), so the single-fit comparison overstates the loss.
For MobileNet the rule affects \nm{r3.inh.mob.full.frac}\% of candidates and changes nothing.

\clearpage
\section{Reliability diagrams and cost}
\label{sec:supp_reliab}
\begin{figure}[!htbp]\centering
\includegraphics[width=\linewidth]{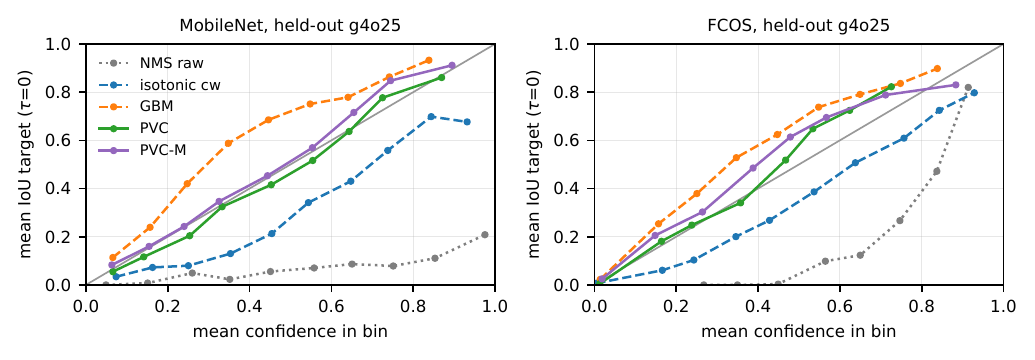}
\caption{Reliability on the held-out \texttt{g4o25} configuration (COCO sealed, detections above each arm's operating thresholds, classes pooled for display, bins with at least 20 detections).}
\label{fig:reliability}
\end{figure}

\begin{figure}[!htbp]\centering
\includegraphics[width=\linewidth]{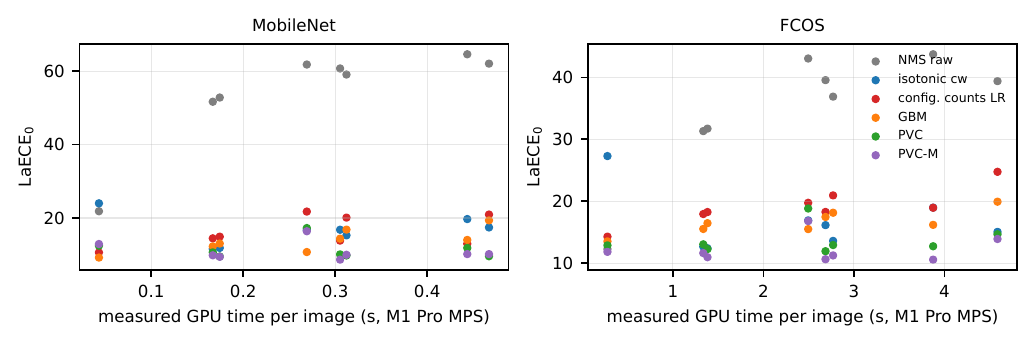}
\caption{Measured GPU time per image of each configuration against its LaECE$_0$ (one point per configuration and arm).}
\label{fig:cost}
\end{figure}

\Cref{fig:reliability} shows reliability curves on the held-out configuration with the most views, and \cref{fig:cost} relates the calibration error of each configuration to its measured inference time.
Fitting any calibrator takes seconds on a CPU, while measured GPU time per image grows with the number of crops, from \nm{mob.gpus.full}\,s for the full image to \nm{mob.gpus.g4o25}\,s for \texttt{g4o25} (MobileNet, M1 Pro) and from \nm{fcos.gpus.full}\,s to \nm{fcos.gpus.g4o25}\,s (FCOS).
All arms share the same crops, so no reported difference is bought with extra inference.

\section{Error decomposition}
\label{sec:supp_decomp}
\Cref{tab:decomp_mob,tab:decomp_fcos} group the detections above each arm's operating thresholds on the five held-out configurations (matched with the official $\tau{=}0$ rule) by box size, source view of the NMS representative, number of observation opportunities and image density (terciles of the number of candidates with raw score $\ge0.3$); class-agnostic localisation-aware ECE ($\times100$, 25 bins).
Detections of classes without ground truth in the evaluated images and unmatched detections on ignore regions are excluded, so the group totals are below the counts of \cref{tab:counts}.
With the post-hoc source-view-type term (\cref{sec:results}), the error of border-sourced boxes is \nm{dec.mob.src.border.ece} / \nm{dec.fcos.src.border.ece}, of interior-tile boxes \nm{dec.mob.src.interior.ece} / \nm{dec.fcos.src.interior.ece} and of full-image boxes \nm{dec.mob.src.fullsrc.ece} / \nm{dec.fcos.src.fullsrc.ece}.
\begin{table}[!htbp]\centering\scriptsize\setlength{\tabcolsep}{2pt}
\begin{adjustbox}{max width=\linewidth}\begin{tabular}{llrrrrrr}
\toprule
Group & level & raw & iso.\ cw & GBM & PVC & PVC-M & $n$ (PVC-M)\\
\midrule
size & S & 51.5 & 5.8 & 3.7 & 2.0 & 4.4 & 11111\\
size & M & 63.6 & 12.7 & 5.4 & 3.6 & 1.7 & 36586\\
size & L & 73.7 & 21.1 & 6.9 & 7.5 & 4.1 & 41026\\
\midrule
source view & full & 52.8 & 6.2 & 20.6 & 7.0 & 6.0 & 29414\\
source view & tile interior & 44.5 & 3.7 & 9.0 & 2.7 & 6.1 & 30532\\
source view & tile border & 76.4 & 23.4 & 5.1 & 14.7 & 10.4 & 28777\\
\midrule
opportunities & 1 & 62.6 & 11.7 & 5.7 & 5.1 & 5.6 & 26685\\
opportunities & 2 & 69.7 & 18.0 & 5.4 & 7.8 & 4.5 & 38056\\
opportunities & $\geq$3 & 67.1 & 16.4 & 7.7 & 7.9 & 4.3 & 23982\\
\midrule
density & low & 68.6 & 18.4 & 5.8 & 6.0 & 2.6 & 13654\\
density & mid & 70.9 & 19.5 & 5.8 & 5.3 & 1.9 & 24334\\
density & high & 65.0 & 13.6 & 5.9 & 4.6 & 2.0 & 50735\\
\bottomrule
\end{tabular}\end{adjustbox}

\caption{Error decomposition, MobileNet, COCO sealed, held-out configurations.}\label{tab:decomp_mob}
\end{table}
\begin{table}[!htbp]\centering\scriptsize\setlength{\tabcolsep}{2pt}
\begin{adjustbox}{max width=\linewidth}\begin{tabular}{llrrrrrr}
\toprule
Group & level & raw & iso.\ cw & GBM & PVC & PVC-M & $n$ (PVC-M)\\
\midrule
size & S & 40.8 & 8.7 & 3.4 & 4.8 & 2.3 & 11752\\
size & M & 43.8 & 11.6 & 9.4 & 2.8 & 3.5 & 18054\\
size & L & 49.0 & 14.8 & 12.0 & 1.9 & 3.1 & 18224\\
\midrule
source view & full & 21.6 & 7.2 & 17.0 & 8.2 & 10.0 & 19118\\
source view & tile interior & 33.4 & 4.7 & 7.9 & 3.9 & 2.1 & 16618\\
source view & tile border & 57.2 & 22.3 & 2.7 & 14.0 & 10.1 & 12294\\
\midrule
opportunities & 1 & 36.8 & 4.6 & 13.3 & 10.6 & 12.4 & 11524\\
opportunities & 2 & 47.0 & 13.3 & 7.2 & 4.0 & 2.8 & 20407\\
opportunities & $\geq$3 & 48.0 & 15.6 & 6.3 & 6.9 & 3.3 & 16099\\
\midrule
density & low & 48.6 & 18.2 & 5.4 & 9.0 & 7.2 & 10059\\
density & mid & 46.0 & 12.3 & 9.5 & 3.0 & 3.9 & 32130\\
density & high & 30.2 & 4.6 & 10.4 & 3.9 & 5.8 & 5841\\
\bottomrule
\end{tabular}\end{adjustbox}

\caption{Error decomposition, FCOS, COCO sealed, held-out configurations.}\label{tab:decomp_fcos}
\end{table}

\end{document}